\documentclass[10pt,twocolumn,letterpaper]{article}

\PassOptionsToPackage{table}{xcolor}

\usepackage[pagenumbers]{cvpr} % To force page numbers, e.g. for an arXiv version

\usepackage{cuted} %< for strip environment

\usepackage{currfile} %< for \currfilebase macro

\usepackage{caption} %< for "\captionof" commands (teaser)
\usepackage{algorithm}
\usepackage{algorithmic}
\usepackage{float} % enables [H] exact-placement for the algorithm
\restylefloat{algorithm}
\usepackage{placeins} % \FloatBarrier, used only in the appendix to keep floats in their sections
\usepackage{tabularx} % full-width tables whose row colors span the column gaps (Table 2)
\usepackage{flafter} % floats never before their source point (appendix-opening fix)
\definecolor{oursrow}{RGB}{235,242,252} % light academic blue for ours-rows in tables
\definecolor{vanillarow}{RGB}{235,247,237} % light green: uncompressed upper bound
\definecolor{randomrow}{RGB}{252,238,236} % light red: random-selection floor
\definecolor{secrow}{RGB}{243,243,243} % light gray: table section-header rows

\definecolor{cvprblue}{rgb}{0.21,0.49,0.74}
\usepackage[pagebackref,breaklinks,colorlinks,allcolors=cvprblue]{hyperref}

\def\confName{CVPR}
\def\confYear{2027}

\title{NaCo: Visual Context Compression for Native MLLMs via Atomic Cluster--Singleton Coverage}

\author{%
  \textbf{Xiuyang Wu}$^{1\ast}$,
  \textbf{Yangning Li}$^{1\ast}$,
  \textbf{Shuo Guo}$^{1\ast}$,
  \textbf{Haoyun Wang}$^{1}$,
  \textbf{Yinghui Li}$^{2}$,\\[2pt]
  \textbf{Yankai Chen}$^{3}$,
  \textbf{Hai-Tao Zheng}$^{1\ddagger}$,
  \textbf{Hui Wang}$^{4}$,
  \textbf{Wenhao Jiang}$^{5\ddagger}$,
  \textbf{Philip S. Yu}$^{6}$ \\[5pt]
  $^{1}$\,Shenzhen International Graduate School, Tsinghua University \\[1pt]
  $^{2}$\,Tencent \quad
  $^{3}$\,MBZUAI \quad
  $^{4}$\,Peng Cheng Laboratory \quad
  $^{6}$\,University of Illinois Chicago \\[1pt]
  $^{5}$\,Guangdong Laboratory of Artificial Intelligence and Digital Economy (SZ) \\[-18pt]%
}

\makeatletter
\patchcmd{\@maketitle}{\vspace*{24pt}}{\vspace*{14pt}}{}{}
\patchcmd{\@maketitle}{\vspace*{12pt}}{\vspace*{22pt}}{}{}
\patchcmd{\abstract}{\vspace*{12pt}}{\vspace*{7pt}}{}{}
\makeatother

\newlength{\nacoOriginalTextFloatSep}
\AddToHookNext{shipout/after}{%
  \global\textfloatsep=\nacoOriginalTextFloatSep\relax
}

\begin{document}
\maketitle
\begingroup
  \renewcommand{\thefootnote}{\fnsymbol{footnote}}%
  \footnotetext[1]{Equal contribution.\qquad
    \textsuperscript{\textdaggerdbl}\,Corresponding authors.}%
\endgroup
\begin{abstract}
Visual context compression is essential for efficient inference in multimodal large language models (MLLMs).
However, existing methods are designed for adapter-based MLLMs and rely on stage-specific signals: encoder class-token attention, a learned projector, or shallow projector-induced alignment.
Native MLLMs jointly model vision and language in one unified space without adapters, providing none of these signals.
Even when adapted to native backbones, prior methods degrade sharply under high compression because they score tokens individually and rely on shallow query relevance.
To understand why, we explore the native spaces of continuous-token SenseNova-U1-8B and discrete-token LongCat-Next-74B.
In both, visually homogeneous regions produce near-duplicate tokens in tight clusters, whereas distinct regions remain singletons, which we call the Cluster--Singleton Structure.
This structure exposes redundancy, yet query relevance is absent at the input and emerges only in deeper layers.
Based on these findings, we propose \textbf{NaCo} (\textbf{Na}tive Atomic \textbf{Co}verage), which treats each cluster or singleton as an atomic unit and keeps the top-$K$ tokens by unit-smoothed importance minus local duplication, preserving singletons while sparsely sampling clusters.
To predict input relevance while keeping the backbone frozen, NaCo distills deep gradient attribution into a single-block Importance Scorer.
To further reduce training cost, we also propose \textbf{NaCo-Free}, a training-free variant using only intrinsic token statistics: embedding norm and discrete code rarity.
Extensive experiments across six benchmarks at 50\%, 75\%, and 90\% token reduction show that both variants surpass all adapted baselines, outperforming the best baseline at 90\% reduction by $6.5$ and $9.0$ average points (NaCo) and $5.5$ and $8.6$ points (NaCo-Free) on SenseNova-U1-8B and LongCat-Next-74B, respectively.
\end{abstract}

\begin{figure}[t]
\centering
\includegraphics[width=\columnwidth]{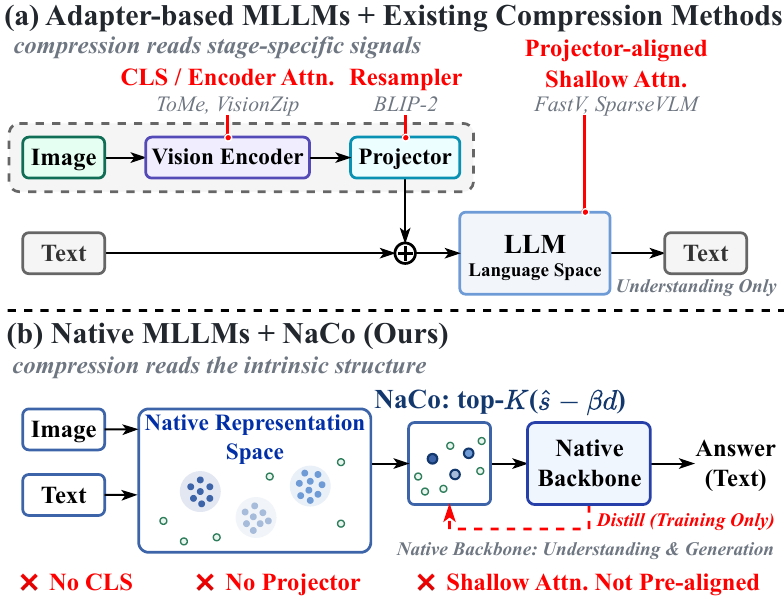}
\caption{%
\textbf{Adapter-based visual compression vs.\ NaCo.}
(a)~Existing methods depend on stage-specific signals in adapter-based MLLMs, none of which exist in native MLLMs.
(b)~\textbf{NaCo} operates directly on the native representation space, preserving informative singletons while sparsely sampling redundant clusters.}
\label{fig:compare}
\end{figure}

\section{Introduction}
\label{sec:intro}

\begin{figure*}[!t]
  \centering
  \includegraphics[width=0.618\textwidth]{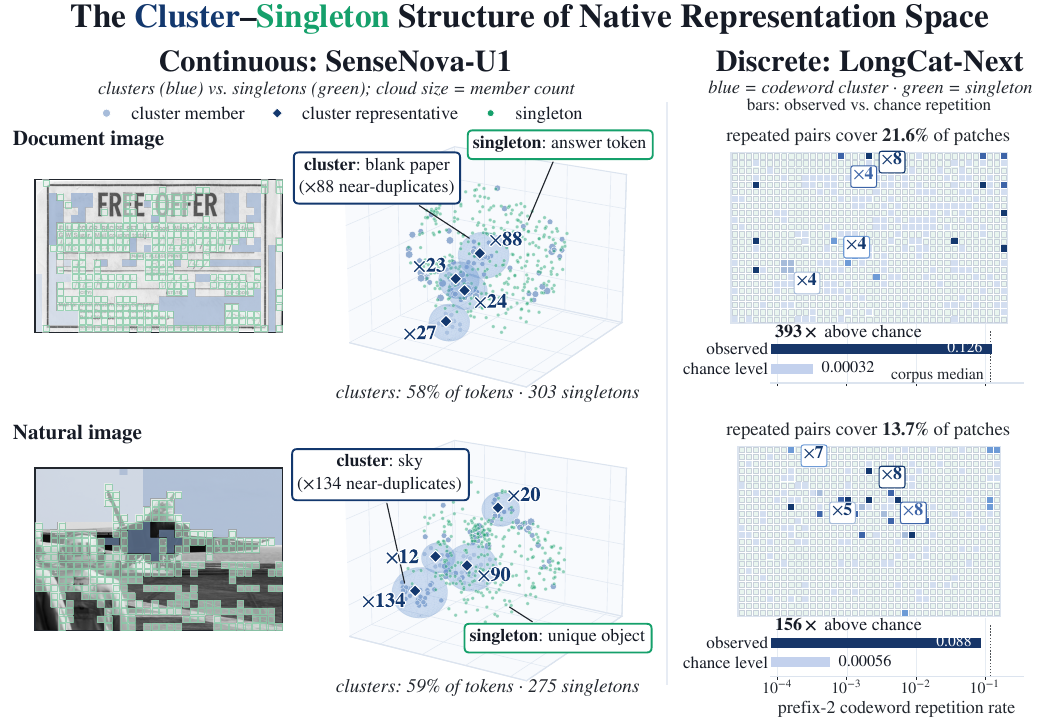}
  \caption{%
    \textbf{The Cluster--Singleton Structure across native representation spaces.}
    For each image, visually homogeneous regions collapse into clusters of near-duplicate tokens while distinctive regions remain isolated singletons, observed in both the continuous embedding space of SenseNova-U1 (left) and the discrete codeword space of LongCat-Next (right). Cloud size indicates cluster member count.}
  \label{fig:phenomenon}
\end{figure*}

Native multimodal large language models (MLLMs) are trained jointly on images and text in a unified representation space without adapters~\citep{nativeroadmap}.
Two paradigms of native MLLMs have emerged: continuous-token models that embed patches as continuous vectors (\eg, SenseNova-U1~\citep{sensenova}), and discrete-token models that quantize them via a hierarchical codebook (\eg, LongCat-Next~\citep{longcat}).
However, the central bottleneck of MLLMs remains: a single image is encoded into thousands of visual tokens, far outnumbering text, so quadratic self-attention over them dominates inference cost.
Their number also rises with image resolution, making high-resolution documents and charts the most expensive inputs.
Because these tokens are heavily redundant, filtering them out before the backbone processes them is essential for saving computation in every layer.

Most existing compression methods are designed for adapter-based MLLMs and rely on intermediate signals from specific adapter stages (Figure~\ref{fig:compare}a): class-token attention from a pretrained vision encoder~\citep{evit,visionzip}, a learned resampler at the projector~\citep{blip2}, or shallow cross-modal attention made informative by projector alignment~\citep{fastv,sparsevlm,pyramiddrop}.
Native MLLMs remove both the vision encoder and the projector (Figure~\ref{fig:compare}b), leaving none of these signals available.
Even when adapted to native backbones via input proxies or shallow attention, prior methods degrade sharply under high compression because they score tokens individually and rely on shallow query relevance.
To address these limitations, a native compressor must determine two things directly from the native representation space: which visual tokens are mutually redundant, and which ones are relevant to the question.
We therefore ask three questions: (Q1)~how visual tokens are distributed in a native representation space, which defines \emph{redundancy}, (Q2)~whether a token's \emph{relevance} to the question can be read at the input, where compression acts, and (Q3)~how a compressor can combine both while keeping the backbone frozen.

\begin{figure}[!t]
  \centering
  \includegraphics[width=\columnwidth]{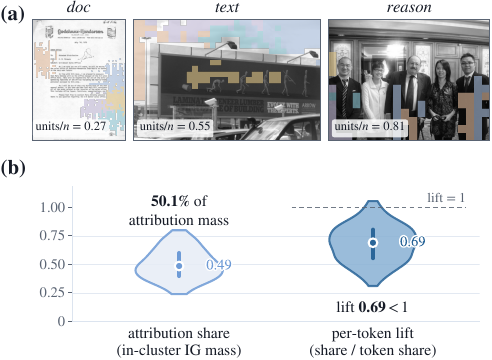}
  \caption{\textbf{Clusters account for most visual tokens, whereas singletons carry higher attribution per token.}
  (a)~Representative images per domain, with the five largest clusters colored and singletons unmarked ($\text{units}/n$ is the unit ratio $u(I)$).
  (b)~In-cluster attribution share and per-token attribution lift on DocVQA.}
\label{fig:unit-function}
\end{figure}

For Q1, we find that in both continuous-token and discrete-token native MLLMs, visually similar regions (\eg, blank paper or open sky) map to near-duplicate tokens that form tight clusters, whereas distinct regions (\eg, text or foreground objects) remain isolated singletons (Figure~\ref{fig:phenomenon}).
We call this the \emph{Cluster--Singleton Structure} and treat each cluster or singleton as one \emph{atomic unit} (an \emph{information atom}), regardless of its size.
Visual redundancy therefore occurs at the level of atomic units rather than individual tokens.
On document pages, for example, each atomic unit averages roughly four tokens while large background clusters span hundreds (Figure~\ref{fig:unit-function}a).
Scoring tokens one by one can thus spend many budget slots on near-identical cluster members while dropping an answer-bearing singleton.

For Q2, we find that query relevance is virtually absent at the input of a native MLLM.
Input visual and text embeddings are nearly orthogonal, and every training-free query-aware input signal we tested performs near random selection and well below the query-free token norm.
Informative cross-modal attention emerges only in deeper layers (Figure~\ref{fig:phase}).
Query relevance therefore cannot be read directly from raw input embeddings and must instead be predicted at the input by distilling a deep signal from the backbone.

For Q3, we propose \textbf{NaCo} (\textbf{Na}tive Atomic \textbf{Co}verage), which allocates the token budget across atomic units rather than individual tokens while keeping the backbone frozen.
NaCo partitions visual tokens into atomic units, averages token importance within each unit, and selects the top-$K$ tokens in a single pass by unit-smoothed importance minus a local duplication penalty.
Under this rule, informative singletons survive intact while each redundant cluster keeps only sparse representatives.
To predict query-aware importance at the input, NaCo trains a lightweight single-block Importance Scorer, initialized from the backbone's final layer, to approximate the backbone's deep gradient attribution from input embeddings alone.
To further reduce training cost, we also introduce \textbf{NaCo-Free}, a training-free variant using only intrinsic token statistics: embedding norm and, for discrete tokens, corpus codeword rarity.

In summary, our contributions are threefold:
\begin{itemize}[leftmargin=1.2em,itemsep=2pt,topsep=3pt]
  \item We explore continuous-token and discrete-token native representation spaces and identify the Cluster--Singleton Structure, showing that atomic units rather than individual tokens are the natural unit of compression (Q1).
  \item We show that query relevance is virtually absent at the input of native MLLMs and emerges only in deeper layers, motivating deep-to-input gradient attribution distillation for input-side compression (Q2).
  \item We propose NaCo and its training-free variant NaCo-Free (Q3). Extensive experiments across six benchmarks at 50\%, 75\%, and 90\% reduction show that both variants surpass all adapted baselines, outperforming the best baseline at 90\% reduction by $\mathbf{6.5}$ and $\mathbf{9.0}$ average points (NaCo) and $5.5$ and $8.6$ points (NaCo-Free) on SenseNova-U1-8B and LongCat-Next-74B.
\end{itemize}

\section{Related Work}
\label{sec:related}

\paragraph{Native multimodal models.}
Adapter-based MLLMs connect a pretrained vision encoder to a language model through a cross-modal projector~\citep{flamingo,blip2,llava}.
Native MLLMs remove this modular boundary and jointly train a single transformer backbone over images and text within a unified representation space~\citep{nativeroadmap}.
There are two main types of native MLLMs: continuous-token models embed image patches or autoencoder latents as real-valued vectors~\citep{fuyu,eve,transfusion,monointernvl,sensenova}, whereas discrete-token models quantize patches into codebook indices~\citep{chameleon,emu3,showo}, recently structured as coarse-to-fine stacks of residual vector-quantized (RVQ) codes~\citep{lee2022autoregressive,vilau,longcat}.
Despite rapid progress in native multimodal pretraining, how visual tokens are organized in unified representation spaces and how that structure governs visual context compression remain unexplored.

\paragraph{Visual context compression.}
Most visual compression methods are designed for adapter-based MLLMs and fall into four categories according to where they extract compression signals.
At the vision encoder, \emph{encoder-side methods} merge similar tokens across vision-transformer blocks or prune tokens using learned masks and class-token attention~\citep{tome,dynamicvit,evit,prumerge,visionzip}; they are lightweight and query-agnostic, but rely on internal encoder attention absent in native MLLMs.
At the projector, \emph{projector-side methods} condense visual features into a compact budget via learned query resamplers or spatial pooling~\citep{flamingo,blip2,honeybee,tokenpacker,deco,mqt}, achieving strong compression at the cost of a dedicated projector trained jointly with the language model.
Inside the language model, \emph{LLM-side methods} prune tokens via shallow text-to-visual attention~\citep{fastv,sparsevlm,pyramiddrop,fitprune}, or withdraw and distill visual tokens in middle layers~\citep{vtw,voco}; shallow attention pruning is training-free and query-adaptive, yet presupposes early cross-modal alignment induced by a projector.
Beyond stage-coupled signals, \emph{redundancy- and coverage-based methods} retain tokens least duplicated by pivots~\citep{dart}, distribute quotas across spatial crops~\citep{holov}, extract diverse subsets~\citep{divprune,cdpruner}, or greedily maximize submodular coverage~\citep{floc,scope}, but operate on individual tokens or pairwise distances without modeling multi-token atomic units.

Unlike all four categories, NaCo operates directly on native representation spaces without encoder or projector stages, combining atomic-unit smoothing and local duplication penalties with deep-to-input attribution distillation for a frozen backbone (see Appendix~\ref{app:related} for an extended review).

\section{Redundancy and Relevance in the Native Representation Space}
\label{sec:structure}

To answer Q1 and Q2, we explore how visual tokens are distributed in continuous-token and discrete-token native spaces across $450$ images from three visual domains: document scans (\emph{doc}), scene-text photographs (\emph{text}), and natural scenes requiring compositional reasoning (\emph{reason}).

\subsection{The Cluster--Singleton Structure}
\label{sec:units}

Given an input image $I$, a native MLLM produces $n$ visual tokens $z_1,\dots,z_n$ whose geometry exhibits the \emph{Cluster--Singleton Structure} across all three domains and both backbones.
In Figure~\ref{fig:phenomenon}, for instance, uniform paper margins and open sky collapse into single tight clusters of $88$ and $134$ near-duplicate tokens, whereas printed text lines and foreground objects remain isolated singletons.
Each cluster or singleton forms an \emph{atomic unit} of mutually redundant tokens encoding one coherent piece of visual content (\emph{information atom}), regardless of how many tokens it spans.

\paragraph{Continuous-token native MLLM.}
On a continuous native backbone, visually similar patches yield nearly collinear token embeddings. To verify cluster structure without transitive chaining, we partition image $I$ via complete-linkage cosine clustering at threshold $\tau$:
\begin{equation}
\begin{gathered}
  \mathcal{U}(I)\;=\;\operatorname{CL}\!\bigl(\{z_i\}_{i=1}^{n};\,\tau\bigr),\\
  \cos(z_i,z_j)\;\ge\;\tau
  \quad \forall\, z_i,z_j\in U,\;\forall\, U\in\mathcal{U}(I).
\end{gathered}
  \label{eq:units}
\end{equation}
Units with $|U|\ge2$ are \emph{clusters} and units with $|U|=1$ are \emph{singletons}, where every intra-cluster pair satisfies $\cos(z_i,z_j)\ge\tau$.
This partition is stable across $\tau\in[0.82,0.98]$: six clustering operators recover nearly identical singleton sets (Jaccard similarity $0.967$, Appendix~\ref{app:chaining}), whereas spectrum-matched Gaussian null models leave the median image completely cluster-free (Appendix~\ref{app:nulls}).

\paragraph{Discrete-token native MLLM.}
On a discrete native backbone, each patch is quantized into a coarse-to-fine stack of residual vector-quantized (RVQ) codes, so visually similar patches share leading coarse indices.
We therefore partition discrete visual tokens into atomic units by matching leading RVQ code prefixes of depth $k$:
\begin{equation}
  \mathcal{U}_{\text{disc}}(I,k) \;=\; \bigl\{\,\{i : c^{(i)}_{0:k} = c^{(j)}_{0:k}\}\bigr\}_{j},
  \label{eq:units-disc}
\end{equation}
where $c^{(i)}_{0:k}$ denotes the first $k$ RVQ indices of token $i$.
On LongCat-Next-74B (8-level RVQ~\citep{lee2022autoregressive}), single-level ($k{=}1$) repetition largely reflects corpus-wide coarse code frequencies, whereas exact repetition vanishes for $k\ge3$.
At $k{=}2$, by contrast, within-image prefix repetition exceeds the corpus-frequency null by over two orders of magnitude ($393\times$ and $156\times$ on the examples in Figure~\ref{fig:phenomenon}, Appendix~\ref{app:rvq}), making $k{=}2$ the natural atomic depth.

\subsection{What the Structure Carries}
\label{sec:function}

\begin{figure}[!t]
  \centering
  \includegraphics[width=\linewidth]{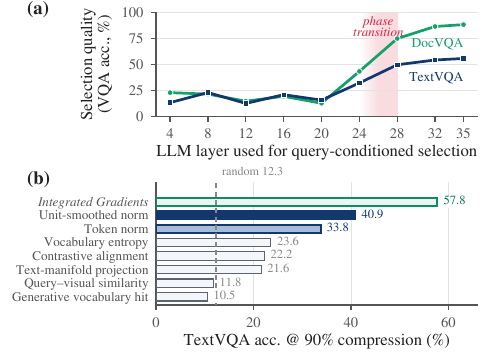}
  \caption{
    \textbf{Query relevance emerges in deeper layers rather than at the input.}
    (a)~Selection accuracy as a function of the decoder layer from which cross-modal attention is extracted.
    (b)~TextVQA accuracy at $90\%$ token reduction across five query-aware input signals, query-free token norm (raw and unit-smoothed), and the deep Integrated Gradients oracle (Appendix~\ref{app:signals}).
  }
  \label{fig:phase}
\end{figure}

\begin{figure*}[!t]
  \centering
  \includegraphics[width=0.98\textwidth]{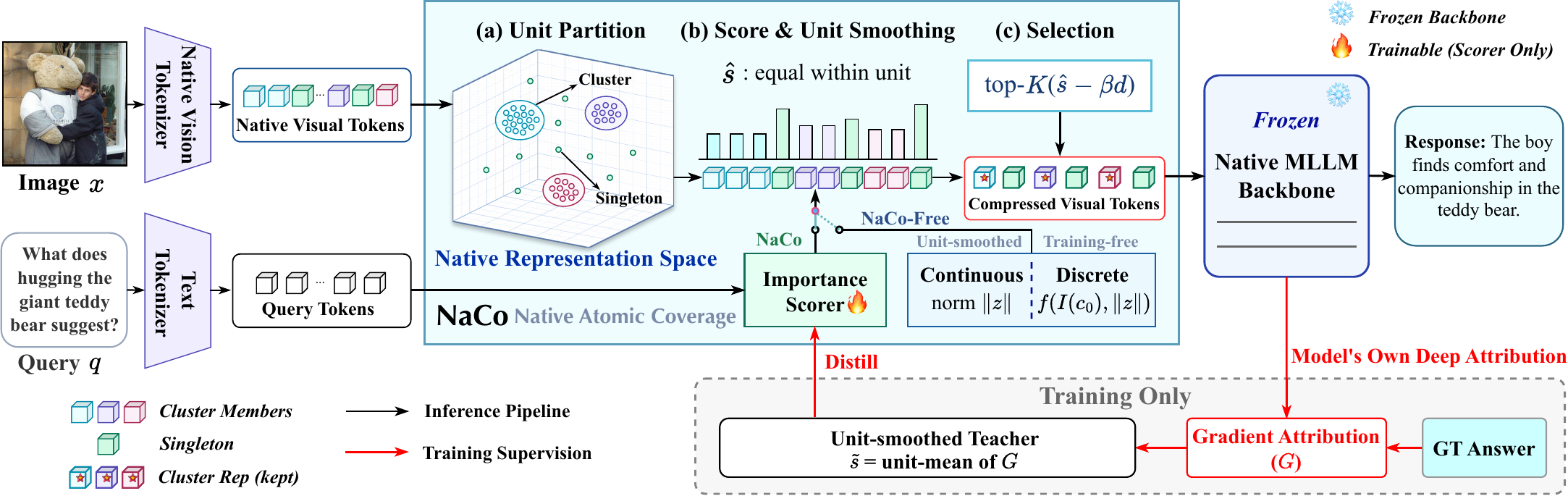}
  \caption{
    \textbf{Overview of NaCo.}
    Inference (black arrows): (a)~\textit{Unit Partition} groups native visual tokens into clusters and singletons. (b)~\textit{Score \& Unit Smoothing} estimates token importance via the distilled Importance Scorer (\textbf{NaCo}) or intrinsic token statistics (\textbf{NaCo-Free}) and averages scores within each atomic unit. (c)~\textit{Selection} retains the top-$K$ tokens under a local duplication penalty for the frozen backbone.
    Training only (red arrows): the scorer is distilled from $\tilde{s}$, the unit-averaged deep gradient attribution $G$ of the frozen backbone.
  }
  \label{fig:pipeline}
\end{figure*}

We next quantify the structural visual redundancy exposed by these atomic units and measure how answer-critical attribution distributes between clusters and singletons.

\paragraph{Redundancy.}
We measure structural compactness via the \emph{unit ratio}, the number of atomic units per visual token:
\begin{equation}
  u(I) \;=\; \frac{|\mathcal{U}(I)|}{n} \;\in\; (0,1].
  \label{eq:unit-ratio}
\end{equation}
Lower $u(I)$ indicates stronger redundancy. Across domains, median $u(I)$ rises from $0.27$ on document scans (roughly four tokens per unit), through $0.55$ on scene-text photographs, to $0.81$ on natural reasoning scenes where most tokens are unique (Figure~\ref{fig:unit-function}a).
This ordering holds on both backbones and persists after spatially downsampling high-resolution images to matched token counts (Appendix~\ref{app:density}), confirming that unit redundancy reflects intrinsic scene structure rather than resolution.

\paragraph{Attribution.}
To locate task-relevant visual evidence, we attribute ground-truth answers to visual tokens on DocVQA using 20-step integrated gradients~\citep{intgrad} and define the per-image \emph{in-cluster attribution lift} $\rho(I)$:
\begin{equation}
  \rho(I)\;=\;\frac{\text{fraction of attribution in clusters}}{\text{fraction of tokens in clusters}}.
  \label{eq:lift}
\end{equation}
On DocVQA, clusters contain $81\%$ of visual tokens yet carry only $50.1\%$ of answer attribution, giving a median lift of $\rho{=}0.69{<}1$ (Figure~\ref{fig:unit-function}b) and showing that singletons carry far higher attribution density per token.
Causal deletion on a $300$-image DocVQA subset confirms this asymmetry: removing $50\%$ of tokens by deleting singletons first collapses accuracy from $95.3$ to $9.7$, whereas collapsing every cluster to a single medoid lowers accuracy by only $2.6$ points.
Yet clusters cannot be discarded outright: prohibiting in-cluster tokens forfeits one third of the oracle attribution under the same token budget (Appendix~\ref{app:lift}).

\paragraph{Answer to Q1.}
Visual redundancy forms atomic units of highly uneven size: budgets should be allocated across atomic units to protect singletons while sparsely sampling, rather than discarding, redundant clusters.

\subsection{Query Relevance at the Input}
\label{subsec:queryblind}

To save computation in every layer, compression must act at the input. However, in a native MLLM, query-dependent token relevance is not yet available at the input.
Input visual and text embeddings are nearly orthogonal (mean cosine similarity $0.08$ vs.\ $0.016$ for random vectors), and selection driven by cross-modal attention stays near chance in shallow layers before rising sharply in deeper layers (Figure~\ref{fig:phase}a).
Consequently, all five training-free query-aware input heuristics we evaluate reach only $10.5$--$23.6$ accuracy on TextVQA at $90\%$ reduction, performing near random selection ($12.3$) and well below the query-free token embedding norm ($33.8$), whereas the deep Integrated Gradients oracle reaches $57.8$ (Figure~\ref{fig:phase}b; Appendix~\ref{app:signals}).

\paragraph{Answer to Q2.}
Without a pre-backbone projector, cross-modal query relevance cannot be extracted from raw input embeddings and must instead be predicted by distilling deep backbone attribution into an input-side scorer (\S\ref{subsec:ladder}).

\section{NaCo: Native Atomic Coverage}
\label{sec:method}

\subsection{Overview}
\label{subsec:overview}

Based on our answers to Q1 and Q2, we formulate visual compression at the input as \emph{budgeted atomic selection}.
For an image with $n$ visual tokens indexed by $[n]=\{1,\dots,n\}$, let $\hat{s}_i$ denote the importance assigned to the atomic unit containing token $i$, and let $d_i\in[0,1]$ measure how strongly token $i$ duplicates other tokens in $I$.
Given a token budget $K$, we seek a subset $\mathcal{S}$ maximizing total unit importance under a budget $D$ on cumulative duplication:
\begin{equation}
  \max_{\mathcal{S}\subseteq[n],\,|\mathcal{S}|=K}\;\sum_{i\in\mathcal{S}}\hat{s}_i
  \quad\text{s.t.}\quad \sum_{i\in\mathcal{S}}d_i\le D .
  \label{eq:objective}
\end{equation}
NaCo defines both quantities and solves Eq.~\ref{eq:objective} in three stages (Figure~\ref{fig:pipeline}, Algorithm~\ref{alg:naco}): \emph{Unit Partition} (\S\ref{subsec:partition}) groups visual tokens into atomic units, \emph{Score and Unit Smoothing} (\S\ref{subsec:ladder}) estimates unit-level importance $\hat{s}_i$, and \emph{Duplication-Penalized Selection} (\S\ref{subsec:rule}) computes local duplication $d_i$ to select the top-$K$ tokens in a single pass.

\subsection{Unit Partition}
\label{subsec:partition}

Section~\ref{sec:units} used complete linkage (Eq.~\ref{eq:units}) to verify cluster structure without transitive chaining. For fast inference, we instead partition continuous visual tokens via single-pass connected components on the thresholded cosine graph:
\begin{equation}
  \mathcal{U} = \operatorname{CC}\bigl(V{=}\{1,\dots,n\},\;E{=}\{(i,j):\cos(z_i,z_j)\ge\tau\}\bigr),
  \label{eq:units-cc}
\end{equation}
where isolated vertices without incident edges form singletons.
Extracting connected components requires only one pass over the pairwise cosine matrix.
Although single-linkage components can chain across broad background surfaces, downstream selection remains unaffected because our duplication penalty (\S\ref{subsec:rule}) depends only on each token's local nearest neighbors rather than component size: replacing Eq.~\ref{eq:units-cc} with complete linkage shifts full-set DocVQA and TextVQA accuracy at $90\%$ reduction by only $+0.15$ and $-0.01$ points (Appendix~\ref{app:chaining}).
On the discrete-token backbone, the RVQ tokenizer directly yields the prefix-2 units of Eq.~\ref{eq:units-disc} without pairwise similarity computation.

\subsection{Score and Unit Smoothing}
\label{subsec:ladder}

The second stage assigns a raw importance score $s_i$ to each visual token, either via a lightweight distilled scorer (\textbf{NaCo}) or directly from intrinsic token statistics (\textbf{NaCo-Free}), and averages these scores within each atomic unit.

\paragraph{NaCo: distilled Importance Scorer.}
Because cross-modal query relevance emerges only in deeper backbone layers (\S\ref{subsec:queryblind}), we distill deep attribution from the frozen backbone into an input-side Importance Scorer $s_\theta$.
Specifically, $s_\theta$ uses one attention block initialized from the backbone's final decoder layer and a two-layer MLP head conditioned on the visual tokens and pooled query $q$, reusing top-layer projections directly in the native space without learning alignment from scratch (Appendix~\ref{app:repro}).

We supervise $s_\theta$ with ground-truth answer gradient attribution through the frozen backbone: 20-step integrated gradients~\citep{intgrad} on the continuous backbone, and raw input gradients on the discrete backbone whose quantized embeddings have bounded norms.
Although deep attention attains higher oracle accuracy, its sharp query-specific peaks cannot be predicted reliably from unaligned inputs and yield a weaker student at inference (Appendix~\ref{app:teacher}).

Because downstream inference depends only on which $K$ tokens are retained rather than exact score magnitudes, we train $s_\theta$ to align top-$K$ subset membership directly. At each step, we sample a token budget $K$ and minimize a listwise probability-mass loss concentrating predicted softmax mass onto the teacher's top-$K$ token set $\mathcal{T}_K$:
\begin{equation}
  \mathcal{L}_{\mathrm{mass}}=-\log\!\!\sum_{i\in\mathcal{T}_K}\!\!\operatorname{softmax}\bigl(s_\theta\bigr)_i .
  \label{eq:distill}
\end{equation}
We combine $\mathcal{L}_{\mathrm{mass}}$ with pairwise unit-ranking, pointwise top-$K$ membership, and an auxiliary answer cross-entropy on the selected subset through the frozen backbone (loss weights and schedules in Appendix~\ref{app:repro}).

\paragraph{NaCo-Free: training-free importance.}
NaCo-Free estimates importance without learned parameters, labels, or gradients, using only intrinsic statistics of the native visual tokens.
On the continuous backbone, we set $s_i=\lVert z_i\rVert$, the strongest query-free input signal in Figure~\ref{fig:phase}b (Appendix~\ref{app:signalfull}).
On the discrete backbone, each token exposes its composite embedding norm $\lVert z_i\rVert$ and the corpus self-information $I(c^{(i)}_{0})=-\log\hat{p}(c^{(i)}_{0})$ of its coarsest RVQ code $c^{(i)}_{0}$ (with marginal frequencies $\hat{p}$ estimated offline on training images), which we combine by task:
\begin{equation}
  \resizebox{0.90\linewidth}{!}{$
  s_i =
  \left\{
  \begin{array}{@{}l@{\hspace{0.6em}}l@{}}
    \mathrm{std}_I\bigl(I(c^{(i)}_{0})\bigr) - \mathrm{std}_I\bigl(\lVert z_i\rVert\bigr), & \text{diffuse-evidence questions},\\[3pt]
    \lVert z_i\rVert, & \text{text-reading questions},
  \end{array}
  \right.
  $}
  \label{eq:freedisc}
\end{equation}
where $\mathrm{std}_I(\cdot)$ standardizes values within image $I$.
For scene and reasoning questions whose evidence spans broad regions, rare coarse codes highlight distinctive structures while high RVQ norm reflects residual energy on repetitive textures and is subtracted. For text-reading questions, character glyphs concentrate in high-norm tokens as on the continuous backbone.
A parameter-free prompt keyword rule selects the branch without training (Appendix~\ref{app:freedisc}).

\paragraph{Unit smoothing.}
Because tokens within an atomic unit encode near-identical content, score variations among them mainly reflect estimation noise.
In both NaCo and NaCo-Free, we therefore replace each token's raw importance score with the mean score over its atomic unit $U(i)\in\mathcal{U}$:
\begin{equation}
  \hat{s}_i = \frac{1}{|U(i)|}\sum_{j\in U(i)} s_j.
  \label{eq:smooth}
\end{equation}
Sharing $\hat{s}_i$ across each unit leaves within-unit multiplicity to the selection rule below while consistently boosting raw token norm (Figure~\ref{fig:phase}b), the distilled scorer (Table~\ref{tab:wo}), and even the oracle teacher (Appendix~\ref{app:teacher}).

\subsection{Duplication-Penalized Selection}
\label{subsec:rule}

To prevent redundant clusters from monopolizing the budget, NaCo penalizes each token by a local \emph{duplication score} $d_i\in[0,1]$ derived from the native geometry.

\paragraph{Continuous-token native MLLM.}
In continuous embedding space, near-duplicate tokens form dense local neighborhoods, so we measure local duplication by a token's mean cosine similarity to its $\nu$ nearest neighbors:
\begin{equation}
  \tilde{d}_i = \frac{1}{\nu}\sum_{j\in\mathcal{N}_\nu(i)}\cos(z_i,z_j),
  \label{eq:dup}
\end{equation}
min--max normalized within each image to $d_i\in[0,1]$.
Cluster interiors approach $d_i\approx 1$, whereas isolated singletons with dissimilar neighbors yield $d_i\approx 0$.

\paragraph{Discrete-token native MLLM.}
In discrete RVQ space, near-duplicates share an exact prefix-2 codeword, so a token in a prefix-2 unit of size $m_i$ has $m_i{-}1$ near-duplicates.
Normalizing by the largest unit size $m_{\max}$ in the image maps $d_i$ to $[0,1]$ (with $d_i{=}0$ when $m_{\max}{=}1$):
\begin{equation}
  d_i = \frac{m_i-1}{m_{\max}-1}.
  \label{eq:dupdisc}
\end{equation}

\begin{table*}[!t]
  \centering
  \scriptsize
  \setlength{\tabcolsep}{2.5pt}
  \renewcommand{\arraystretch}{1.1}
  \begin{minipage}[t]{0.492\textwidth}
  \centering
  {\normalsize\textbf{(a) SenseNova-U1-8B}}\\[3pt]
\begin{tabular}{lccccccc}
    \toprule
    Method & DocVQA & TextVQA & GQA & MMB & POPE & MME & Avg.\ (\%) \\
    \midrule
    \rowcolor{secrow} \multicolumn{8}{c}{\emph{Uncompressed reference: all tokens}} \\[1pt]
    \rowcolor{vanillarow} Vanilla & 94.15 & 71.70 & 60.02 & 86.81 & 86.50 & 2321.1 & 100.00 \\
    \cmidrule(lr){1-8}
    \rowcolor{secrow} \multicolumn{8}{c}{\emph{Token reduction 50\% (retain 50\%)}} \\[1pt]
    ToMe & 29.00 & 25.63 & 55.16 & 78.15 & 80.96 & 1984.8 & 71.26 \\
    FastV & 58.27 & 42.77 & 57.13 & 80.50 & 84.26 & 2021.1 & 82.32 \\
    VisionZip & 90.06 & 64.89 & 56.65 & 81.40 & 84.70 & 2166.8 & 94.26 \\
    SparseVLM & 61.19 & 30.81 & 56.56 & 78.10 & 82.54 & 2001.0 & 78.97 \\
    PyramidDrop & 38.88 & 44.85 & 54.12 & 73.30 & 79.66 & 1870.9 & 75.19 \\
    DART & 72.79 & 45.51 & 56.80 & 84.06 & 82.12 & 2072.0 & 86.08 \\
    HoloV & 91.44 & 66.70 & 57.11 & 83.48 & 84.94 & \textbf{2213.9} & 95.84 \\
    \rowcolor{randomrow} Random & 44.69 & 33.66 & 56.76 & 81.27 & 81.51 & 2042.0 & 77.47 \\
    \rowcolor{oursrow} \textbf{NaCo-Free} (ours) & \underline{92.00} & \textbf{67.93} & \textbf{57.67} & \textbf{85.96} & \textbf{85.39} & 2190.3 & \textbf{96.77} \\
    \rowcolor{oursrow} \textbf{NaCo} (ours) & \textbf{92.28} & \underline{67.38} & \underline{57.57} & \underline{85.61} & \underline{85.38} & \underline{2193.5} & \underline{96.62} \\
    \cmidrule(lr){1-8}
    \rowcolor{secrow} \multicolumn{8}{c}{\emph{Token reduction 75\% (retain 25\%)}} \\[1pt]
    ToMe & 11.18 & 15.12 & 47.06 & 66.27 & 70.87 & 1610.4 & 56.50 \\
    FastV & 35.52 & 27.80 & 51.82 & 73.53 & 79.73 & 1689.8 & 68.75 \\
    VisionZip & 73.40 & 52.30 & 51.49 & 76.09 & 78.20 & 1861.6 & 82.49 \\
    SparseVLM & 42.29 & 19.36 & 50.35 & 67.91 & 75.34 & 1696.1 & 65.70 \\
    PyramidDrop & 20.40 & 26.19 & 46.81 & 62.65 & 69.50 & 1591.3 & 59.54 \\
    DART & 44.17 & 30.21 & 52.19 & 77.34 & 76.92 & 1824.0 & 72.10 \\
    HoloV & 77.17 & 53.86 & 52.73 & 77.87 & 79.79 & 1910.6 & 84.87 \\
    \rowcolor{randomrow} Random & 17.73 & 18.73 & 52.11 & 73.30 & 76.10 & 1823.5 & 63.79 \\
    \rowcolor{oursrow} \textbf{NaCo-Free} (ours) & \underline{82.30} & \textbf{57.53} & \textbf{52.80} & \underline{80.23} & \underline{80.70} & \underline{1931.7} & \underline{87.43} \\
    \rowcolor{oursrow} \textbf{NaCo} (ours) & \textbf{83.45} & \underline{56.13} & \underline{52.77} & \textbf{80.69} & \textbf{81.92} & \textbf{1942.3} & \textbf{87.70} \\
    \cmidrule(lr){1-8}
    \rowcolor{secrow} \multicolumn{8}{c}{\emph{Token reduction 90\% (retain 10\%)}} \\[1pt]
    ToMe & 9.50 & 12.06 & 41.01 & 57.84 & 63.13 & 1308.6 & 48.54 \\
    FastV & 19.14 & 17.44 & 45.14 & 62.53 & 72.18 & 1538.5 & 56.94 \\
    VisionZip & 38.29 & 33.69 & 44.35 & 65.77 & 69.72 & 1550.3 & 64.12 \\
    SparseVLM & 23.06 & 13.56 & 43.32 & 58.33 & 66.02 & 1392.4 & 53.18 \\
    PyramidDrop & 12.45 & 14.98 & 41.14 & 53.85 & 60.43 & 1295.1 & 48.39 \\
    DART & 19.54 & 20.05 & 44.47 & 66.34 & 68.69 & 1433.1 & 56.73 \\
    HoloV & 40.00 & 32.09 & 45.64 & 66.99 & 70.87 & 1535.6 & 64.76 \\
    \rowcolor{randomrow} Random & 10.36 & 13.28 & 44.93 & 62.25 & 66.61 & 1467.7 & 52.72 \\
    \rowcolor{oursrow} \textbf{NaCo-Free} (ours) & \underline{53.07} & \textbf{40.93} & \underline{45.86} & \underline{68.63} & \textbf{72.51} & \underline{1601.7} & \underline{70.29} \\
    \rowcolor{oursrow} \textbf{NaCo} (ours) & \textbf{55.93} & \underline{40.19} & \textbf{45.95} & \textbf{69.12} & \underline{72.31} & \textbf{1675.1} & \textbf{71.23} \\
    \bottomrule
  \end{tabular}
  \end{minipage}\hfill
  \begin{minipage}[t]{0.492\textwidth}
  \centering
  {\normalsize\textbf{(b) LongCat-Next-74B}}\\[3pt]
\begin{tabular}{lccccccc}
    \toprule
    Method & DocVQA & TextVQA & GQA & MMB & POPE & MME & Avg.\ (\%) \\
    \midrule
    \rowcolor{secrow} \multicolumn{8}{c}{\emph{Uncompressed reference: all tokens}} \\[1pt]
    \rowcolor{vanillarow} Vanilla & 65.45 & 65.91 & 47.88 & 74.96 & 77.87 & 1506.2 & 100.00 \\
    \cmidrule(lr){1-8}
    \rowcolor{secrow} \multicolumn{8}{c}{\emph{Token reduction 50\% (retain 50\%)}} \\[1pt]
    ToMe & 59.77 & 60.63 & 45.94 & 71.96 & 76.32 & 1458.7 & 95.02 \\
    FastV & 53.78 & 57.97 & 46.72 & 71.93 & 78.91 & 1406.3 & 93.06 \\
    VisionZip & 64.81 & 59.95 & 42.42 & 69.16 & 75.12 & 1264.6 & 91.88 \\
    SparseVLM & 24.74 & 57.46 & 46.33 & 71.15 & 77.72 & 1393.9 & 84.84 \\
    PyramidDrop & 35.43 & 60.59 & 47.10 & 71.63 & 78.90 & 1432.2 & 89.40 \\
    DART & 33.05 & 35.70 & 46.08 & 69.58 & 78.98 & 1404.8 & 81.40 \\
    HoloV & 21.35 & 40.60 & 42.40 & 68.33 & 76.53 & 1285.8 & 76.26 \\
    \rowcolor{randomrow} Random & 58.86 & 58.66 & 47.61 & 72.30 & 79.92 & 810.2 & 88.54 \\
    \rowcolor{oursrow} \textbf{NaCo-Free} (ours) & \textbf{70.12} & \underline{61.34} & \textbf{47.89} & \textbf{73.55} & \textbf{79.67} & \textbf{1630.2} & \textbf{101.48} \\
    \rowcolor{oursrow} \textbf{NaCo} (ours) & \underline{67.93} & \textbf{61.75} & \underline{47.67} & \underline{73.30} & \underline{79.28} & \underline{1579.8} & \underline{100.25} \\
    \cmidrule(lr){1-8}
    \rowcolor{secrow} \multicolumn{8}{c}{\emph{Token reduction 75\% (retain 25\%)}} \\[1pt]
    ToMe & 25.50 & 45.06 & 44.55 & 69.48 & 75.13 & 1388.4 & 80.38 \\
    FastV & 33.40 & 40.99 & 43.71 & 65.30 & 71.77 & 1353.7 & 78.94 \\
    VisionZip & 40.50 & 49.95 & 42.13 & 64.38 & 74.57 & 1158.6 & 80.70 \\
    SparseVLM & 12.01 & 44.43 & 44.47 & 65.60 & 74.37 & 1312.3 & 74.80 \\
    PyramidDrop & 15.94 & 45.72 & \underline{44.71} & 65.33 & \textbf{75.94} & 1302.0 & 76.37 \\
    DART & 13.47 & 23.47 & 42.90 & 61.33 & 74.50 & 1183.1 & 66.97 \\
    HoloV & 15.69 & 35.11 & 41.41 & 61.03 & 74.38 & 1156.0 & 69.57 \\
    \rowcolor{randomrow} Random & 34.38 & 45.33 & 45.54 & 68.26 & 76.98 & 712.0 & 75.60 \\
    \rowcolor{oursrow} \textbf{NaCo-Free} (ours) & \textbf{55.39} & \textbf{52.66} & 44.59 & \underline{70.78} & \underline{75.72} & \textbf{1490.1} & \textbf{91.37} \\
    \rowcolor{oursrow} \textbf{NaCo} (ours) & \underline{45.93} & \underline{50.44} & \textbf{45.04} & \textbf{71.40} & 74.43 & \underline{1454.3} & \underline{88.03} \\
    \cmidrule(lr){1-8}
    \rowcolor{secrow} \multicolumn{8}{c}{\emph{Token reduction 90\% (retain 10\%)}} \\[1pt]
    ToMe & 8.78 & 29.88 & \underline{42.39} & \underline{64.36} & \textbf{73.67} & 1285.4 & 69.19 \\
    FastV & 13.99 & 21.34 & 38.68 & 55.95 & 62.71 & 1152.8 & 61.04 \\
    VisionZip & 19.23 & 33.34 & 38.76 & 57.24 & 72.33 & 1129.1 & 67.52 \\
    SparseVLM & 5.30 & 28.79 & 40.44 & 57.50 & 68.80 & 1134.8 & 62.77 \\
    PyramidDrop & 6.36 & 26.19 & 39.60 & 54.79 & 68.38 & 1071.0 & 60.70 \\
    DART & 5.97 & 14.97 & 37.26 & 50.80 & 67.47 & 1038.5 & 55.50 \\
    HoloV & 10.22 & 25.55 & 38.69 & 56.16 & 70.19 & 1065.8 & 61.83 \\
    \rowcolor{randomrow} Random & 13.29 & 29.22 & 42.47 & 62.49 & 74.54 & 575.4 & 61.77 \\
    \rowcolor{oursrow} \textbf{NaCo-Free} (ours) & \textbf{32.88} & \underline{38.33} & 41.95 & 64.08 & \underline{73.39} & \textbf{1368.9} & \underline{77.77} \\
    \rowcolor{oursrow} \textbf{NaCo} (ours) & \underline{32.50} & \textbf{39.09} & \textbf{42.86} & \textbf{66.81} & 71.61 & \underline{1350.0} & \textbf{78.20} \\
    \bottomrule
  \end{tabular}
  \end{minipage}
  \caption{
    \textbf{Main results} across six benchmarks at 50\%, 75\%, and 90\% visual token reduction on full official evaluation sets.
    \textbf{(a)}~Continuous-token SenseNova-U1-8B. \textbf{(b)}~Discrete-token LongCat-Next-74B.
    Avg.\ (\%) normalizes each benchmark score by its uncompressed reference (green) and averages across the six benchmarks.
    \textbf{Bold} indicates the best and \underline{underline} the second-best compression method per block, excluding the random-selection reference floor (red).
    Our methods are highlighted in blue.
  }
  \label{tab:main}
\end{table*}

\paragraph{Selection rule.}
Taking the Lagrangian relaxation of Eq.~\ref{eq:objective} with multiplier $\beta\ge0$ yields $\max_{|\mathcal{S}|=K}\sum_{i\in\mathcal{S}}(\hat{s}_i-\beta d_i)$, which decomposes into independent per-token terms and is maximized exactly in one pass by top-$K$ selection:
\begin{equation}
  \mathcal{S} = \operatorname{top}\text{-}K_i\bigl[\hat{s}_i-\beta\,d_i\bigr],
  \qquad K=\lceil\gamma n\rceil,
  \label{eq:rule}
\end{equation}
where $\gamma\in(0,1)$ is the retention ratio, and both $\hat{s}_i$ and $d_i$ are min--max normalized to $[0,1]$ per image so a single weight $\beta$ transfers across signals and backbones.

The two terms in Eq.~\ref{eq:rule} play complementary roles: unit-constant $\hat{s}_i$ determines \emph{which} atomic units enter $\mathcal{S}$, whereas intra-cluster variation in $\beta d_i$ limits \emph{how many} members of a continuous cluster are admitted, preserving singletons ($d_i\approx 0$) intact while sparsely sampling redundant clusters.
On the discrete backbone, members of a prefix-2 unit share identical $\hat{s}_i$ and $d_i$, so Eq.~\ref{eq:rule} admits or drops whole units; for coverage-sensitive NaCo-Free tasks (scene-text reading and binary object presence), we allocate proportional or uniform quotas across units to maintain broad spatial coverage across the image (Appendix~\ref{app:freedisc}).

\paragraph{Comparison with alternative selection rules.}
Equation~\ref{eq:rule} captures the relevance--diversity trade-off of maximal marginal relevance (MMR)~\citep{mmr} without $K$-step sequential rescoring against the growing selected set.
Under the deployed scorer on DocVQA at $90\%$ reduction, Eq.~\ref{eq:rule} reaches $56.32$ ANLS, surpassing plain top-$K$ ($47.39$), submodular facility location~\citep{krause2014submodular,floc,scope} ($45.56$), and sequential MMR ($+5.2$ points on a $400$-sample subset; Appendix~\ref{app:rules}).
Conversely, a hard quota of one token per unit discards the residual cluster attribution noted in Section~\ref{sec:function}, losing $32$ points even under an oracle signal.
Our soft penalty instead recovers plain top-$K$ smoothly at $\beta{=}0$ and forms a flat plateau around default $\beta{=}1$ across benchmarks, backbones, and ratios (Appendix~\ref{app:beta}).

\section{Experiments}
\label{sec:experiments}

\subsection{Experimental Setup}
\label{sec:setup}

\paragraph{Backbones and benchmarks.}
We evaluate two native MLLMs spanning continuous and discrete visual tokenization and differing nearly tenfold in scale: continuous-token SenseNova-U1-8B~\citep{sensenova} and discrete-token LongCat-Next-74B~\citep{longcat}.
All main experiments run on the full official evaluation sets of six benchmarks: DocVQA~\citep{docvqa}, TextVQA~\citep{textvqa}, GQA~\citep{gqa}, MMBench~\citep{mmbench}, POPE~\citep{pope}, and MME~\citep{mme}, at 50\%, 75\%, and 90\% visual token reduction (Appendix~\ref{app:eval}).
Per-question bootstrap resampling ($10{,}000$ replicates) gives $95\%$ confidence half-widths of $0.6$--$1.4$ points, below which we treat differences as statistical ties.

\paragraph{Baselines and evaluation protocol.}
We compare NaCo and NaCo-Free against seven compression baselines: ToMe~\citep{tome}, FastV~\citep{fastv}, VisionZip~\citep{visionzip}, SparseVLM~\citep{sparsevlm}, PyramidDrop~\citep{pyramiddrop}, DART~\citep{dart}, and HoloV~\citep{holov}, plus uniform random selection.
Because native MLLMs lack separate vision-encoder and projector stages, each baseline is adapted to native visual tokens using its published hyperparameters. Where an adapter-stage signal has no native counterpart, we substitute a fixed input-side proxy specified beforehand without per-benchmark tuning (Appendix~\ref{app:baselines}).
All methods share an identical per-image budget $K$, identical prompts and greedy decoding settings, and the same frozen backbone, isolating the token selection criterion.

\paragraph{Implementation details.}
NaCo trains only its lightweight Importance Scorer on $9{,}561$ VQA examples from the official training splits of COCO, TextVQA, and DocVQA (Appendix~\ref{app:repro}). GQA, MMBench, POPE, and MME contribute zero training images and directly test out-of-distribution generalization.
NaCo-Free requires no training parameters, labels, or supervision.
Both variants use fixed global hyperparameters ($\tau{=}0.92$, $\nu{=}8$, $\beta{=}1$) across all benchmarks, backbones, and reduction ratios, with low sensitivity over broad ranges (Appendices~\ref{app:beta} and~\ref{app:tauk}).

\subsection{Main Results}
\label{sec:main}

\paragraph{Consistent gains across backbones and ratios (Q3).}
In the normalized average of Table~\ref{tab:main}, NaCo and NaCo-Free rank first and second across all six backbone--ratio settings.
At 50\%, 75\%, and 90\% reduction, NaCo exceeds the strongest adapted baseline by $0.8$, $2.8$, and $\mathbf{6.5}$ average points on SenseNova-U1-8B and by $5.2$, $7.3$, and $\mathbf{9.0}$ points on LongCat-Next-74B. NaCo-Free achieves corresponding gains of $0.9$, $2.6$, and $5.5$ points on SenseNova-U1-8B and $6.5$, $10.7$, and $8.6$ points on LongCat-Next-74B.
Individually, NaCo outperforms all adapted baselines in $33$ of $36$ benchmark--ratio cells and NaCo-Free in $30$, except for an MME statistical tie and POPE on LongCat-Next-74B (discussed below).
On SenseNova-U1-8B, both variants also surpass the diversity-based selectors DivPrune~\citep{divprune} and CDPruner~\citep{cdpruner} on average at every ratio (Appendix~\ref{app:diversity}).

\paragraph{Gains scale with visual redundancy, confirming Q1.}
At $90\%$ reduction on SenseNova-U1-8B, NaCo leads the strongest baseline by $\mathbf{15.9}$ ANLS on cluster-rich DocVQA ($u\approx 0.27$, roughly four tokens per unit), versus $0.3$ points on singleton-dominated GQA ($u\approx 0.81$, within the bootstrap tie margin; Appendix~\ref{app:gqa}). Atomic selection gains thus track the structural redundancy of each domain.

\paragraph{Early cross-modal attention fails on native backbones, confirming Q2.}
Averaged across FastV, SparseVLM, and PyramidDrop, early attention-ranked methods stay within $1.4$ points of random selection across all six settings because cross-modal relevance has not yet formed in shallow native layers (\S\ref{subsec:queryblind}).
By contrast, similarity- and layout-based baselines (ToMe, DART, and HoloV), which do not rely on early cross-modal alignment, outperform random selection by $6.1$ average points on SenseNova-U1-8B.

\paragraph{Distilled scorer versus intrinsic statistics.}
Because NaCo and NaCo-Free share the same unit partition and selection rule, comparing them isolates distilled query relevance.
Learned importance matters most under tight budgets: at $90\%$ reduction, NaCo surpasses NaCo-Free on both backbones, tracking the widening gap between deep attribution and raw token norm on DocVQA (from $2.6$ points at $50\%$ reduction to $38.8$ points at $90\%$; Appendix~\ref{app:signalfull}).
At $50\%$ and $75\%$ reduction on LongCat-Next-74B, NaCo-Free leads slightly, driven by DocVQA ($55.4$ vs.\ $45.9$ at $75\%$) where raw embedding norm directly preserves high-energy character glyphs.
Overall, deep-to-input distillation proves most valuable under aggressive compression, while NaCo-Free captures most gains without training.

\paragraph{Boundary case on object presence verification.}
On POPE with LongCat-Next-74B, uniform random selection exceeds our stronger variant by up to $1.3$ points.
POPE queries binary object presence anywhere in the scene, rewarding even spatial coverage across the image grid.
Because prefix-2 units on LongCat-Next-74B are kept or dropped as whole blocks in NaCo (and sampled via unit quotas in NaCo-Free), small objects can occasionally go uncovered, whereas continuous neighborhood duplication $d_i$ on SenseNova-U1-8B thins large clusters internally without leaving spatial gaps.
Adding explicit spatial dispersion on discrete backbones is a natural next step.

\paragraph{Inference efficiency.}
Both variants select visual tokens once before the first backbone layer, adding at most $1.2\%$ of uncompressed decoder FLOPs for NaCo and under $0.2\%$ for NaCo-Free, with the query-independent cosine matrix cacheable across multi-turn queries.
In contrast, decoder-internal pruning in FastV consumes $16.4\%$ of uncompressed FLOPs at $90\%$ reduction versus $10.0\%$ for input-side token selection (Appendix~\ref{app:compute}).

\begin{table}[!t]
  \centering
  \footnotesize
  \setlength{\tabcolsep}{2pt}
  \begin{tabularx}{\columnwidth}{l*{3}{>{\centering\arraybackslash}X}}
    \toprule
    Configuration & DocVQA & TextVQA & MMBench \\
    \midrule
    \rowcolor{oursrow} \textbf{NaCo} (full) & 55.93 & 40.19 & 69.12 \\
    \midrule
    w/o dup.\ penalty ($\beta{=}0$) & 49.37\,{\scriptsize\color{gray}$-6.56$} & 34.52\,{\scriptsize\color{gray}$-5.67$} & 66.37\,{\scriptsize\color{gray}$-2.75$} \\
    w/o unit smoothing & 55.76\,{\scriptsize\color{gray}$-0.17$} & 40.14\,{\scriptsize\color{gray}$-0.05$} & 68.95\,{\scriptsize\color{gray}$-0.17$} \\
    \cmidrule(lr){1-4}
    w/o scorer (NaCo-Free) & 53.07\,{\scriptsize\color{gray}$-2.86$} & 40.93\,{\scriptsize\color{gray}$+0.74$} & 68.63\,{\scriptsize\color{gray}$-0.49$} \\
    w/o distilled labels (random) & 55.40\,{\scriptsize\color{gray}$-0.53$} & 39.71\,{\scriptsize\color{gray}$-0.48$} & 67.94\,{\scriptsize\color{gray}$-1.18$} \\
    \cmidrule(lr){1-4}
    w/ co-adaptation (LoRA) & 55.93\,{\scriptsize\color{gray}$\phantom{-}0.00$} & 39.72\,{\scriptsize\color{gray}$-0.47$} & 68.33\,{\scriptsize\color{gray}$-0.79$} \\
    \bottomrule
  \end{tabularx}
  \caption{\textbf{Ablation study of NaCo} on SenseNova-U1-8B at $90\%$ token reduction, grouped by structural redundancy (Q1), distilled relevance (Q2), and backbone adaptation (random-label row evaluated on the Stage-2 LoRA checkpoint, Appendix~\ref{app:wo-more}).}
  \label{tab:wo}
\end{table}

\subsection{Ablation Studies}
\label{sec:ablation}

\begin{figure}[!t]
  \centering
  \includegraphics[width=1.0\columnwidth]{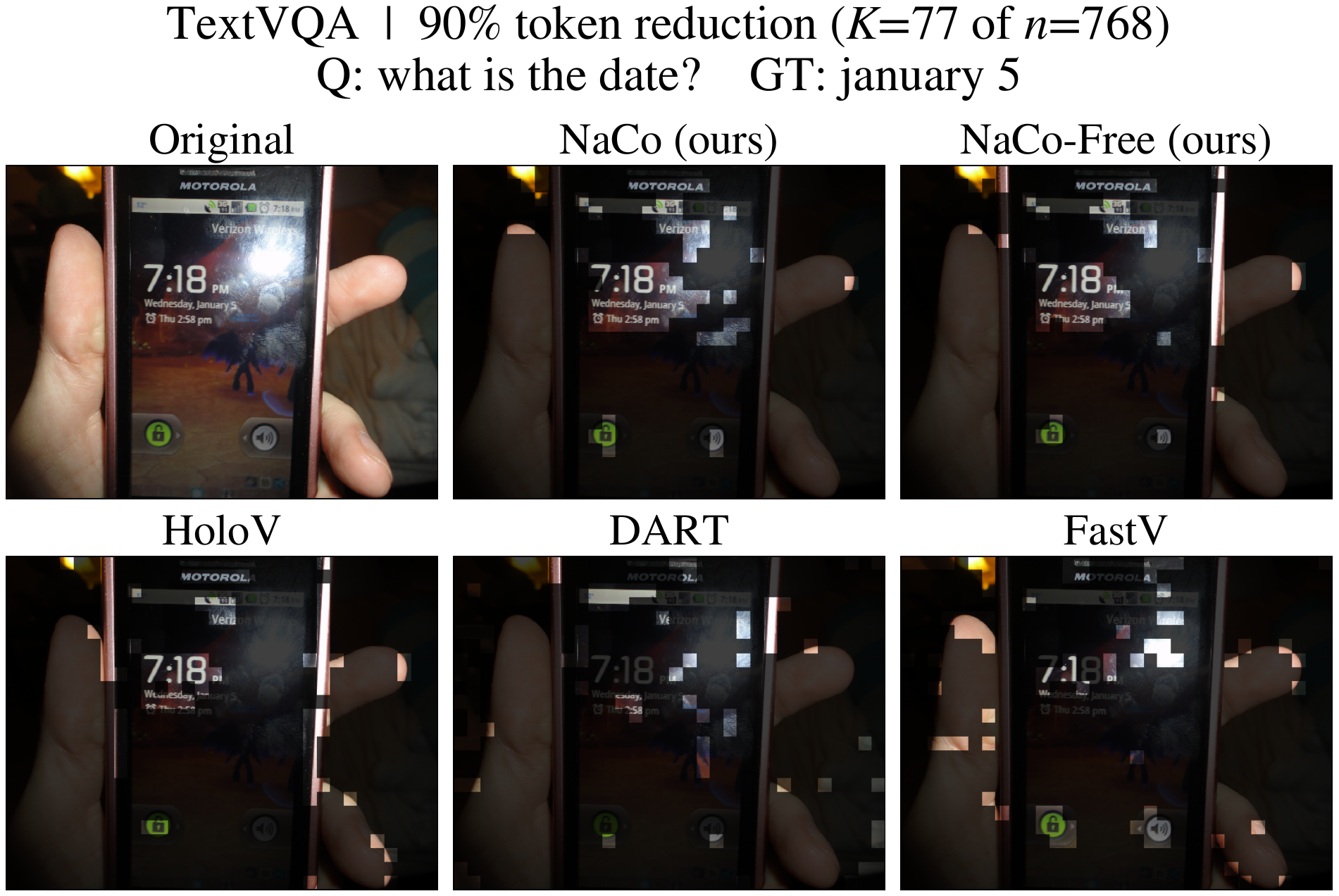}
  \caption{\textbf{Qualitative token selection} at $90\%$ reduction (retained tokens shown at full brightness). Only NaCo and NaCo-Free preserve the small date line beneath the clock digits.}
  \label{fig:qual-main}
\end{figure}

\paragraph{Duplication penalty and unit smoothing (Q1).}
Removing the duplication penalty ($\beta{=}0$, Table~\ref{tab:wo}) lowers accuracy on DocVQA and TextVQA by $6.6$ and $5.7$ points at $90\%$ reduction, by $8.9$ and $7.0$ points at $75\%$, and by $2.0$ and $5.0$ points at $50\%$, all well outside the $95\%$ bootstrap tie intervals (Appendix~\ref{app:wo-more}).
Because unit smoothing assigns one shared score to every token in a unit, setting $\beta{=}0$ admits entire clusters at once and crowds out high-attribution singletons (\S\ref{sec:function}), so the drop is smallest on singleton-rich MMBench.
While unpenalized top-$K$ performs well under an exact oracle, $\beta{>}0$ prevents estimation noise in a predicted score from accumulating within one redundant cluster (Appendices~\ref{app:rules} and~\ref{app:beta}).
Omitting unit smoothing alone (\emph{w/o unit smoothing}) causes a minor drop ($<0.2$ points) when $\beta{=}1$ remains active, as neighborhood duplication $d_i$ still suppresses cluster interiors on the continuous backbone (and defines discrete unit duplication in Eq.~\ref{eq:dupdisc}).

\paragraph{Distilled scorer and frozen backbone (Q2).}
Training the scorer on randomized teacher labels reduces accuracy by $0.5$--$1.2$ points, while replacing it with raw token norm (\emph{w/o scorer}, \ie, NaCo-Free) costs $2.9$ points on DocVQA and matches accuracy on scene text and natural images, confirming that distilled relevance primarily benefits fine-grained localized evidence.
Finally, co-adapting the backbone via last-layer LoRA (\emph{w/ co-adaptation}) offers no gain over keeping the backbone frozen (Appendix~\ref{app:coadapt}).

\subsection{Qualitative Analysis}
\label{sec:qualitative}

Figure~\ref{fig:qual-main} visualizes retained tokens at $90\%$ reduction on a TextVQA image where the queried date appears as a dim line beneath bright clock digits.
HoloV, DART, and FastV spend most of their budget on the redundant digits or image borders and miss the date line entirely.
By balancing unit importance against local duplication, both NaCo and NaCo-Free sample the large digits sparsely and preserve the singleton-rich date line, with NaCo-Free doing so without reading the question.
Document examples in Appendix~\ref{app:qualitative} exhibit the same pattern: NaCo preserves intact answer-bearing text lines, whereas DART allocates tokens to blank margins and FastV clusters along page borders.

\section{Conclusion}
\label{sec:conclusion}

We studied visual context compression for native MLLMs across both continuous-token and discrete-token models and identified two properties governing native token selection: visual tokens organize into clusters and singletons of highly uneven size (the Cluster--Singleton Structure), whereas cross-modal query relevance is virtually absent at the input and emerges only in deeper backbone layers.
Based on these findings, we proposed NaCo, which combines deep-to-input gradient attribution distillation, atomic-unit score smoothing, and single-pass duplication-penalized selection for a frozen backbone, alongside NaCo-Free, a training-free variant driven solely by intrinsic token statistics.
Extensive experiments across six benchmarks on SenseNova-U1-8B and LongCat-Next-74B show that both variants consistently surpass adapted compression baselines, with margins growing as compression becomes more aggressive.
Limitations and future directions are discussed in Appendix~\ref{app:limitations}.

{
    \small
    \bibliographystyle{ieeenat_fullname}
    \bibliography{references}

\begin{thebibliography}{51}
\providecommand{\natexlab}[1]{#1}
\providecommand{\url}[1]{\texttt{#1}}
\expandafter\ifx\csname urlstyle\endcsname\relax
  \providecommand{\doi}[1]{doi: #1}\else
  \providecommand{\doi}{doi: \begingroup \urlstyle{rm}\Url}\fi

\bibitem[Alayrac et~al.(2022)Alayrac, Donahue, Luc, Miech, Barr, Hasson, Lenc, Mensch, Millican, Reynolds, et~al.]{flamingo}
Jean-Baptiste Alayrac, Jeff Donahue, Pauline Luc, Antoine Miech, Iain Barr, Yana Hasson, Karel Lenc, Arthur Mensch, Katie Millican, Malcolm Reynolds, et~al.
\newblock {Flamingo}: A visual language model for few-shot learning.
\newblock In \emph{NeurIPS}, 2022.

\bibitem[Alvar et~al.(2025)Alvar, Singh, Akbari, and Zhang]{divprune}
Saeed~Ranjbar Alvar, Gursimran Singh, Mohammad Akbari, and Yong Zhang.
\newblock {DivPrune}: Diversity-based visual token pruning for large multimodal models.
\newblock In \emph{CVPR}, 2025.

\bibitem[An et~al.(2026)An, Lu, Dong, Wang, Li, Fei, et~al.]{nativeroadmap}
Siyu An, Junru Lu, Junnan Dong, Qiufeng Wang, Yinghui Li, Weizhi Fei, et~al.
\newblock Toward native multimodal modeling: A roadmap.
\newblock \emph{arXiv preprint arXiv:2605.25343}, 2026.

\bibitem[Bavishi et~al.(2023)Bavishi, Elsen, Hawthorne, Nye, Odena, Somani, and Ta{\c{s}}{\i}rlar]{fuyu}
Rohan Bavishi, Erich Elsen, Curtis Hawthorne, Maxwell Nye, Augustus Odena, Arushi Somani, and Sa{\u{g}}nak Ta{\c{s}}{\i}rlar.
\newblock {Fuyu-8B}: A multimodal architecture for {AI} agents.
\newblock \url{https://www.adept.ai/blog/fuyu-8b}, 2023.
\newblock Adept AI blog.

\bibitem[Bolya et~al.(2023)Bolya, Fu, Dai, Zhang, Feichtenhofer, and Hoffman]{tome}
Daniel Bolya, Cheng-Yang Fu, Xiaoliang Dai, Peizhao Zhang, Christoph Feichtenhofer, and Judy Hoffman.
\newblock Token merging: Your {ViT} but faster.
\newblock In \emph{ICLR}, 2023.

\bibitem[Carbonell and Goldstein(1998)]{mmr}
Jaime Carbonell and Jade Goldstein.
\newblock The use of {MMR}, diversity-based reranking for reordering documents and producing summaries.
\newblock In \emph{SIGIR}, 1998.

\bibitem[Cha et~al.(2024)Cha, Kang, Mun, and Roh]{honeybee}
Junbum Cha, Wooyoung Kang, Jonghwan Mun, and Byungseok Roh.
\newblock {Honeybee}: Locality-enhanced projector for multimodal {LLM}.
\newblock In \emph{CVPR}, 2024.

\bibitem[{Chameleon Team}(2024)]{chameleon}
{Chameleon Team}.
\newblock {Chameleon}: Mixed-modal early-fusion foundation models.
\newblock \emph{arXiv preprint arXiv:2405.09818}, 2024.

\bibitem[Chen et~al.(2024)Chen, Zhao, Liu, Bai, Lin, Zhou, and Chang]{fastv}
Liang Chen, Haozhe Zhao, Tianyu Liu, Shuai Bai, Junyang Lin, Chang Zhou, and Baobao Chang.
\newblock An image is worth 1/2 tokens after layer 2: Plug-and-play inference acceleration for large vision-language models.
\newblock In \emph{ECCV}, 2024.

\bibitem[Cho et~al.(2026)Cho, Lee, Hayat, Hwang, Porikli, and Choi]{floc}
Janghoon Cho, Jungsoo Lee, Munawar Hayat, Kyuwoong Hwang, Fatih Porikli, and Sungha Choi.
\newblock {FLoC}: Facility location-based efficient visual token compression for long video understanding.
\newblock In \emph{ICLR}, 2026.

\bibitem[Deng et~al.(2025)Deng, Li, Zhou, and He]{scope}
Jinhong Deng, Wen Li, Joey~Tianyi Zhou, and Yang He.
\newblock {SCOPE}: Saliency-coverage oriented token pruning for efficient multimodel {LLMs}.
\newblock In \emph{NeurIPS}, 2025.

\bibitem[Diao et~al.(2024)Diao, Cui, Li, Wang, Lu, and Wang]{eve}
Haiwen Diao, Yufeng Cui, Xiaotong Li, Yueze Wang, Huchuan Lu, and Xinlong Wang.
\newblock Unveiling encoder-free vision-language models.
\newblock In \emph{NeurIPS}, 2024.

\bibitem[Diao et~al.(2026)Diao, Wu, Deng, et~al.]{sensenova}
Haiwen Diao, Penghao Wu, Hanming Deng, et~al.
\newblock {SenseNova-U1}: Unifying multimodal understanding and generation with {NEO-unify} architecture.
\newblock \emph{arXiv preprint arXiv:2605.12500}, 2026.

\bibitem[Fu et~al.(2025)Fu, Chen, Shen, Qin, Zhang, Lin, et~al.]{mme}
Chaoyou Fu, Peixian Chen, Yunhang Shen, Yulei Qin, Mengdan Zhang, Xu Lin, et~al.
\newblock {MME}: A comprehensive evaluation benchmark for multimodal large language models.
\newblock In \emph{NeurIPS Datasets and Benchmarks Track}, 2025.

\bibitem[Hu et~al.(2024)Hu, Dou, Li, Kamath, Peng, and Chang]{mqt}
Wenbo Hu, Zi-Yi Dou, Liunian~Harold Li, Amita Kamath, Nanyun Peng, and Kai-Wei Chang.
\newblock Matryoshka query transformer for large vision-language models.
\newblock In \emph{NeurIPS}, 2024.

\bibitem[Hudson and Manning(2019)]{gqa}
Drew~A. Hudson and Christopher~D. Manning.
\newblock {GQA}: A new dataset for real-world visual reasoning and compositional question answering.
\newblock In \emph{CVPR}, 2019.

\bibitem[Krause and Golovin(2014)]{krause2014submodular}
Andreas Krause and Daniel Golovin.
\newblock Submodular function maximization.
\newblock In \emph{Tractability: Practical Approaches to Hard Problems}. Cambridge University Press, 2014.

\bibitem[Lee et~al.(2022)Lee, Kim, Kim, Cho, and Han]{lee2022autoregressive}
Doyup Lee, Chiheon Kim, Saehoon Kim, Minsu Cho, and Wook-Shin Han.
\newblock Autoregressive image generation using residual quantization.
\newblock In \emph{CVPR}, 2022.

\bibitem[Li et~al.(2023{\natexlab{a}})Li, Li, Savarese, and Hoi]{blip2}
Junnan Li, Dongxu Li, Silvio Savarese, and Steven Hoi.
\newblock {BLIP-2}: Bootstrapping language-image pre-training with frozen image encoders and large language models.
\newblock In \emph{ICML}, 2023{\natexlab{a}}.

\bibitem[Li et~al.(2025)Li, Yuan, Liu, Tang, Wang, Qin, Zhu, and Zhang]{tokenpacker}
Wentong Li, Yuqian Yuan, Jian Liu, Dongqi Tang, Song Wang, Jie Qin, Jianke Zhu, and Lei Zhang.
\newblock {TokenPacker}: Efficient visual projector for multimodal {LLM}.
\newblock \emph{IJCV}, 133:\penalty0 6794--6812, 2025.

\bibitem[Li et~al.(2023{\natexlab{b}})Li, Du, Zhou, Wang, Zhao, and Wen]{pope}
Yifan Li, Yifan Du, Kun Zhou, Jinpeng Wang, Wayne~Xin Zhao, and Ji-Rong Wen.
\newblock Evaluating object hallucination in large vision-language models.
\newblock In \emph{EMNLP}, 2023{\natexlab{b}}.

\bibitem[Liang et~al.(2022)Liang, Ge, Tong, Song, Wang, and Xie]{evit}
Youwei Liang, Chongjian Ge, Zhan Tong, Yibing Song, Jue Wang, and Pengtao Xie.
\newblock Not all patches are what you need: Expediting vision transformers via token reorganizations.
\newblock In \emph{ICLR}, 2022.

\bibitem[Lin et~al.(2025)Lin, Lin, Lin, and Ji]{vtw}
Zhihang Lin, Mingbao Lin, Luxi Lin, and Rongrong Ji.
\newblock Boosting multimodal large language models with visual tokens withdrawal for rapid inference.
\newblock In \emph{AAAI}, 2025.

\bibitem[Liu et~al.(2023)Liu, Li, Wu, and Lee]{llava}
Haotian Liu, Chunyuan Li, Qingyang Wu, and Yong~Jae Lee.
\newblock Visual instruction tuning.
\newblock In \emph{NeurIPS}, 2023.

\bibitem[Liu et~al.(2024)Liu, Duan, Zhang, Li, Zhang, Zhao, et~al.]{mmbench}
Yuan Liu, Haodong Duan, Yuanhan Zhang, Bo Li, Songyang Zhang, Wangbo Zhao, et~al.
\newblock {MMBench}: Is your multi-modal model an all-around player?
\newblock In \emph{ECCV}, 2024.

\bibitem[Luo et~al.(2025)Luo, Yang, Dou, Wang, Liu, Dai, Qiao, and Zhu]{monointernvl}
Gen Luo, Xue Yang, Wenhan Dou, Zhaokai Wang, Jiawen Liu, Jifeng Dai, Yu Qiao, and Xizhou Zhu.
\newblock Mono-{InternVL}: Pushing the boundaries of monolithic multimodal large language models with endogenous visual pre-training.
\newblock In \emph{CVPR}, 2025.

\bibitem[Mathew et~al.(2021)Mathew, Karatzas, and Jawahar]{docvqa}
Minesh Mathew, Dimosthenis Karatzas, and C.~V. Jawahar.
\newblock {DocVQA}: A dataset for {VQA} on document images.
\newblock In \emph{WACV}, 2021.

\bibitem[{Meituan LongCat Team}(2026)]{longcat}
{Meituan LongCat Team}.
\newblock {LongCat-Next}: Lexicalizing modalities as discrete tokens.
\newblock \emph{arXiv preprint arXiv:2603.27538}, 2026.

\bibitem[Rao et~al.(2021)Rao, Zhao, Liu, Lu, Zhou, and Hsieh]{dynamicvit}
Yongming Rao, Wenliang Zhao, Benlin Liu, Jiwen Lu, Jie Zhou, and Cho-Jui Hsieh.
\newblock {DynamicViT}: Efficient vision transformers with dynamic token sparsification.
\newblock In \emph{NeurIPS}, 2021.

\bibitem[Shang et~al.(2025)Shang, Cai, Xu, Lee, and Yan]{prumerge}
Yuzhang Shang, Mu Cai, Bingxin Xu, Yong~Jae Lee, and Yan Yan.
\newblock {LLaVA-PruMerge}: Adaptive token reduction for efficient large multimodal models.
\newblock In \emph{ICCV}, 2025.

\bibitem[Singh et~al.(2019)Singh, Natarajan, Shah, Jiang, Chen, Batra, Parikh, and Rohrbach]{textvqa}
Amanpreet Singh, Vivek Natarajan, Meet Shah, Yu Jiang, Xinlei Chen, Dhruv Batra, Devi Parikh, and Marcus Rohrbach.
\newblock Towards {VQA} models that can read.
\newblock In \emph{CVPR}, 2019.

\bibitem[Sundararajan et~al.(2017)Sundararajan, Taly, and Yan]{intgrad}
Mukund Sundararajan, Ankur Taly, and Qiqi Yan.
\newblock Axiomatic attribution for deep networks.
\newblock In \emph{ICML}, 2017.

\bibitem[Tang et~al.(2025)Tang, Xu, Lu, Zhang, Zhao, Hai, and Zheng]{tang2025perceptioncompressortrainingfreeprompt}
Jiwei Tang, Jin Xu, Tingwei Lu, Zhicheng Zhang, Yiming Zhao, Lin Hai, and Hai-Tao Zheng.
\newblock Perception compressor: A training-free prompt compression framework in long context scenarios.
\newblock \emph{arXiv preprint arXiv:2409.19272}, 2025.

\bibitem[Tang et~al.(2026{\natexlab{a}})Tang, Huang, Zhang, Zhang, Yu, Zheng, Meng, and Yin]{tang2026positionbiasshiftingcontext}
Jiwei Tang, Zhijing Huang, Xinyu Zhang, Chen~Jason Zhang, Jianxing Yu, Libin Zheng, Rui Meng, and Jian Yin.
\newblock Beyond position bias: Shifting context compression from position-driven to semantic-driven.
\newblock \emph{arXiv preprint arXiv:2605.09463}, 2026{\natexlab{a}}.

\bibitem[Tang et~al.(2026{\natexlab{b}})Tang, Liu, Zhang, Lv, Zhao, Lu, Liu, Chen, Yuan, Zheng, Su, and Zheng]{tang2026readhumancompressingcontext}
Jiwei Tang, Shilei Liu, Zhicheng Zhang, Qingsong Lv, Runsong Zhao, Tingwei Lu, Langming Liu, Haibin Chen, Yujin Yuan, Hai-Tao Zheng, Wenbo Su, and Bo Zheng.
\newblock Read as human: Compressing context via parallelizable close reading and skimming.
\newblock \emph{arXiv preprint arXiv:2602.01840}, 2026{\natexlab{b}}.

\bibitem[Tang et~al.(2026{\natexlab{c}})Tang, Liu, Zhang, Yuan, Zheng, Su, and Zheng]{comi}
Jiwei Tang, Shilei Liu, Zhicheng Zhang, Yujin Yuan, Libin Zheng, Wenbo Su, and Bo Zheng.
\newblock {COMI}: Coarse-to-fine context compression via marginal information gain.
\newblock In \emph{ICLR}, 2026{\natexlab{c}}.

\bibitem[Tang et~al.(2026{\natexlab{d}})Tang, Zhang, Wu, Ye, Bai, Wang, Lu, Hai, Zhao, Zheng, and Kim]{tang2026gmsaenhancingcontextcompression}
Jiwei Tang, Zhicheng Zhang, Shunlong Wu, Jingheng Ye, Lichen Bai, Zitai Wang, Tingwei Lu, Lin Hai, Yiming Zhao, Hai-Tao Zheng, and Hong-Gee Kim.
\newblock {GMSA}: Enhancing context compression via group merging and layer semantic alignment.
\newblock \emph{arXiv preprint arXiv:2505.12215}, 2026{\natexlab{d}}.

\bibitem[Tong et~al.(2024)Tong, Brown, Wu, Woo, Middepogu, Akula, et~al.]{cambrian}
Shengbang Tong, Ellis Brown, Penghao Wu, Sanghyun Woo, Manoj Middepogu, Sai~Charitha Akula, et~al.
\newblock {Cambrian-1}: A fully open, vision-centric exploration of multimodal {LLMs}.
\newblock In \emph{NeurIPS}, 2024.

\bibitem[Wang et~al.(2024)Wang, Zhang, Luo, Sun, Cui, Wang, Zhang, Wang, Li, Yu, et~al.]{emu3}
Xinlong Wang, Xiaosong Zhang, Zhengxiong Luo, Quan Sun, Yufeng Cui, Jinsheng Wang, Fan Zhang, Yueze Wang, Zhen Li, Qiying Yu, et~al.
\newblock {Emu3}: Next-token prediction is all you need.
\newblock \emph{arXiv preprint arXiv:2409.18869}, 2024.

\bibitem[Wen et~al.(2025)Wen, Gao, Wang, Zhang, Zhang, Li, He, and Zhang]{dart}
Zichen Wen, Yifeng Gao, Shaobo Wang, Junyuan Zhang, Qintong Zhang, Weijia Li, Conghui He, and Linfeng Zhang.
\newblock Stop looking for important tokens in multimodal language models: Duplication matters more.
\newblock In \emph{EMNLP}, 2025.

\bibitem[Wu et~al.(2025)Wu, Zhang, Chen, Tang, Li, Fang, et~al.]{vilau}
Yecheng Wu, Zhuoyang Zhang, Junyu Chen, Haotian Tang, Dacheng Li, Yunhao Fang, et~al.
\newblock {VILA-U}: A unified foundation model integrating visual understanding and generation.
\newblock In \emph{ICLR}, 2025.

\bibitem[Xie et~al.(2025)Xie, Mao, Bai, Zhang, Wang, Lin, et~al.]{showo}
Jinheng Xie, Weijia Mao, Zechen Bai, David~Junhao Zhang, Weihao Wang, Kevin~Qinghong Lin, et~al.
\newblock {Show-o}: One single transformer to unify multimodal understanding and generation.
\newblock In \emph{ICLR}, 2025.

\bibitem[Xing et~al.(2025)Xing, Huang, Dong, Lu, Zhang, Zang, et~al.]{pyramiddrop}
Long Xing, Qidong Huang, Xiaoyi Dong, Jiajie Lu, Pan Zhang, Yuhang Zang, et~al.
\newblock {PyramidDrop}: Accelerating your large vision-language models via pyramid visual redundancy reduction.
\newblock In \emph{CVPR}, 2025.

\bibitem[Yang et~al.(2025)Yang, Chen, Tian, Wang, Li, Yu, and Jia]{visionzip}
Senqiao Yang, Yukang Chen, Zhuotao Tian, Chengyao Wang, Jingyao Li, Bei Yu, and Jiaya Jia.
\newblock {VisionZip}: Longer is better but not necessary in vision language models.
\newblock In \emph{CVPR}, 2025.

\bibitem[Yao et~al.(2024)Yao, Li, Ren, Wang, Liu, Sun, and Hou]{deco}
Linli Yao, Lei Li, Shuhuai Ren, Lean Wang, Yuanxin Liu, Xu Sun, and Lu Hou.
\newblock {DeCo}: Decoupling token compression from semantic abstraction in multimodal large language models.
\newblock \emph{arXiv preprint arXiv:2405.20985}, 2024.

\bibitem[Ye et~al.(2025{\natexlab{a}})Ye, Wu, Lin, and Zhou]{fitprune}
Weihao Ye, Qiong Wu, Wenhao Lin, and Yiyi Zhou.
\newblock Fit and prune: Fast and training-free visual token pruning for multi-modal large language models.
\newblock In \emph{AAAI}, 2025{\natexlab{a}}.

\bibitem[Ye et~al.(2025{\natexlab{b}})Ye, Gan, Huang, Ge, and Tang]{voco}
Xubing Ye, Yukang Gan, Xiaoke Huang, Yixiao Ge, and Yansong Tang.
\newblock {VoCo-LLaMA}: Towards vision compression with large language models.
\newblock In \emph{CVPR}, 2025{\natexlab{b}}.

\bibitem[Zhang et~al.(2025{\natexlab{a}})Zhang, Liu, Li, Lu, Zhang, Pan, She, and Zhang]{cdpruner}
Qizhe Zhang, Mengzhen Liu, Lichen Li, Ming Lu, Yuan Zhang, Junwen Pan, Qi She, and Shanghang Zhang.
\newblock Beyond attention or similarity: Maximizing conditional diversity for token pruning in {MLLMs}.
\newblock In \emph{NeurIPS}, 2025{\natexlab{a}}.

\bibitem[Zhang et~al.(2025{\natexlab{b}})Zhang, Fan, Ma, Zheng, Huang, Cheng, et~al.]{sparsevlm}
Yuan Zhang, Chun-Kai Fan, Junpeng Ma, Wenzhao Zheng, Tao Huang, Kuan Cheng, et~al.
\newblock {SparseVLM}: Visual token sparsification for efficient vision-language model inference.
\newblock In \emph{ICML}, 2025{\natexlab{b}}.

\bibitem[Zhou et~al.(2025)Zhou, Yu, Babu, Tirumala, Yasunaga, Shamis, et~al.]{transfusion}
Chunting Zhou, Lili Yu, Arun Babu, Kushal Tirumala, Michihiro Yasunaga, Leonid Shamis, et~al.
\newblock {Transfusion}: Predict the next token and diffuse images with one multi-modal model.
\newblock In \emph{ICLR}, 2025.

\bibitem[Zou et~al.(2025)Zou, Lu, Wang, Yan, Lyu, Zheng, Zhang, and Hu]{holov}
Xin Zou, Di Lu, Yizhou Wang, Yibo Yan, Yuanhuiyi Lyu, Xu Zheng, Linfeng Zhang, and Xuming Hu.
\newblock Don't just chase ``highlighted tokens'' in {MLLMs}: Revisiting visual holistic context retention.
\newblock In \emph{NeurIPS}, 2025.

\end{thebibliography}
}

% (compiled here so that the main paper's "Appendix X" references resolve; split the PDF after the references)
\clearpage
\setcounter{page}{1}
% Restart the review line numbers at 1 for the supplementary material: offset the displayed number only,
% so that lineno's internal counter stays monotonic and its two-column left/right placement remains correct.
\ifcsname c@linenumber\endcsname \xdef\AppLineOffset{\the\value{linenumber}}\fi
\gdef\thelinenumber{\fillzeros[3]{\numexpr\value{linenumber}-\AppLineOffset\relax}}
\maketitlesupplementary
\appendix
% Appendix float pages: let a page-sized figure or table form its own page as soon as it is reached,
% instead of waiting for the end of the document (cvpr.sty requires 99% filled float pages).
\renewcommand{\dblfloatpagefraction}{0.85}
\renewcommand{\floatpagefraction}{0.85}

\newcommand{\apptocsec}[2]{\par\noindent\hyperref[#1]{\textbf{\ref*{#1}\enspace #2}}\dotfill\pageref*{#1}\par\vspace{1pt}}
\newcommand{\apptocsub}[2]{\par\noindent\hspace{1.2em}\hyperref[#1]{\ref*{#1}\enspace #2}\dotfill\pageref*{#1}\par}

\noindent{\large\textbf{Contents}}\par\smallskip
\apptocsec{app:related}{Extended Related Work}
\apptocsub{app:related-native}{Native Multimodal Models}
\apptocsub{app:related-compression}{Visual Context Compression}
\apptocsub{app:related-naco}{Relation to NaCo}
\apptocsec{app:sec-structure}{Redundancy and Relevance (Section~\ref*{sec:structure})}
\apptocsub{app:phenomenon}{The Phenomenon at a Glance}
\apptocsub{app:chaining}{Clustering Operators and Thresholds}
\apptocsub{app:nulls}{Null Models}
\apptocsub{app:rvq}{The Discrete Structure in RVQ Code Space}
\apptocsub{app:density}{Density-Matched Control}
\apptocsub{app:lift}{Attribution Lift and Causal Deletion}
\apptocsub{app:signals}{Input-Side Question Signals}
\apptocsec{app:sec-method}{Method Details (Section~\ref*{sec:method})}
\apptocsub{app:algorithm}{Inference Procedure}
\apptocsub{app:repro}{Scorer Architecture, Training, and Cost}
\apptocsub{app:teacher}{Teacher Choice for the Importance Scorer}
\apptocsub{app:freedisc}{Discrete Training-Free Signal and Selection}
\apptocsec{app:sec-protocol}{Evaluation Protocol and Baselines (Section~\ref*{sec:setup})}
\apptocsub{app:eval}{Evaluation Protocol and Audits}
\apptocsub{app:baselines}{Baseline Adaptation to Native Backbones}
\apptocsub{app:compute}{Compute Accounting}
\apptocsec{app:sec-results}{Extended Results (Sections~\ref*{sec:main} and~\ref*{sec:ablation})}
\apptocsub{app:diversity}{Diversity-Based Baselines}
\apptocsub{app:gqa}{Why the GQA Margins Are Statistical Ties}
\apptocsub{app:wo-more}{Ablations at 75\% and 50\% Reduction}
\apptocsub{app:coadapt}{Backbone Co-Adaptation}
\apptocsub{app:signalfull}{Per-Token Signals at Full Scale}
\apptocsub{app:rules}{The Selection-Rule Family}
\apptocsub{app:beta}{$\beta$ Dose--Response}
\apptocsub{app:tauk}{Threshold and Neighborhood Sweeps}
\apptocsub{app:qualitative}{Qualitative Selection Maps}
\apptocsec{app:limitations}{Limitations and Future Work}
\bigskip

\section{Extended Related Work}
\label{app:related}

This appendix expands Section~\ref{sec:related}, reviewing native multimodal architectures, the four categories of visual context compression with their strengths and limitations on native backbones, and how NaCo differs from each.

\subsection{Native Multimodal Models}
\label{app:related-native}
Most multimodal large language models (MLLMs) follow an adapter-based design: a pretrained vision encoder extracts image features, and a cross-modal projector maps them into the embedding space of a language model~\citep{flamingo,blip2,llava}.
Native MLLMs remove this two-stage interface and model images and text jointly within a single backbone and a unified representation space~\citep{nativeroadmap}.
Existing native models fall into two main types.
Continuous-token models embed image patches, or the latents of a visual autoencoder, into real-valued vectors via a lightweight linear or convolutional projection~\citep{fuyu,eve,transfusion,monointernvl,sensenova}.
Discrete-token models quantize image patches into codebook indices merged with the text vocabulary~\citep{chameleon,emu3,showo}, with recent visual tokenizers representing each patch as a coarse-to-fine stack of residual vector-quantized (RVQ) codes~\citep{lee2022autoregressive,vilau,longcat}.
To the best of our knowledge, prior work has not analyzed how visual tokens distribute in native spaces or what that structure implies for compression.
We examine one representative model of each type: continuous-token SenseNova-U1-8B~\citep{sensenova} and discrete-token LongCat-Next-74B~\citep{longcat}.

\subsection{Visual Context Compression}
\label{app:related-compression}
Compression methods for adapter-based MLLMs fall into four categories according to their compression signal; below we summarize their mechanisms and limitations when transferred directly to native MLLM backbones.

\paragraph{Encoder-side compression.}
Within a dedicated vision encoder, tokens can be merged by feature similarity~\citep{tome} or pruned using learned saliency and class-token attention~\citep{dynamicvit,evit,prumerge,visionzip}.
These approaches are computationally inexpensive and query-agnostic, but they rely on internal encoder attention that native MLLMs without a separate vision encoder stage do not expose at the input.

\paragraph{Projector-side compression.}
At the cross-modal projector, learned query resamplers or spatial pooling modules condense encoder features into a compact token budget~\citep{flamingo,blip2,honeybee,tokenpacker,deco,mqt}.
While effective at high compression ratios, they require joint backbone training and depend on a projector stage absent in native MLLMs.

\paragraph{LLM-side compression.}
Inside the language decoder, visual tokens are pruned according to early-layer text-to-visual attention~\citep{fastv,sparsevlm,pyramiddrop,fitprune}, withdrawn after an intermediate layer~\citep{vtw}, or condensed into learned summary tokens~\citep{voco}.
Early attention ranking adapts to each query without training, yet presupposes that shallow layers already align text and visual tokens, a property provided by cross-modal projectors.
Even when adapted to native backbones, early attention-ranked methods degrade toward random selection (Section~\ref{sec:main}), as cross-modal relevance emerges only in deeper native layers (Section~\ref{sec:structure}).

\paragraph{Redundancy- and coverage-based compression.}
Recent methods prioritize visual diversity or coverage instead, retaining tokens least duplicated by pivot tokens~\citep{dart}, distributing budgets across image crops~\citep{holov}, or selecting maximally diverse subsets unconditionally~\citep{divprune} or conditioned on instruction relevance~\citep{cdpruner}.
Related set-coverage selectors optimize submodular objectives greedily, including facility-location video compression in FLoC~\citep{floc} and saliency-weighted coverage gains in SCOPE~\citep{scope}.
NaCo's duplication-penalized objective is also related to maximal marginal relevance (MMR)~\citep{mmr}, which iteratively rescores candidates against the growing selected set.
Unlike pairwise or greedy sequential selectors, NaCo models the multi-token atomic units of the native space directly and selects all $K$ tokens in a single pass.
Appendix~\ref{app:diversity} compares NaCo against DivPrune and CDPruner across all compression ratios, and Appendix~\ref{app:rules} compares our single-pass rule against submodular facility location and sequential MMR.

\subsection{Relation to NaCo}
\label{app:related-naco}
NaCo requires neither a vision encoder nor a projector.
Its treatment of redundancy follows from the Cluster--Singleton Structure of native representation spaces (Q1), allocating budget over atomic units rather than isolated tokens or pairwise distances.
Its treatment of task relevance addresses input-side query blindness (Q2) by distilling deep gradient attribution from the backbone into a lightweight input-side scorer.
NaCo unifies both components in a single-pass selection objective while keeping the backbone frozen (Q3).
Although the resulting selection rule could in principle be applied to adapter-based MLLMs, its design directly addresses the two properties specific to native models: multi-token atomic units and the absence of pre-aligned cross-modal input embeddings.

\section{Further Analyses of Redundancy and Relevance}
\label{app:sec-structure}

This appendix provides supporting evidence for Section~\ref{sec:structure}: aggregate and spatial visualizations of the Cluster--Singleton phenomenon, clustering-operator and threshold sensitivity analyses, Gaussian null-model tests, RVQ code-space analyses on the discrete backbone, spatial density controls, attribution lift and causal deletion studies, and definitions of the five input-side query-aware signals.

\subsection{The Phenomenon at a Glance}
\label{app:phenomenon}

\begin{figure*}[!tb]
  \centering
  \includegraphics[width=\textwidth]{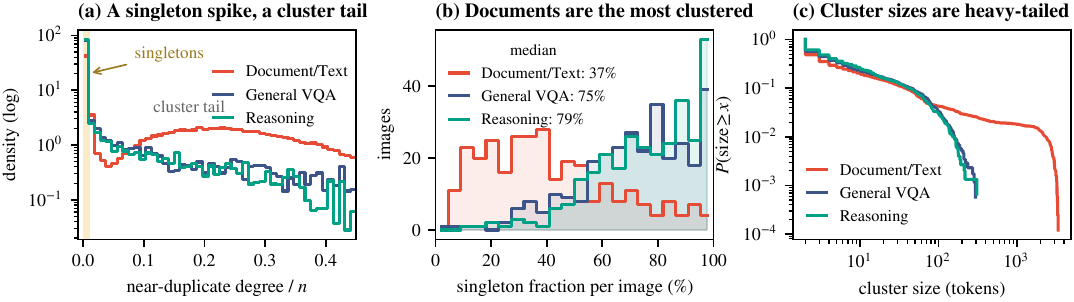}
  \caption{\textbf{Aggregate statistics of the Cluster--Singleton Structure} ($900$ training-pool images, SenseNova-U1-8B, $\tau{=}0.92$).
  \textbf{(a)}~Per-token near-duplicate degree is bimodal, separating into a singleton spike at zero and a cluster tail.
  \textbf{(b)}~Median singleton fraction per image across domains ($37\%$ on documents vs.\ $75$--$79\%$ on natural scenes).
  \textbf{(c)}~Cluster sizes follow a heavy-tailed distribution (maximum: $3{,}364$ tokens).}
  \label{fig:phenomenon-dist}
\end{figure*}

\begin{figure*}[!p]
  \centering
  \includegraphics[width=\textwidth]{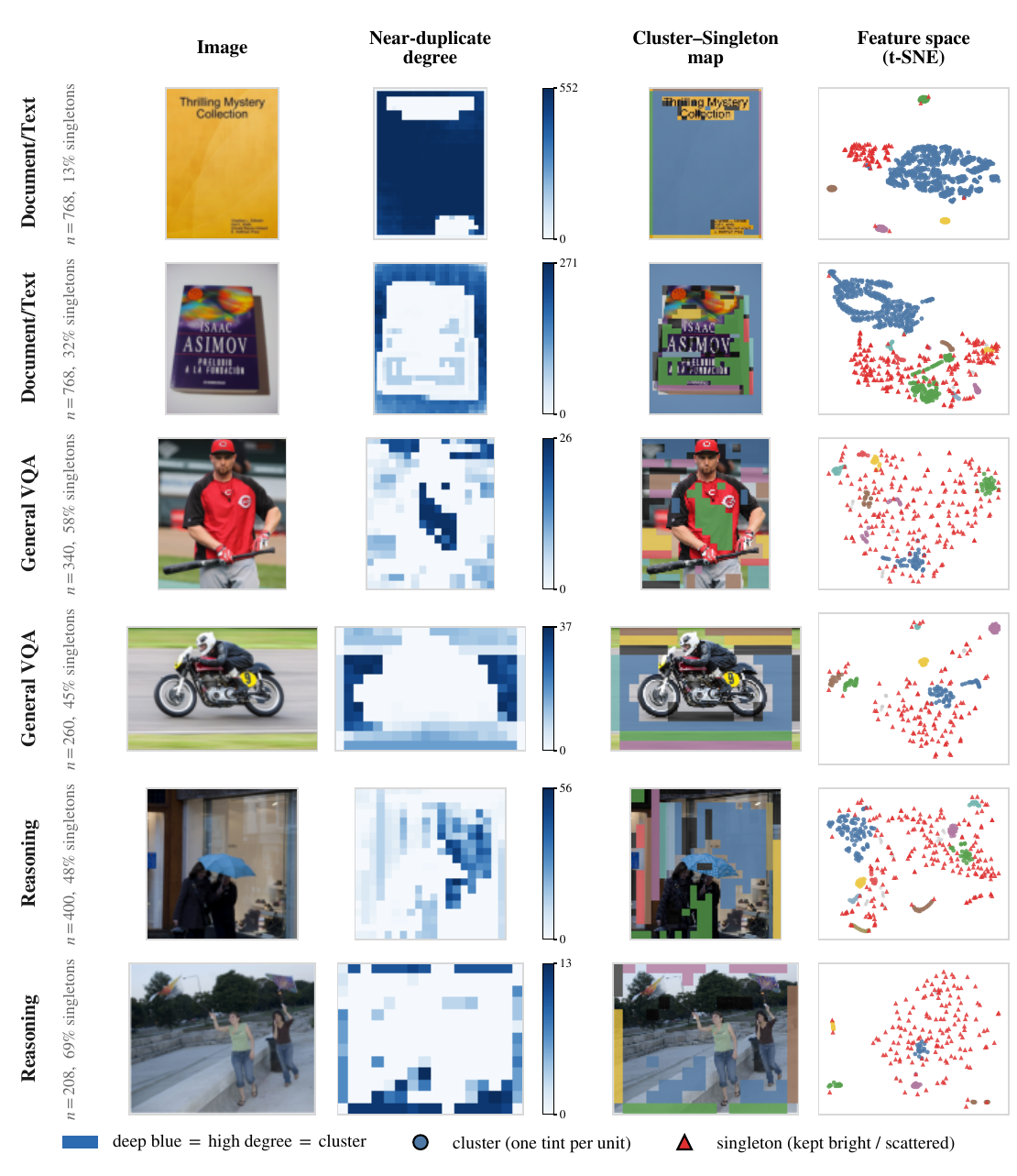}
  \caption{\textbf{Spatial and feature-space views of the Cluster--Singleton Structure} (SenseNova-U1-8B, $\tau{=}0.92$) across six images ordered from highest to lowest redundancy.
  Columns show: original image; per-patch near-duplicate degree (darker indicates more near-duplicates); Cluster--Singleton partition (clusters of $\ge8$ tokens shown in flat tints, smaller clusters dimmed, singletons at original brightness); and feature-space $t$-SNE (multi-token clusters appear as compact colored clouds, whereas isolated singletons scatter in red).}
  \label{fig:phenomenon-gallery}
\end{figure*}

Figures~\ref{fig:phenomenon-dist} and~\ref{fig:phenomenon-gallery} illustrate the raw token distribution across $900$ images ($300$ per domain) sampled from the scorer's training pool, alongside paired pixel-space and feature-space views of six representative images.

In Figure~\ref{fig:phenomenon-dist}, panel~(a) plots the per-token near-duplicate degree, defined as the fraction of tokens in the same image with cosine similarity at least $0.92$. The distribution is sharply bimodal, separating into a point mass at zero (singletons) and a broad tail of highly duplicated tokens (clusters), confirming that the cluster--singleton partition is well defined rather than a thresholding artifact.
Panel~(b) compares domains: the median singleton share per image rises from $37\%$ on documents to $75$--$79\%$ on natural scenes, matching the domain redundancy gradient in Section~\ref{sec:structure}.
Panel~(c) shows that cluster sizes are heavy-tailed, reaching up to $3{,}364$ tokens on high-resolution documents; a token-level selector without units can therefore spend thousands of slots on a single homogeneous surface.

Figure~\ref{fig:phenomenon-gallery} pairs these aggregate statistics with spatial and feature-space visualizations across six images spanning the redundancy spectrum.
The second column displays per-patch near-duplicate degree (darker regions indicate higher duplication).
The third column shows the resulting Cluster--Singleton partition: clusters of eight or more tokens are rendered in distinct flat tints, smaller clusters are dimmed, and singletons retain their original pixel intensity.
Uniform surfaces (sky, blank paper, grass, tabletops) collapse into single large units regardless of spatial extent, whereas informative content (printed text lines, faces, distinct objects) remains singleton.
The fourth column ($t$-SNE projection) confirms this separation in embedding space: clusters form compact clouds that can be represented sparsely, while singletons scatter broadly and must be preserved individually.

\subsection{Clustering Operators and Thresholds}
\label{app:chaining}

\begin{figure}[!htb]
  \centering
  \includegraphics[width=\columnwidth]{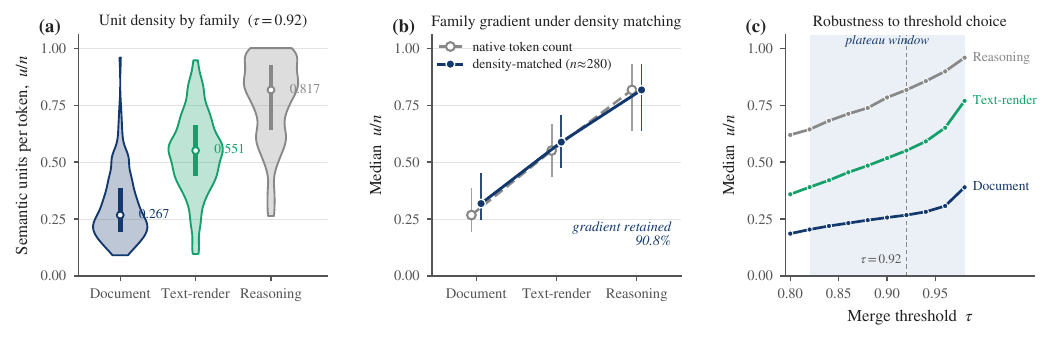}
  \caption{\textbf{Robustness of the atomic unit structure.}
  \textbf{(a)}~Unit ratio $u(I)$ by domain ($\tau{=}0.92$). \textbf{(b)}~The cross-domain redundancy gradient persists under spatial density matching ($90.8\%$ retained). \textbf{(c)}~Domain ordering remains stable across $\tau\in[0.82,0.98]$.}
  \label{fig:unit-stats}
\end{figure}

Across the $450$ analysis images at $\tau{=}0.92$, we compare six clustering operators: connected components (single linkage), complete linkage, average linkage, DBSCAN, HDBSCAN, and whitened-Euclidean average linkage.
To test for single-linkage chaining, we evaluate each connected component by the first percentile ($q_{01}$) of its within-component pairwise cosine similarities against a size-matched isotropic Gaussian reference blob calibrated to $\mathbb{E}[\cos\text{-to-center}]{=}0.92$ in $d{=}4096$ dimensions (yielding a reference $q_{01}{\approx}0.838$ at size $2048$).
Small components of $2$--$10$ tokens form genuinely tight clusters across all domains (median $q_{01}$ of $0.925$--$0.932$, with $90$--$97\%$ exceeding the reference).
By contrast, connected components exceeding $100$ tokens exhibit transitive chaining (median $q_{01}$ of $0.53$--$0.75$, with $0$--$35\%$ exceeding the reference; all $140$ document components above $500$ tokens fall below the reference in Table~\ref{tab:chaining-audit}).
Under complete linkage, which prevents chaining by construction, clusters larger than $100$ tokens account for only $9.9\%$ of all tokens.
Although multi-token cluster boundaries vary across operators (adjusted Rand index $0.071$ between connected components and complete linkage, while DBSCAN matches connected components at $0.995$), the singleton set is nearly invariant (Jaccard similarity $0.967$).
Switching from connected components to complete linkage shifts the pooled unit ratio from $0.470$ to $0.539$ and the overall cluster token share from $0.556$ to $0.533$, while breaking up chained giant components (largest-component share drops from $0.398$ to $0.063$).
Crucially, downstream NaCo selection is nearly invariant to the operator choice: replacing connected components (Eq.~\ref{eq:units-cc}) with complete linkage changes full-set accuracy at $90\%$ reduction by only $+0.15$ points on DocVQA ($56.08$ vs.\ $55.93$) and $-0.01$ on TextVQA, because the duplication score in Eq.~\ref{eq:dup} depends only on each token's $\nu$ nearest neighbors and ignores long-range chaining.
Figure~\ref{fig:unit-stats} shows unit ratios and threshold stability across $\tau\in[0.82,0.98]$.

\begin{table}[!htb]
  \centering
  \small
  \setlength{\tabcolsep}{5pt}
  \begin{tabular}{lrrrr}
    \toprule
    Size & \#Comp. & $q_{01}$ & Blob $q_{01}$ & Frac.\ $>$ blob \\
    \midrule
    2--10    & 4621 & 0.932 & 0.846 & 0.97 \\
    11--100  &  472 & 0.854 & 0.839 & 0.56 \\
    101--500 &   25 & 0.599 & 0.839 & 0.12 \\
    $>$500   &  140 & 0.527 & 0.838 & 0.00 \\
    \bottomrule
  \end{tabular}
  \caption{
    \textbf{Single-linkage chaining analysis} (document domain, connected components at $\tau{=}0.92$).
    Median within-component first-percentile cosine $q_{01}$ compared against a size-matched isotropic Gaussian reference blob in $d{=}4096$.
  }
  \label{tab:chaining-audit}
\end{table}

\subsection{Null Models}
\label{app:nulls}

To verify that the Cluster--Singleton Structure does not arise from generic high-dimensional geometry or anisotropy, we test three progressively stricter Gaussian null models, generating one synthetic token set per real image ($450$ images per null, matched in token count and embedding dimension): (i)~a norm-matched i.i.d.\ Gaussian preserving per-token $\ell_2$ norms without covariance structure; (ii)~a full-covariance Gaussian preserving empirical mean and covariance; and (iii)~a spectrum-matched Gaussian reproducing the exact empirical PCA eigenspectrum and principal axes to test narrow-cone explanations. We measure paired Cliff's $\delta$ between real and synthetic cluster token fractions at $\tau{=}0.92$. All three null models are decisively rejected (Table~\ref{tab:null-ladder}), yielding pooled Cliff's $\delta$ values of $0.987$--$0.989$: under every null, the median cluster fraction collapses to $0.000$ ($u{=}1.000$), compared with real medians of $0.759$, $0.551$, and $0.266$ on \emph{doc}, \emph{text}, and \emph{reason}, respectively.

The structure also persists after per-image mean centering, which reduces median cluster fractions by only $4.1\%$ (\emph{doc}), $21.4\%$ (\emph{text}), and $31.2\%$ (\emph{reason}). Although random cross-image token pairs on documents exhibit a positive mean cosine of $0.555$ in raw space ($13.2\%$ exceeding $0.92$), mean centering reduces cross-image pairs above $0.92$ to $0.2\%$ while leaving within-image clusters intact, confirming that shared global directions do not drive the partition. Appendix~\ref{app:rvq} presents analogous corpus-frequency null tests for discrete RVQ codewords on LongCat-Next.

\begin{table}[!htb]
\centering
\small
\begin{tabular}{@{}lcccc@{}}
\toprule
Gaussian null & doc & text & reason & pooled \\
\midrule
Norm-matched i.i.d. & $1.000$ & $1.000$ & $0.967$ & $0.989$ \\
Full-covariance & $1.000$ & $1.000$ & $0.967$ & $0.989$ \\
Spectrum-matched & $1.000$ & $1.000$ & $0.960$ & $0.987$ \\
\bottomrule
\end{tabular}
\caption{Paired Cliff's $\delta$ comparing real versus null cluster fractions at $\tau{=}0.92$; values near $1.0$ indicate near-complete separation between real images and all three Gaussian null distributions.}
\label{tab:null-ladder}
\end{table}

\subsection{The Discrete Structure in RVQ Code Space}
\label{app:rvq}

On LongCat-Next-74B, we evaluate prefix-$k$ code repetition across $6{,}122$ images ($3.53$M visual tokens; median $391$ tokens per image) against two null baselines ($10$ Monte Carlo replicates each): \emph{marginal resampling}, which draws codes independently at each RVQ level from empirical corpus frequencies, and a stricter \emph{cross-level shuffle}, which preserves within-image code histograms at every level while permuting token indices independently across levels (leaving level-1 repetition $r_1$ invariant by construction). Table~\ref{tab:rvq-decay} reports the resulting median repetition rates across levels.

At level~1, only $389$ of the $16{,}384$ codebook entries appear across the corpus (marginal entropy $8.10$ of $14$ bits, whereas level~2 utilizes $15{,}283$ entries at $12.66$ bits). Consequently, marginal resampling alone produces $r_1=0.475$, so the observed $r_1=0.650$ represents only a $1.37\times$ excess, showing that single-code repetition reflects coarse codebook concentration. However, at prefix depth $k{=}2$, observed repetition ($r_2=0.121$) exceeds the marginal null by $471\times$ (per-image median $273\times$) and exceeds the strict cross-level shuffle null ($0.0216$) by $5.6\times$, confirming genuine spatial redundancy beyond cascade co-occurrence.

The transition across RVQ depth is sharp: the smallest prefix depth $k^{*}$ with $r_k<5\%$ equals $3$ in $6{,}031$ of $6{,}122$ images ($98.5\%$), and median repetition reaches zero for all $k\ge4$. Prefix-2 codes thus capture spatial repetition, while deeper levels encode patch detail. A $51$-image cross-backbone comparison aligning discrete code groups with continuous clusters shows significant alignment above a spatial-shuffle permutation null ($p<0.05$; median homogeneity $0.7346$ vs.\ 95th-percentile null $0.7252$; median adjusted mutual information $17\times$ null).

\begin{table}[!htb]
\centering
\small
\begin{tabular}{@{}lccc@{}}
\toprule
Prefix $k$ & Observed & Marginal null & Cross-level null \\
\midrule
$1$ & $0.650$ & $0.475$ & $0.650$ \\
$2$ & $0.121$ & $2.6\times10^{-4}$ & $0.0216$ \\
$3$ & $0.0065$ & $0$ & $0$ \\
$\ge 4$ & $0$ & $0$ & $0$ \\
\bottomrule
\end{tabular}
\caption{Median prefix-$k$ repetition rate $r_k$ over $6{,}122$ images on LongCat-Next-74B. Cross-level shuffling leaves $r_1$ unchanged.}
\label{tab:rvq-decay}
\end{table}

\subsection{Density-Matched Control}
\label{app:density}

Because native image resolution and token count vary across domains, we verify that the unit-ratio gradient is not an artifact of sequence length by downsampling all domains to matched token counts. Across $150$ images per domain (seed $42$), \emph{doc} and \emph{text} token grids are spatially subsampled with uniform strides to target counts of $700$ and $280$ tokens, anchored to the native median of \emph{reason} ($280$ tokens), and repartitioned using complete linkage at $\tau{=}0.92$.

Table~\ref{tab:density-matched} shows that at matched density ($\approx280$ tokens), the ordering $\text{doc} < \text{text} < \text{reason}$ remains highly significant under one-sided Mann--Whitney tests: $p=5.5\times10^{-25}$ ($\text{doc}<\text{text}$, Cliff's $\delta=-0.685$), $p=2.8\times10^{-17}$ ($\text{text}<\text{reason}$, $\delta=-0.559$), and $p=2.4\times10^{-41}$ ($\text{doc}<\text{reason}$, $\delta=-0.896$), with consistent separation at the intermediate $700$-token setting ($p=3.7\times10^{-24}$, $\delta=-0.673$). The \emph{doc}-to-\emph{reason} unit-ratio gap narrows only slightly from $0.549$ to $0.499$ ($90.8\%$ retained; $97.7\%$ under connected components). Notably, $13\times$ spatial downsampling on documents (median $3{,}657$ tokens down to $280$) shifts median $u$ only from $0.267$ to $0.318$, confirming scale-invariant background redundancy across resolutions.

\begin{table}[!htb]
\centering
\small
\begin{tabular}{lccc}
\toprule
Domain & Native & ds\,$\approx$700 & ds\,$\approx$280 \\
\midrule
doc    & 0.267 & 0.290 & 0.318 \\
text   & 0.551 & 0.552 & 0.588 \\
reason & 0.817 & --    & 0.817 \\
\bottomrule
\end{tabular}
\caption{Median unit ratio $u(I)$ per domain at native resolution and after spatial downsampling to matched token counts (complete linkage, $\tau{=}0.92$; $150$ images per domain). The \emph{reason} domain already has a native resolution median of $\approx280$ visual tokens.}
\label{tab:density-matched}
\end{table}

\begin{figure}[!htb]
  \centering
  \includegraphics[width=\columnwidth]{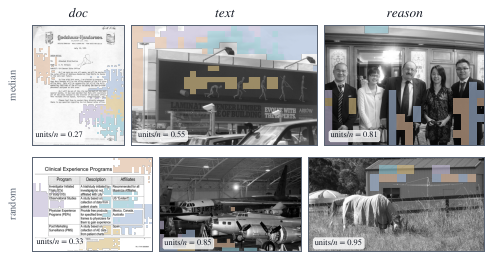}
  \caption{\textbf{Extended cluster visualizations} across six benchmark image subsets, showing the subset-median image (top row) and a random draw (bottom row, seed 0) with the five largest clusters colored. Blank backgrounds and repeated textures consistently cluster, whereas unique content remains singleton.}
  \label{fig:montage-full}
\end{figure}

Figure~\ref{fig:montage-full} extends Figure~\ref{fig:unit-function}a across all six evaluated benchmark image subsets, pairing the median-redundancy image with a fixed-seed random sample per subset; across all twelve examples, homogeneous backgrounds and repeated textures form clusters while informative regions remain singletons without subset-specific tuning.

\subsection{Attribution Lift and Causal Deletion}
\label{app:lift}

On $100$ DocVQA evaluation images, we attribute ground-truth answers to visual tokens via integrated gradients and compute per-image attribution lift $\rho(I)$ (Eq.~\ref{eq:lift}), the ratio of in-cluster attribution share to in-cluster token share.
To cross-check token-share accounting against cached composition logs, we compare three estimators in Table~\ref{tab:lift-accounting}: raw uniform-pick proxy, regression-calibrated share ($r{=}0.914$ on training-pool documents, bounded below by $1{-}|\mathcal{U}|/n$), and a strict upper bound.
All three estimators agree closely: clusters carry $50.1\%$ of total attribution mass (per-image median $48.6\%$) with a calibrated median lift of $0.690$ (bootstrap $95\%$ CI $[0.645,0.718]$), falling below unity in $98$ of $100$ images (Wilcoxon $p\approx5\times10^{-18}$).
Consequently, NaCo's duplication-penalized rule places only $3.5\%$ of retained slots inside multi-token clusters compared with $39.1\%$ under unpenalized oracle top-$K$ ($11.3\times$ reduction; mean intra-cluster multiplicity $1.9$ vs.\ $12.4$), whereas prohibiting in-cluster tokens altogether reduces captured oracle attribution from $0.505$ to $0.338$ ($-33\%$ relative).
Note that lift below unity is specific to high-redundancy document evaluation benchmarks (mixed training-pool subsets exhibit median lift of $1.16$ on \emph{doc}, $1.02$ on \emph{text}, and $1.78$ on \emph{reason}); our selection formulation therefore relies on unit-level attribution mass and causal deletion impact rather than assuming universal density enrichment.

\begin{table}[!htb]
\centering
\small
\setlength{\tabcolsep}{2.5pt}
\begin{tabular}{lccc}
\toprule
Token-share accounting & Median lift & $95\%$ CI & Frac $<1$ \\
\midrule
Raw proxy & $0.627$ & $[0.599,\,0.663]$ & $0.99$ \\
Calibrated (main) & $0.690$ & $[0.645,\,0.718]$ & $0.98$ \\
Strict upper bound & $0.707$ & $[0.671,\,0.782]$ & $0.94$ \\
\bottomrule
\end{tabular}
\caption{Per-image attribution lift $\rho(I)$ on DocVQA ($n{=}100$) under three token-share estimators, reported with non-parametric bootstrap $95\%$ confidence intervals around the median.}
\label{tab:lift-accounting}
\end{table}

\paragraph{Causal deletion study.}
Controlled deletion experiments on DocVQA ($n{=}300$) remove $10\%$, $30\%$, and $50\%$ of visual tokens under five removal orders.
Collapsing clusters while retaining one medoid representative per cluster preserves accuracy from $95.31$ to $94.57$, $92.78$, and $92.75$ at $10\%$, $30\%$, and $50\%$ removal (Page trend $p{=}0.261$).
In contrast, deleting singletons first causes accuracy to collapse to $54.33$, $13.76$, and $9.72$ ($p{=}9.1\times10^{-95}$), compared with $89.34$/$69.49$/$46.22$ for uniform random deletion, $94.65$/$94.45$/$91.88$ for low-norm deletion, and $87.42$/$63.08$/$47.25$ for area-matched contiguous block deletion.
Paired differences between cluster-medoid retention and random deletion reach $+5.23\pm2.64$, $+23.29\pm4.48$, and $+46.53\pm4.87$ percentage points across the three ratios.
Retaining only each cluster's peak-attribution token while discarding all remaining cluster members lowers accuracy by $1.57$ points ($\text{SE}=0.75$, $n{=}300$) relative to the uncompressed model, whereas discarding the peak token and keeping the rest costs a further $2.4$ points.
An analogous deletion check on TextVQA ($n{=}198$, $\text{SE}=1.71$) reproduces the same qualitative ordering.

\subsection{Input-Side Question Signals}
\label{app:signals}

The five query-aware input signals in Figure~\ref{fig:phase}b and Table~\ref{tab:ladder} are computed strictly from input embeddings:
\begin{itemize}[leftmargin=1.2em,itemsep=1pt,topsep=2pt]
  \item \emph{Query--visual similarity} computes ColBERT-style MaxSim, taking each visual token's maximum cosine similarity across query token embeddings.
  \item \emph{Generative vocabulary hit} projects each visual token through the language head (logit lens) and sums the predicted probability mass over query token IDs.
  \item \emph{Contrastive alignment} subtracts half the min--max-normalized similarity to the image-mean visual embedding from the min--max-normalized MaxSim score.
  \item \emph{Text-manifold projection} computes the squared-norm fraction captured by an orthonormal basis $Q$ spanning the query embeddings, $\lVert Q^{\top}z_i\rVert^{2}/\lVert z_i\rVert^{2}$.
  \item \emph{Vocabulary entropy} takes the negative Shannon entropy of the token's logit-lens vocabulary distribution as a query-free measure of lexical sharpness.
\end{itemize}

\begin{table}[!htb]
  \centering
  \small
  \setlength{\tabcolsep}{5pt}
  \begin{tabular}{lrrr}
    \toprule
    Signal & top-$K$ & fac.\ loc. & \textbf{NaCo} rule \\
    \midrule
    random                      & 12.30 & --    & --    \\
    query--visual similarity    & 11.76 & 18.68 & 30.48 \\
    generative vocabulary hit   & --    & 10.54 & 36.68 \\
    contrastive alignment       & --    & 22.24 & 34.80 \\
    text-manifold projection    & --    & 21.60 & 36.76 \\
    vocabulary entropy          & --    & 23.56 & 37.36 \\
    token norm                  & --    & 33.80 & 40.72 \\
    unit-smoothed norm          & 36.72 & 35.58 & \textbf{40.90} \\
    distilled scorer            & 34.24 & 31.60 & 40.60 \\
    scorer, random labels       & 33.02 & --    & 39.70 \\
    \midrule
    Integrated Gradients (oracle) & 57.75 & 55.35 & 48.75 \\
    \bottomrule
  \end{tabular}
  \caption{
    \textbf{Input-side signals across three selection rules} (TextVQA, $n{=}500$ subset, $90\%$ token reduction).
    Figure~\ref{fig:phase}b summarizes baseline query-aware signals and raw token norm under facility location (top-$K$ for query--visual similarity and random/oracle references) alongside unit-smoothed norm under the NaCo rule ($40.90$); ``--'' denotes unevaluated pairs where a signal already performed near or below random selection.
  }
  \label{tab:ladder}
\end{table}

\section{Method Details}
\label{app:sec-method}

This appendix details Section~\ref{sec:method}: the inference algorithm, scorer architecture and losses, compute cost, gradient vs.\ attention teachers, and discrete NaCo-Free.

\subsection{Inference Procedure}
\label{app:algorithm}

Algorithm~\ref{alg:naco} summarizes token selection for NaCo and NaCo-Free on continuous and discrete backbones.

\begin{algorithm}[!htb]
\caption{NaCo: Token Selection at Inference}
\label{alg:naco}
\begin{algorithmic}[1]
\renewcommand{\baselinestretch}{1.25}\selectfont
\REQUIRE visual tokens $z_1,\dots,z_n$; query $q$; keep ratio $\gamma$; penalty weight $\beta$; \emph{continuous}: threshold $\tau$, neighborhood size $\nu$; \emph{discrete}: code stack $c$, prefix depth $k$
\ENSURE kept token set $\mathcal{S}$ with $|\mathcal{S}| = K = \lceil\gamma n\rceil$
\IF{continuous backbone}
  \STATE $C_{ij} \gets \cos(z_i, z_j)$ for all pairs \COMMENT{single $n \times n$ pass}
  \STATE $\mathcal{U} \gets \operatorname{CC}\bigl(\{(i,j): C_{ij} \ge \tau\}\bigr)$ \COMMENT{units, Eq.~\ref{eq:units-cc}}
  \STATE $d_i \gets \tfrac{1}{\nu}\sum_{j \in \mathcal{N}_\nu(i)} C_{ij}$ \COMMENT{duplication, Eq.~\ref{eq:dup}}
\ELSE
  \STATE $\mathcal{U} \gets \{\,\{j : c^{(j)}_{0:k} = c^{(i)}_{0:k}\}\,\}_i$ \COMMENT{prefix-$k$ units, Eq.~\ref{eq:units-disc}}
  \STATE $d_i \gets (m_i-1)/(m_{\max}-1)$ \COMMENT{duplication, Eq.~\ref{eq:dupdisc}}
\ENDIF
\STATE $s_j \gets \lVert z_j \rVert$ \textbf{or} $s_\theta(z_j, q)$ \COMMENT{NaCo-Free ($\lVert z_j\rVert$ or Eq.~\ref{eq:freedisc}) or NaCo scorer}
\STATE $\hat{s}_i \gets \tfrac{1}{|U(i)|}\sum_{j \in U(i)} s_j$ \COMMENT{unit smoothing, Eq.~\ref{eq:smooth}}
\STATE $\mathcal{S} \gets \operatorname{top}\text{-}K_i\bigl[\hat{s}_i - \beta\, d_i\bigr]$ \COMMENT{Eq.~\ref{eq:rule}; unit quotas on coverage-sensitive discrete NaCo-Free tasks (Appendix~\ref{app:freedisc})}
\RETURN $\mathcal{S}$
\end{algorithmic}
\end{algorithm}
\subsection{Scorer Architecture, Training, and Cost}
\label{app:repro}

The Importance Scorer of Section~\ref{subsec:ladder} consists of a single attention block initialized from the backbone's final decoder layer (matching its attention design and hidden width, without a feed-forward sublayer), followed by a two-layer MLP scoring head whose hidden dimension is one quarter of the token embedding width.
In Stage~1, we distill this scorer on $9{,}561$ VQA training examples against the unit-smoothed teacher signal: 20-step integrated gradients of the ground-truth answer, averaged within atomic units at $\tau{=}0.92$.
Training images are drawn exclusively from official training splits via Cambrian-10M~\citep{cambrian} ($7{,}461$ COCO, $1{,}591$ TextVQA, and $509$ DocVQA images), strictly disjoint from all evaluation benchmarks.
At each step, we sample a retention ratio uniformly from $\{0.10, 0.15, 0.25, 0.50\}$ to form the teacher's top-$K$ target set $\mathcal{T}_K$ under $\tilde{s}$.
The training objective combines the listwise mass loss of Eq.~\ref{eq:distill} (weight $3.0$, softmax temperature $0.5$), a pairwise hinge loss ranking teacher-high above teacher-low units (weight $1.5$, margin $0.1$, $64$ pairs per side), a pointwise binary cross-entropy on top-$K$ membership (weight $1.0$), and an auxiliary answer cross-entropy evaluated on the selected subset through the frozen backbone (weight $0.2$); on the discrete backbone, the same objective family is used with the answer term weighted primary and pointwise BCE omitted.
Optimization uses batch size $1$ with $100$ warmup steps.
Deployed NaCo uses the best Stage-1 checkpoint directly with the backbone frozen; an optional Stage-2 co-adaptation variant evaluated in Appendix~\ref{app:coadapt} additionally trains a rank-16 LoRA on the final attention block ($q, k, v, o$ projections) under active top-$K$ selection (Table~\ref{tab:repro-cfg}).

\paragraph{Selection cost accounting.}
Both variants share the pairwise cosine pass of Eq.~\ref{eq:dup}, while NaCo adds only its single attention block and two-layer MLP head:
\begin{equation}
  C_{\text{NaCo-Free}} = C_{\cos},
  \qquad
  C_{\text{NaCo}} = C_{\cos} + C_{\text{block}} + C_{\text{head}}.
  \label{eq:cost}
\end{equation}
Table~\ref{tab:flops} compares these multiply--accumulate (MAC) counts against a single decoder layer on the continuous backbone ($d{=}4096$).
Specifically, $C_{\cos}{=}n^{2}d$ for the full Gram matrix (only the upper triangle is required in practice), $C_{\text{block}}{=}4nd^{2}{+}2n^{2}d$ for the scorer block's $q,k,v,o$ projections and self-attention, and $C_{\text{head}}{\approx}2.25nd^{2}$ for query conditioning and the two-layer MLP head.
A full backbone decoder layer requires $4nd^{2}$ for attention projections, $2n^{2}d$ for attention, and $8nd^{2}$ for a SwiGLU feed-forward sublayer at $d_{\mathrm{ff}}{\approx}2.67d$, totaling $C_{\text{layer}}{=}12nd^{2}{+}2n^{2}d$ (wider feed-forward layers reduce NaCo's relative share further).
Summing terms gives $C_{\text{NaCo-Free}}{=}n^{2}d$ and $C_{\text{NaCo}}{=}6.25nd^{2}{+}3n^{2}d$, so the learned scorer costs less than a single backbone layer whenever $n<5.75d$ ($n<23{,}552$ at $d{=}4096$).
Because the pairwise cosine matrix is query-independent, it is computed once per image and cached across multi-turn queries.

\begin{table}[!htb]
  \centering
  \small
  \begin{tabular}{lccc}
    \toprule
    $n$ (visual tokens) & $1{,}024$ & $2{,}048$ & $4{,}096$ \\
    \midrule
    \textbf{NaCo-Free} / one layer & $0.02$ & $0.04$ & $0.07$ \\
    \textbf{NaCo} (scorer) / one layer & $0.56$ & $0.60$ & $0.66$ \\
    \bottomrule
  \end{tabular}
  \caption{
    \textbf{Selection overhead relative to a single backbone decoder layer.}
    MAC ratios from Eq.~\ref{eq:cost} at $d{=}4096$; across a multi-layer decoder, both variants add minimal overhead.
  }
  \label{tab:flops}
\end{table}

\begin{table}[!htb]
  \centering
  \small
  \setlength{\tabcolsep}{4pt}
  \begin{tabular}{@{}p{0.32\columnwidth}p{0.27\columnwidth}p{0.29\columnwidth}@{}}
    \toprule
     & Stage 1 (deployed) & Stage 2 (LoRA audit) \\
    \midrule
    Epochs & 3 & 3 ($\times$5{,}000 steps) \\
    LR: scorer / block & 5e-5 / 5e-6 & 3e-5 / 3e-6 \\
    LR: backbone LoRA & -- & 1e-5 \\
    LoRA $r$/$\alpha$/dropout & -- & 16 / 32 / 0.05 \\
    Model selection & teacher attribution mass & composite validation score \\
    \bottomrule
  \end{tabular}
  \caption{Training schedules. Stage~1 is the deployed frozen-backbone NaCo configuration; Stage~2 is the optional co-adaptation variant analyzed in Appendix~\ref{app:coadapt}.}
  \label{tab:repro-cfg}
\end{table}
At inference, both NaCo and NaCo-Free use $\tau{=}0.92$, $\beta{=}1$, and $\nu{=}8$ nearest neighbors, selecting $K{=}\lceil\gamma n\rceil$ tokens in one pass without re-ranking.
All runs use seed $42$, the \texttt{sdpa} attention backend, and greedy decoding capped at $32$ new tokens ($12$ on LongCat-Next-74B).

\subsection{Teacher Choice for the Importance Scorer}
\label{app:teacher}

Although deep cross-modal attention achieves higher oracle accuracy and higher top-$K$ student overlap during training, the student distilled from deep attention performs substantially worse at inference, falling even below training-free NaCo-Free (Table~\ref{tab:teacher}). Because visual and text embeddings are nearly orthogonal at the input, sharp query-specific attention peaks cannot be reliably predicted from input tokens alone, whereas integrated gradients provide smooth unit-level causal attribution that transfers cleanly across distillation.
(In our initial teacher comparison, the attention-distilled run differed in one auxiliary loss weight; a controlled check confirmed the same directional gap.)
Applying unit smoothing to the teacher signal further improves distillation stability, raising held-out top-$K$ overlap by $32\%$ (from $0.239$ to $0.316$; subset protocol in Appendix~\ref{app:eval}).

\begin{table}[!htb]
  \centering
  \small
  \setlength{\tabcolsep}{4pt}
  \begin{tabular}{@{}lrr@{}}
    \toprule
    & IG (unit-sm.) & Attn.\ (unit-sm.) \\
    \midrule
    Teacher (oracle access)  & 78.90 & \textbf{86.37} \\
    Student top-$K$ overlap  & 0.316 & \textbf{0.381} \\
    \midrule
    Deployed: DocVQA (full)  & \textbf{55.93} & 48.91 \\
    Deployed: TextVQA (full) & \textbf{39.72} & 34.78 \\
    \bottomrule
  \end{tabular}
  \caption{
    \textbf{Distillation teacher comparison.}
    Oracle strength is evaluated via top-$K$ selection on a DocVQA subset; student learnability measures held-out top-$K$ overlap with the teacher; deployment reports full-set test accuracy (evaluated on the Stage-2 checkpoint of Appendix~\ref{app:coadapt}).
    Although the attention teacher attains higher oracle accuracy and student overlap, gradient attribution yields a substantially stronger student at inference.
  }
  \label{tab:teacher}
\end{table}
\subsection{Discrete Training-Free Signal and Selection}
\label{app:freedisc}

On the discrete backbone (LongCat-Next-74B), NaCo-Free instantiates the two intrinsic signal branches of Eq.~\ref{eq:freedisc} according to task structure: raw embedding norm $\lVert z_i\rVert$ for text-reading tasks (DocVQA, TextVQA), and standardized coarse-code rarity minus standardized norm for diffuse-evidence tasks (MME, MMBench, GQA); for binary object-presence verification (POPE), where uniform spatial coverage dominates, NaCo-Free allocates uniform quotas across prefix-2 units without per-unit ranking.
Corpus frequencies $\hat{p}$ for level-0 RVQ codes (the coarsest of the eight levels) are estimated once offline with add-one smoothing over the disjoint $9{,}561$-image training pool.
These branches were established on small development subsets and frozen prior to all full-set evaluations:
(i)~\emph{Correlation analysis.} Across a $400$-image development pool spanning OCR, general, and reasoning images, within-image rank correlation against the gradient-attribution teacher is negative for composite embedding norm ($-0.27$ to $-0.28$), positive for negated norm ($+0.26$ to $+0.28$), and positive for level-0 code rarity ($+0.19$ to $+0.28$), whereas prefix-2 joint rarity ($-0.05$ to $-0.10$) is too sparse and depth-averaged rarity ($+0.06$ to $+0.16$) is diluted by fine residual levels; combining standardized level-0 rarity with negated norm achieves the strongest correlation across all three subsets ($0.339$/$0.311$/$0.267$), motivating the diffuse-evidence branch of Eq.~\ref{eq:freedisc}.
(ii)~\emph{Text-reading verification.} However, on text-reading tasks, negating the embedding norm actively suppresses character glyphs: on a $1{,}600$-sample TextVQA check, the diffuse branch falls below random selection across all ratios ($17.4$/$26.6$/$45.4$ vs.\ $29.2$/$45.3$/$58.7$), and accuracy on OCR-keyword queries decreases as the budget doubles ($p{=}0.011$) because glyphs concentrate in high-norm tokens, just as on the continuous backbone.
(iii)~\emph{Signal screening.} On a $50$-sample screening subset at $75\%$ reduction, plain embedding norm ($\lVert z_i\rVert$) reaches $48.2$ on TextVQA, outperforming additive combinations with corpus rarity, within-image rarity, depth-mean rarity, or code-boundary rate ($46.0$/$44.6$/$40.6$/$40.6$), random selection ($38.8$), and the diffuse branch ($26.4$); DocVQA reproduces the same ranking ($43.7$ for norm vs.\ $41.8$ for rarity-plus-norm and $15.2$ for the diffuse branch).

\paragraph{Selection rule by task category.}
Because tokens in a discrete prefix-2 unit share identical $\hat{s}_i$ and $d_i$, global ranking keeps or drops entire units.
On object-presence verification (POPE), global ranking suffers from low recall on small or common-texture objects (recall $48$--$63\%$ vs.\ specificity $91$--$97\%$), as missed objects receive only $4.4$--$6.4$ retained tokens on average compared with $8.2$ on hits.
Across a $16$-cell development screen ($500$ samples, summed across the three ratios; global-ranking baseline $221.4$), signal-weighted unit quotas offer no gain ($218.0$--$221.6$), whereas uniform unit-quota coverage reaches $223.2$ (signal-ordered fill) and $223.8$ (equispaced spatial fill, matching at full scale within $\le0.09$ points across $n{=}9{,}000$ items: $79.67$/$75.72$/$73.39$ vs.\ $79.69$/$75.63$/$73.42$). We therefore adopt equispaced uniform unit quotas for presence verification.
For scene-text reading (TextVQA), proportional unit quotas ordered by intra-unit norm preserve distributed text regions, whereas on dense documents (DocVQA, $535$-sample stratified subset), size-proportional quotas spend budget on blank-paper clusters and lose $15.0$--$16.9$ ANLS versus global ranking, so documents use global penalized ranking (Eq.~\ref{eq:rule}).

\paragraph{Routing at deployment.}
In deployment, selecting among text reading, presence verification, and diffuse-evidence reasoning requires no dataset label: the three question categories are distinguished by surface phrasing, so a lightweight parameter-free keyword rule on the prompt (\eg, \emph{read}, \emph{written}, \emph{text}, \emph{number}, or \emph{title} for text reading; \emph{is there} for presence verification) selects the branch at negligible cost while keeping NaCo-Free entirely training-free.
On the continuous backbone, a single unified signal ($\lVert z_i\rVert$) and selection rule (Eq.~\ref{eq:rule}) serve all tasks without routing.

\section{Evaluation Protocol and Baselines}
\label{app:sec-protocol}

This appendix details the experimental protocol of Section~\ref{sec:setup}: full-set evaluation and subset calibration, baseline adaptation to both native backbones, proxy hyperparameter sensitivity, and decoder FLOPs accounting.

\subsection{Evaluation Protocol and Audits}
\label{app:eval}

All main and extended benchmark tables report full official evaluation sets: DocVQA ($5{,}349$ items), TextVQA ($5{,}000$), GQA ($12{,}578$), MMBench ($4{,}329$), POPE ($9{,}000$), and MME ($2{,}374$). Where smaller development subsets ($n{=}100$--$500$) are used for exploratory ablations or expensive oracle backpropagation, we calibrate subset estimates against full sets (Table~\ref{tab:window_calib}): single-subset deviations can reach up to $6.9$ points in either direction (\eg, on GQA, two individual subsets deviated by $-2.71$ and $+2.71$ points from the full set while their pooled mean matched to two decimal places, $45.10$ vs.\ $45.10$). Subset comparisons therefore evaluate all compared configurations on identical sample indices and pool at least two subsets whenever subset results are compared against full-set benchmark references.

\paragraph{Subset-based mechanism analyses.}
Several mechanism diagnostics operate on fixed evaluation subsets due to backpropagation cost: oracle top-$K$ exceeds the NaCo rule by $+7.0$ points on the GQA subset; an independently retrained scorer reproduces the facility-location deficit ($-8.5$ points on the DocVQA subset); and unit smoothing shifts raw oracle IG accuracy by $+1.3$ points on TextVQA and $-2.5$ points on DocVQA while raising student--teacher top-$K$ overlap by $32\%$ (from $0.239$ to $0.316$ on held-out images).

For MME, we report the official summed subtask score (maximum $2{,}800$, combining accuracy and accuracy$+$ per subtask) rather than raw per-question accuracy (\eg, $73.76\%$ raw accuracy corresponds to an official MME score of $1620.86$).
All oracle gradient runs are verified end-to-end to execute full backpropagation on $100\%$ of samples without out-of-memory or embedding fallbacks.

\begin{table}[!htb]
\centering
\small
\begin{tabular}{@{}lccc@{}}
\toprule
Benchmark & Subset & Full set & $\Delta$ \\
\midrule
DocVQA (2-subset pool) & 50.70 & 53.01 & $+2.3$ \\
TextVQA & 40.90 & 40.81 & $-0.1$ \\
MMBench & 72.20 & 68.81 & $-3.4$ \\
MMBench (NaCo) & 75.20 & 68.33 & $-6.9$ \\
POPE & 69.40 & 72.07 & $+2.7$ \\
\bottomrule
\end{tabular}
\caption{Subset-to-full-set calibration at $90\%$ token reduction (NaCo-Free unless noted; $\Delta$ denotes full set minus subset).}
\label{tab:window_calib}
\end{table}

Per-question bootstrap resampling over the full sets ($10{,}000$ resamples) yields $95\%$ confidence half-widths of $\pm0.6$--$1.4$ accuracy points and ${\approx}\pm80$ MME points; differences in Table~\ref{tab:main} smaller than the corresponding half-width are treated conservatively as statistical ties.
\subsection{Baseline Adaptation to Native Backbones}
\label{app:baselines}

\begin{table*}[t]
\centering
\scriptsize
\setlength{\tabcolsep}{4pt}
\renewcommand{\arraystretch}{1.25}
\begin{tabular}{@{}p{0.10\textwidth}p{0.22\textwidth}p{0.36\textwidth}p{0.24\textwidth}@{}}
\toprule
\textbf{Method} & \textbf{Original signal} & \textbf{Native adaptation} & \textbf{Key settings / budget} \\
\midrule
ToMe &
Bipartite soft matching \emph{inside} ViT blocks on head-averaged attention
\textbf{keys}, with proportional attention ($\log s$ added to attention logits); merges the $r$ most
similar pairs per block via size-weighted averaging. &
Matching-and-merge rule applied at the native visual input sequence: tokens split into
even/odd index partitions; each source matched to its most similar destination
by cosine similarity on $\ell_2$-normalized embeddings; top-$r$ sources merged into
destinations via size-weighted averaging and re-sorted by earliest
constituent index to preserve sequence order.
Because no separate ViT encoder exists, input embedding cosine substitutes for ViT key similarity. &
Iterative input-side schedule: each pass attempts $r=n_{\mathrm{cur}}-K$ merges (capped at
$\lceil n_{\mathrm{cur}}/2\rceil$) until $|Z'|=K$, with top-norm fallback if a pass cannot shrink; $K=\mathrm{round}(\gamma n)$.
Applying merging at the input interface rather than gradually across ViT blocks saves full decoder FLOPs but compresses more aggressively per pass than ViT-internal ToMe. \\
FastV &
LLM decoder attention: prunes visual tokens at decoder layer $K_L$ using
layer $K_L{-}1$ head-averaged attention from the last prompt token
($K_L{=}3$ in the official evaluation repository; $K_L{=}2$ in paper text). &
Faithful decoder-internal port (the same signal exists natively). At decoder layer $K_L$, visual positions are ranked by layer
$K_L{-}1$ head-mean last-token attention; unselected visual \emph{keys}
are masked in the causal attention mask for all layers $\ge K_L$ (following the official attention-masking evaluation path without KV cache). &
$K_L{=}3$ on both backbones; retains
$\mathrm{clip}(\mathrm{round}(\gamma\,n_{\mathrm{vis}}),1,n_{\mathrm{vis}})$
visual keys. On LongCat-Next's dual-attention blocks, rankings use the first attention sublayer. \\
VisionZip &
Vision-encoder \textbf{CLS attention} selects dominant tokens; remaining
tokens merge into contextual tokens (official split $54{+}10$ at a
$64$-token budget). &
Because native backbones have no vision-encoder CLS token, dominant saliency is estimated by $s_{\mathrm{nc}}$. Merge structure is preserved:
top-$K_d$ dominant tokens selected by $s_{\mathrm{nc}}$; contextual targets sampled at uniform stride $\lfloor M/C\rfloor$ across the $M$ remaining tokens;
remaining tokens assigned by cosine argmax and their mean added to the target embedding as in official VisionZip. &
$K_d=\mathrm{round}(0.84K)$ (matching the official $54/64$ dominant ratio),
$C=K-K_d$ contextual tokens; $K=\mathrm{round}(\gamma n)$. \\
SparseVLM &
Decoder \textbf{text$\to$visual attention} (``text rater'' tokens) ranks
visual tokens progressively across layers, recycling a fraction of pruned tokens via clustering and merging. &
Adapted as a single-shot input-side selector using $\mathrm{mm}(0.8\,r_i+0.2\,s_{\mathrm{nc},i})$. The keep-plus-recycle mechanism is preserved: the top $70\%$ of $K$ slots are retained directly, and the remaining $30\%$ ($K_m$) are formed by clustering the highest-scoring $\max(K_m,\,0.3\,|\mathrm{rest}|)$ pruned tokens into $K_m$ clusters (greedy seeding with $0.65\cdot\text{score}+0.35\cdot\text{min-distance}$) and emitting cluster means. &
\texttt{direct\_ratio}${}=0.70$; query representation for $r_i$ uses raw prompt input embeddings on LongCat-Next and contextual non-visual hidden states on SenseNova-U1; $K=\mathrm{round}(\gamma n)$. \\
\bottomrule
\end{tabular}
\caption{Adaptation specifications for compression baselines on native MLLMs (Part~I). All input-side baselines operate on the native visual token sequence $Z\in\mathbb{R}^{n\times d}$ through a shared implementation across both backbones. Here $\mathrm{mm}(\cdot)$ denotes per-image min--max normalization to $[0,1]$; the query-free saliency proxy is $s_{\mathrm{nc}}(z_i)=\mathrm{mm}\!\big(\mathrm{mm}(\lVert z_i\rVert)+0.5\,\mathrm{mm}(\lVert z_i-\bar z\rVert)\big)$; and the query-relevance proxy is $r_i=\mathrm{mm}\!\big(\cos(z_i,\bar t_{16})\big)$, where $\bar t_{16}$ averages the final ${\le}16$ non-visual prompt embeddings. Retention budgets use $K=\mathrm{clip}\big(\mathrm{round}(\gamma n),1,n\big)$ unless noted.}
\label{tab:baseline_mapping}
\end{table*}

\begin{table*}[t]
\centering
\scriptsize
\setlength{\tabcolsep}{4pt}
\renewcommand{\arraystretch}{1.25}
\begin{tabular}{@{}p{0.10\textwidth}p{0.22\textwidth}p{0.36\textwidth}p{0.24\textwidth}@{}}
\toprule
\textbf{Method} & \textbf{Original signal} & \textbf{Native adaptation} & \textbf{Key settings / budget} \\
\midrule
PyramidDrop &
Progressive multi-stage dropping at fixed decoder-layer boundaries, ranked by
text-to-image attention of the last instruction token. &
Recast at the input interface as a two-stage pre-decoder pyramid: Stage~1 retains
$n_1=\max\!\big(K,\mathrm{round}(\sqrt{Kn})\big)$ tokens ranked by
$\mathrm{mm}(0.85\,r_i+0.15\,s_{\mathrm{nc},i})$; Stage~2 re-ranks survivors with a local redundancy penalty,
$\mathrm{mm}\!\big(\text{score}-0.25\,\mathrm{mm}(d_i)\big)$, where $d_i$ averages cosine similarity to the $8$ nearest Stage-1 neighbors, and keeps $K$ tokens (both the $0.15\,s_{\mathrm{nc}}$ saliency term and Stage-2 deduplication strengthen the ported baseline). &
Query embedding source per backbone matches SparseVLM;
$K=\mathrm{round}(\gamma n)$. \\
DART &
Training-free \textbf{duplication} criterion retaining tokens least duplicated
with respect to a small set of pivot tokens (similarity-based; requires no encoder CLS or attention). &
Official pivot algorithm applied to native input embeddings (substituting input embeddings for layer-2 keys): $4$ visual pivots plus $4$ text-embedding pivots selected by $\ell_1$ norm claim their least cosine-similar visual tokens in round-robin order until reaching budget $K$ (visual pivots retained).
Table~\ref{tab:main}a evaluates this four-pivot port; Table~\ref{tab:main}b evaluates an all-pairs duplication variant that penalizes cosine similarity against all previously retained tokens rather than four pivots. &
\texttt{pivot\_image}${=}4$, \texttt{pivot\_text}${=}4$ (official
defaults); $K=\mathrm{round}(\gamma n)$. \\
HoloV &
Crop-wise holistic pruning combining encoder saliency with intra-crop similarity variance to assign per-crop quotas, followed by within-crop top-$k$ selection. &
CLS saliency replaced by $s_{\mathrm{nc}}$, preserving the official crop-quota formulation: contiguous index crops receive quotas proportional to crop-mean holistic score
$10^{3}a_i+\alpha\,\mathrm{Var}_j(\mathrm{sim}_{ij})\cdot
\frac{\overline{|10^{3}a|}}{\overline{|\mathrm{Var}|}}$ ($a_i=s_{\mathrm{nc},i}$), capped by crop size with within-crop top-saliency selection and global saliency fill on underflow. &
$\alpha{=}0.09$; crop count follows the official Qwen-HoloV rule
$\max\!\big(1,\lfloor(1024/576)\,n/K\rfloor\big)$;
$K=\mathrm{round}(\gamma n)$. \\
DivPrune &
Max--min diversity subset of visual tokens at the LLM input via greedy
farthest-point selection under cosine distance. &
Applied directly to native input visual embeddings with no signal substitution: initializes with the token farthest from its nearest neighbor and iteratively adds the token maximizing minimum cosine distance to the selected set. &
Parameter-free; $K=\mathrm{round}(\gamma n)$. \\
CDPruner &
Conditional DPP over visual tokens with kernel
$L=\mathrm{diag}(r)\,S\,\mathrm{diag}(r)$ ($S$: visual cosine similarity; $r$: CLIP image--text relevance) and greedy MAP inference. &
CLIP relevance replaced by the query proxy $r_i$ (using contextual prompt hidden states); kernel construction and float64 greedy MAP inference match the official implementation, falling back to top-$r_i$ if kernel rank saturates early. &
$K=\mathrm{round}(\gamma n)$. \\
Random &
Uniform random retention (query- and feature-agnostic control). &
Uniformly samples $K$ native visual tokens without replacement using deterministic per-sample seeds derived from base seed $42$, preserving original spatial/sequence positions. &
LongCat-Next: $K=\mathrm{round}(\gamma n)$; SenseNova-U1:
$K=\mathrm{clip}(\lceil\gamma n\rceil,1,n)$; seed $42$. \\
\bottomrule
\end{tabular}
\caption{Adaptation specifications for compression baselines on native MLLMs (Part~II, continued from Table~\ref{tab:baseline_mapping}): PyramidDrop, DART, HoloV, DivPrune, CDPruner, and Random, evaluated under identical per-image budgets $K$ and frozen backbone weights.}
\label{tab:baseline_mapping2}
\end{table*}

\begin{table*}[t]
\centering
\scriptsize
\setlength{\tabcolsep}{4pt}
\renewcommand{\arraystretch}{1.25}
\begin{tabular}{@{}p{0.16\textwidth}p{0.38\textwidth}p{0.38\textwidth}@{}}
\toprule
& \textbf{LongCat-Next-74B} & \textbf{SenseNova-U1-8B} \\
\midrule
Compressed tensor &
Discrete visual token IDs mapped to native visual embeddings via \texttt{get\_visual\_embeddings} and spliced into the input sequence prior to the first decoder block. &
Native visual features from \texttt{extract\_feature(\allowbreak pixel\_values, grid\_hw)} projected to backbone width, retaining original $(h,w)$ 2D rotary grid coordinates. \\
Query embeddings for proxy $r_i$ &
Non-visual prompt rows of the input embedding sequence (no extra forward pass). &
Non-visual contextual hidden states from an uncompressed reference pass. \\
FastV decoder hook &
Patched LongCat decoder forward pass; rankings read from the first attention sublayer at $K_L{=}3$ under eager attention. &
Patched Qwen3-based decoder forward pass; key masking applied to the block-causal attention mask from $K_L{=}3$ onward. \\
Token budget $K$ &
$\mathrm{clip}(\mathrm{round}(\gamma n),1,n)$ across all methods. &
NaCo/NaCo-Free: $\mathrm{clip}(\lceil\gamma n\rceil,1,n)$; baselines: $\mathrm{round}(\gamma n)$ (differing by at most one token). \\
Decoding &
Greedy decoding, \texttt{max\_new\_tokens}${=}12$, seed $42$. &
Greedy decoding, \texttt{max\_new\_tokens}${=}32$, reasoning-disabled assistant prefill, seed $42$. \\
\bottomrule
\end{tabular}
\caption{Backbone-specific interface details shared across baseline evaluations.}
\label{tab:baseline_backbone}
\end{table*}

All ported hyperparameters and proxy weights are inherited from each baseline's published configuration or fixed a priori where an adapter stage has no native counterpart; none were tuned on evaluation benchmarks.
Every baseline runs under the shared protocol of Section~\ref{sec:setup} with matched token budgets, prompts, greedy decoding, and frozen backbone weights (Tables~\ref{tab:baseline_mapping}--\ref{tab:baseline_backbone}).
Specifically, encoder-stage criteria (ToMe, VisionZip) operate on native visual input embeddings in place of separate ViT features.
Among decoder-stage criteria, FastV is reproduced directly inside the native decoder at its default layer $K_L{=}3$, whereas multi-stage recursive methods (SparseVLM, PyramidDrop) are realized at the input interface so that they enjoy the full $\gamma$ FLOPs reduction across all decoder layers (making their compute cost strictly lower than or equal to their published progressive schedules; Appendix~\ref{app:compute}).
Similarity-, layout-, and diversity-based methods (DART, HoloV, DivPrune, CDPruner) transfer directly to native input embeddings, requiring proxy substitution only where encoder CLS attention (HoloV) or CLIP alignment (CDPruner) is absent.
Notably, this porting structure reinforces our central motivation: every attention-based baseline requires relocating or substituting an adapter signal unavailable at the native input, whereas pure similarity methods transfer natively.

\paragraph{Sensitivity of the SparseVLM port.}
Because the input-side SparseVLM port fixes three design choices without a native equivalent ($0.8/0.2$ relevance-to-saliency mixing, averaging over the final $16$ prompt tokens, and $30\%$ cluster recycling), Table~\ref{tab:svlm} varies one choice at a time across $1{,}000$ DocVQA and TextVQA samples at $75\%$ and $90\%$ reduction on SenseNova-U1-8B.
Increasing the weight on input-side query relevance consistently degrades accuracy, corroborating Section~\ref{subsec:queryblind}.
Conversely, shifting weight toward norm-based saliency or taking MaxSim over prompt tokens improves the port by up to $32$ points; nevertheless, even the best-performing SparseVLM variant trails NaCo on the identical samples by $10.0$--$19.1$ points.

\begin{table}[!htb]
  \centering
  \footnotesize
  \setlength{\tabcolsep}{3pt}
  \begin{tabular}{@{}lrrrr@{}}
    \toprule
    & \multicolumn{2}{c}{DocVQA} & \multicolumn{2}{c}{TextVQA} \\
    \cmidrule(lr){2-3}\cmidrule(lr){4-5}
    Variant & 90\% & 75\% & 90\% & 75\% \\
    \midrule
    Default port ($0.8/0.2$, last 16, merge) & 23.72 & 41.67 & 15.75 & 21.28 \\
    Relevance only ($1.0/0$)               & 17.74 & 25.63 & 13.21 & 17.39 \\
    Relevance/saliency $0.5/0.5$           & 38.24 & 73.67 & 29.90 & 43.50 \\
    Relevance over all prompt tokens       & 20.88 & 40.60 & 16.41 & 24.56 \\
    Relevance as max over last 16          & 32.56 & 68.84 & 18.51 & 29.19 \\
    No merging                             & 22.02 & 38.73 & 15.09 & 20.44 \\
    \midrule
    \rowcolor{oursrow} NaCo (same samples) & \textbf{57.29} & \textbf{83.64} & \textbf{40.65} & \textbf{57.03} \\
    \bottomrule
  \end{tabular}
  \caption{\textbf{Sensitivity analysis of the SparseVLM adaptation} (SenseNova-U1-8B, $1{,}000$ evaluation samples per benchmark at $90\%$ and $75\%$ visual token reduction, compared against NaCo).}
  \label{tab:svlm}
\end{table}

\subsection{Compute Accounting}
\label{app:compute}

Table~\ref{tab:compute} reports idealized visual decoder FLOPs at matched retention ratio $\gamma$, comparing uniform input-side selection against progressive or decoder-internal schedules.
All input-side methods, including NaCo and NaCo-Free, process only $\gamma n$ visual tokens across every backbone layer.
In contrast, progressive layer-wise merging in published ToMe averages $(1{+}\gamma)/2$ tokens per layer, and FastV processes the full uncompressed sequence through its first $K_L{=}3$ layers.
Evaluating ToMe on the uniform-$\gamma$ input schedule reduces its compute cost, while FastV retains its full early-layer representations before pruning; both choices ensure our margins in Table~\ref{tab:main} gain no compute advantage.

\begin{table}[!htb]
  \centering
  \footnotesize
  \setlength{\tabcolsep}{4pt}
  \begin{tabular}{@{}llccc@{}}
    \toprule
    & & \multicolumn{3}{c}{FLOPs (\% of vanilla)} \\
    \cmidrule(lr){3-5}
    Schedule & Share & $\gamma{=}50\%$ & $25\%$ & $10\%$ \\
    \midrule
    Input-side (all ports) & $\gamma$ & 50.0 & 25.0 & 10.0 \\
    \;$+$ \textbf{NaCo} overhead & $0.5/L$ & $+1.2$ & $+1.2$ & $+1.2$ \\
    ToMe (published progressive) & $(1{+}\gamma)/2$ & 75.0 & 62.5 & 55.0 \\
    FastV (published, $K_L{=}3$) & $(3{+}39\gamma)/42$ & 53.6 & 30.4 & 16.4 \\
    \bottomrule
  \end{tabular}
  \caption{\textbf{Visual decoder FLOPs accounting} at retention ratio $\gamma$ as a percentage of the uncompressed model ($L{=}42$ decoder layers; quadratic attention savings further favor input-side pruning). NaCo selection overhead follows Eq.~\ref{eq:cost}.}
  \label{tab:compute}
\end{table}

\section{Extended Results}
\label{app:sec-results}

This appendix extends Sections~\ref{sec:main} and~\ref{sec:ablation}: comparisons with diversity-based selectors, analysis of GQA statistical ties, ablations at milder reduction ratios, full-suite backbone co-adaptation evaluations, full-scale per-token signal comparisons, alternative selection rules, hyperparameter sweeps, and additional qualitative selection maps.

\subsection{Diversity-Based Baselines on SenseNova-U1-8B}
\label{app:diversity}

Table~\ref{tab:diversity} compares NaCo and NaCo-Free against two recent diversity-based selectors, DivPrune~\citep{divprune} and CDPruner~\citep{cdpruner}, adapted per Appendix~\ref{app:baselines} and evaluated on SenseNova-U1-8B under the Table~\ref{tab:main} protocol.
Both NaCo variants achieve the highest six-benchmark average at every reduction ratio, with NaCo's margin over DivPrune expanding from $+0.1$ to $+2.0$ to $+6.1$ average points across $50\%$, $75\%$, and $90\%$ reduction.
DivPrune is competitive at $50\%$ and $75\%$ reduction, leading on singleton-rich GQA where greedy max--min diversity naturally covers unique visual patches (Appendix~\ref{app:gqa}).
However, as the budget tightens, redundancy-heavy tasks separate atomic unit selection from pure farthest-point diversity: at $90\%$ reduction, NaCo outperforms DivPrune by $13.5$ ANLS on DocVQA and $13.2$ points on TextVQA.
CDPruner trails DivPrune across all three ratios because its instruction-conditioned DPP kernel uses an input-side query-relevance proxy, which performs near random selection before deep alignment (\S\ref{subsec:queryblind}).

\begin{table}[!htb]
  \centering
  \scriptsize
  \setlength{\tabcolsep}{1.8pt}
  \begin{tabular}{lccccccc}
    \toprule
    Method & DocVQA & TextVQA & GQA & MMB & POPE & MME & Avg.\ (\%) \\
    \midrule
    \rowcolor{secrow} \multicolumn{8}{c}{\emph{Token reduction 50\% (retain 50\%)}} \\[1pt]
    DivPrune & \textbf{92.46} & 64.89 & \textbf{58.11} & \textbf{86.16} & \textbf{86.24} & \textbf{2199.9} & 96.54 \\
    CDPruner & 90.58 & 53.95 & 57.24 & 84.64 & 84.63 & 2183.5 & 92.71 \\
    \rowcolor{oursrow} \textbf{NaCo-Free} (ours) & 92.00 & \textbf{67.93} & \underline{57.67} & \underline{85.96} & \underline{85.39} & 2190.3 & \textbf{96.77} \\
    \rowcolor{oursrow} \textbf{NaCo} (ours) & \underline{92.28} & \underline{67.38} & 57.57 & 85.61 & 85.38 & \underline{2193.5} & \underline{96.62} \\
    \cmidrule(lr){1-8}
    \rowcolor{secrow} \multicolumn{8}{c}{\emph{Token reduction 75\% (retain 25\%)}} \\[1pt]
    DivPrune & 79.44 & 47.71 & \textbf{53.54} & \textbf{80.76} & \textbf{82.20} & \textbf{1990.9} & 85.66 \\
    CDPruner & 71.02 & 33.55 & \underline{53.28} & 77.45 & 80.62 & 1865.8 & 78.97 \\
    \rowcolor{oursrow} \textbf{NaCo-Free} (ours) & \underline{82.30} & \textbf{57.53} & 52.80 & 80.23 & 80.70 & 1931.7 & \underline{87.43} \\
    \rowcolor{oursrow} \textbf{NaCo} (ours) & \textbf{83.45} & \underline{56.13} & 52.77 & \underline{80.69} & \underline{81.92} & \underline{1942.3} & \textbf{87.70} \\
    \cmidrule(lr){1-8}
    \rowcolor{secrow} \multicolumn{8}{c}{\emph{Token reduction 90\% (retain 10\%)}} \\[1pt]
    DivPrune & 42.39 & 27.00 & \textbf{47.00} & 67.20 & \underline{72.44} & 1588.3 & 65.10 \\
    CDPruner & 33.98 & 18.67 & \underline{46.38} & 64.89 & 71.68 & 1538.9 & 60.55 \\
    \rowcolor{oursrow} \textbf{NaCo-Free} (ours) & \underline{53.07} & \textbf{40.93} & 45.86 & \underline{68.63} & \textbf{72.51} & \underline{1601.7} & \underline{70.29} \\
    \rowcolor{oursrow} \textbf{NaCo} (ours) & \textbf{55.93} & \underline{40.19} & 45.95 & \textbf{69.12} & 72.31 & \textbf{1675.1} & \textbf{71.23} \\
    \bottomrule
  \end{tabular}
  \caption{\textbf{Comparison with diversity-based baselines on SenseNova-U1-8B} under the protocol and normalization of Table~\ref{tab:main}. \textbf{Bold}: best; \underline{underline}: second best.}
  \label{tab:diversity}
\end{table}
\subsection{Why the GQA Margins Are Statistical Ties}
\label{app:gqa}

GQA represents the low-redundancy limit of the Cluster--Singleton Structure: natural reasoning scenes have a median unit ratio of $u\approx 0.81$, compared with $0.27$ on documents and $0.55$ on scene text (Section~\ref{sec:structure}), leaving few multi-token clusters for unit smoothing or duplication penalties to compress.
Consequently, our framework predicts minimal separation among input-side selectors on GQA, and the empirical results agree: across all seven attention- and similarity-based baselines in Table~\ref{tab:main}a, the spread between random selection and the strongest baseline never exceeds $0.71$ points ($0.71$, $0.62$, and $0.37$ points at $90\%$, $75\%$, and $50\%$ reduction). Both NaCo and NaCo-Free finish slightly above all seven baselines at every ratio ($+0.31$/$+0.04$/$+0.44$ for NaCo and $+0.22$/$+0.07$/$+0.54$ for NaCo-Free), within the bootstrap tie intervals.
Only DivPrune edges ahead by $0.4$--$1.1$ points (Table~\ref{tab:diversity}), because farthest-point sampling acts as an effective spatial cover when almost every token is already a singleton.
Across the full benchmark suite, NaCo's gain over the strongest baseline (DivPrune included) scales monotonically with image redundancy, rising from $-1.1$ points on GQA to $+13.5$ points on DocVQA at $90\%$ reduction.

\subsection{Ablations at 75\% and 50\% Reduction}
\label{app:wo-more}

Table~\ref{tab:wo-more} extends the leave-one-out ablation of Table~\ref{tab:wo} to $75\%$ and $50\%$ token reduction on full official evaluation sets, reporting accuracy drops (reference minus ablated model) with paired bootstrap $95\%$ confidence intervals.
Matching Table~\ref{tab:wo}, duplication-penalty and unit-smoothing removals are measured relative to deployed NaCo, while teacher-label randomization is measured relative to the Stage-2 checkpoint of Appendix~\ref{app:coadapt}.
Removing the duplication penalty significantly degrades accuracy in all six cells, with every $95\%$ confidence interval excluding zero.
By contrast, omitting unit smoothing alone or randomizing teacher labels shifts accuracy by at most $0.25$ points at $75\%$ and $50\%$ reduction (all confidence intervals spanning zero), confirming that unit smoothing and distilled relevance yield their main gains in the $90\%$ reduction regime.

\begin{table}[!htb]
  \centering
  \footnotesize
  \setlength{\tabcolsep}{1.8pt}
  \begin{tabular}{@{}llccc@{}}
    \toprule
    Removed & Red. & DocVQA & TextVQA & MMBench \\
    \midrule
    dup.\ penalty & 75\% & $8.91$ {\tiny[7.83, 9.91]} & $7.01$ {\tiny[5.93, 8.12]} & $3.49$ {\tiny[2.45, 4.57]} \\
                  & 50\% & $1.99$ {\tiny[1.49, 2.50]} & $5.03$ {\tiny[4.08, 5.99]} & $1.25$ {\tiny[0.53, 1.99]} \\
    \addlinespace[1.5pt]
    unit smoothing & 75\% & $0.00$ {\tiny[$-$0.52, 0.53]} & $0.13$ {\tiny[$-$0.40, 0.65]} & $-0.07$ {\tiny[$-$0.62, 0.49]} \\
                  & 50\% & $0.02$ {\tiny[$-$0.33, 0.40]} & $0.14$ {\tiny[$-$0.37, 0.63]} & $0.23$ {\tiny[$-$0.16, 0.65]} \\
    \addlinespace[1.5pt]
    dist.\ labels & 75\% & $-0.15$ {\tiny[$-$0.49, 0.19]} & $-0.14$ {\tiny[$-$0.57, 0.30]} & $-0.09$ {\tiny[$-$0.53, 0.35]} \\
                  & 50\% & $0.00$ {\tiny[$-$0.23, 0.24]} & $0.00$ {\tiny[$-$0.37, 0.37]} & $-0.25$ {\tiny[$-$0.58, 0.07]} \\
    \bottomrule
  \end{tabular}
  \caption{\textbf{Component removal impact} at $75\%$ and $50\%$ token reduction on SenseNova-U1-8B (full official sets): reference minus ablated variant, with paired bootstrap $95\%$ confidence intervals (positive values indicate degradation upon removal).}
  \label{tab:wo-more}
\end{table}

\subsection{Backbone Co-Adaptation}
\label{app:coadapt}

Table~\ref{tab:wo} shows that co-adapting the backbone shifts accuracy by under one point at $90\%$ reduction; here we evaluate backbone co-adaptation across all six benchmarks and all three reduction ratios.
Table~\ref{tab:coadapt} compares deployed frozen-backbone NaCo (Stage~1) against a Stage-2 variant that additionally fine-tunes a rank-16 LoRA on the backbone's final attention block under active token selection (schedule in Appendix~\ref{app:repro}).
Frozen-backbone NaCo matches or exceeds the co-adapted variant in normalized average at every ratio ($+0.35$, $+0.23$, and $+0.07$ points at $90\%$, $75\%$, and $50\%$ reduction), leads nominally in $12$ of $18$ cells, and never trails beyond the bootstrap confidence half-widths.
Table~\ref{tab:coadaptfree} confirms the same invariance for NaCo-Free when evaluated on the raw frozen backbone versus the LoRA-adapted checkpoint ($\Delta$ within $0.14$ average points across all ratios).
Because token selection rather than weight adaptation drives accuracy, NaCo freezes the backbone in deployment, and Stage-2 sweeps transfer directly.

\begin{table}[!htb]
  \centering
  \footnotesize
  \setlength{\tabcolsep}{4.5pt}
  \begin{tabular}{@{}llrrr@{}}
    \toprule
    & & raw (deployed) & co-adapted & $\Delta$ \\
    \midrule
    DocVQA  & $\downarrow$90 & 53.07 & 53.01 & $+0.06$ \\
            & $\downarrow$75 & 82.30 & 82.29 & $+0.01$ \\
            & $\downarrow$50 & 92.00 & 92.09 & $-0.09$ \\
    \addlinespace[1.5pt]
    TextVQA & $\downarrow$90 & 40.93 & 40.81 & $+0.12$ \\
            & $\downarrow$75 & 57.53 & 57.41 & $+0.12$ \\
            & $\downarrow$50 & 67.93 & 67.93 & $\pm0.00$ \\
    \addlinespace[1.5pt]
    GQA     & $\downarrow$90 & 45.86 & 45.97 & $-0.11$ \\
            & $\downarrow$75 & 52.80 & 52.64 & $+0.16$ \\
            & $\downarrow$50 & 57.67 & 57.59 & $+0.08$ \\
    \addlinespace[1.5pt]
    MMBench & $\downarrow$90 & 68.63 & 68.81 & $-0.18$ \\
            & $\downarrow$75 & 80.23 & 80.27 & $-0.04$ \\
            & $\downarrow$50 & 85.96 & 85.89 & $+0.07$ \\
    \addlinespace[1.5pt]
    POPE    & $\downarrow$90 & 72.51 & 72.07 & $+0.44$ \\
            & $\downarrow$75 & 80.70 & 80.57 & $+0.13$ \\
            & $\downarrow$50 & 85.39 & 85.48 & $-0.09$ \\
    \addlinespace[1.5pt]
    MME     & $\downarrow$90 & 1601.7 & 1620.9 & $-19.2$ \\
            & $\downarrow$75 & 1931.7 & 1938.3 & $-6.6$ \\
            & $\downarrow$50 & 2190.3 & 2209.2 & $-18.9$ \\
    \addlinespace[1.5pt]
    Avg.\ (\%) & $\downarrow$90 & 70.29 & 70.37 & $-0.08$ \\
            & $\downarrow$75 & 87.43 & 87.38 & $+0.05$ \\
            & $\downarrow$50 & 96.77 & 96.91 & $-0.14$ \\
    \bottomrule
  \end{tabular}
  \caption{Backbone co-adaptation comparison for NaCo-Free on the frozen raw backbone (deployed) versus a LoRA co-adapted checkpoint ($\Delta$: raw minus co-adapted; full official sets).}
  \label{tab:coadaptfree}
\end{table}

\begin{table}[!htb]
  \centering
  \footnotesize
  \setlength{\tabcolsep}{4.5pt}
  \begin{tabular}{@{}llrrr@{}}
    \toprule
    & & scorer-only & co-adapted & $\Delta$ \\
    \midrule
    DocVQA  & $\downarrow$90 & 55.93 & 55.93 & $0.00$ \\
            & $\downarrow$75 & 83.45 & 83.13 & $+0.32$ \\
            & $\downarrow$50 & 92.28 & 92.41 & $-0.13$ \\
    \addlinespace[1.5pt]
    TextVQA & $\downarrow$90 & 40.19 & 39.72 & $+0.47$ \\
            & $\downarrow$75 & 56.13 & 55.79 & $+0.34$ \\
            & $\downarrow$50 & 67.38 & 67.52 & $-0.14$ \\
    \addlinespace[1.5pt]
    GQA     & $\downarrow$90 & 45.95 & 45.57 & $+0.38$ \\
            & $\downarrow$75 & 52.77 & 52.64 & $+0.13$ \\
            & $\downarrow$50 & 57.57 & 57.68 & $-0.11$ \\
    \addlinespace[1.5pt]
    MMBench & $\downarrow$90 & 69.12 & 68.33 & $+0.79$ \\
            & $\downarrow$75 & 80.69 & 80.73 & $-0.04$ \\
            & $\downarrow$50 & 85.61 & 85.38 & $+0.23$ \\
    \addlinespace[1.5pt]
    POPE    & $\downarrow$90 & 72.31 & 72.29 & $+0.02$ \\
            & $\downarrow$75 & 81.92 & 81.33 & $+0.59$ \\
            & $\downarrow$50 & 85.38 & 85.27 & $+0.11$ \\
    \addlinespace[1.5pt]
    MME     & $\downarrow$90 & 1675.1 & 1678.0 & $-2.9$ \\
            & $\downarrow$75 & 1942.3 & 1949.9 & $-7.6$ \\
            & $\downarrow$50 & 2193.5 & 2180.6 & $+12.9$ \\
    \addlinespace[1.5pt]
    Avg.\ (\%) & $\downarrow$90 & 71.23 & 70.88 & $+0.35$ \\
            & $\downarrow$75 & 87.70 & 87.47 & $+0.23$ \\
            & $\downarrow$50 & 96.62 & 96.55 & $+0.07$ \\
    \bottomrule
  \end{tabular}
  \caption{Backbone co-adaptation comparison for NaCo: deployed frozen-backbone scorer versus Stage-2 last-layer LoRA ($\Delta$: scorer-only minus co-adapted; full sets).}
  \label{tab:coadapt}
\end{table}
\subsection{Per-Token Signals at Full Scale}
\label{app:signalfull}

\begin{figure}[!htb]
  \centering
  \includegraphics[width=\columnwidth]{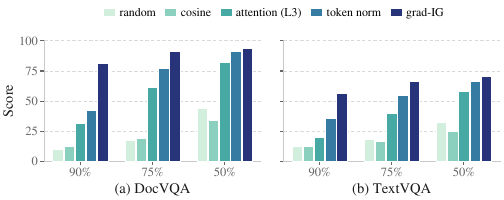}
  \caption{
    \textbf{Full-scale per-token signal comparison} on DocVQA and TextVQA under plain top-$K$ selection.
  }
  \label{fig:signalladder}
\end{figure}

\begin{figure}[!htb]
  \centering
  \includegraphics[width=\columnwidth]{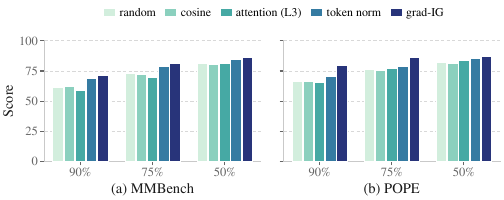}
  \caption{
    \textbf{Full-scale per-token signal comparison} on (a)~MMBench and (b)~POPE under the protocol of Figure~\ref{fig:signalladder}.
  }
  \label{fig:signalladderapp}
\end{figure}

To select a distillation target before scorer training, we evaluated six per-token importance signals under plain top-$K$ selection across full official sets (four benchmarks $\times$ three reduction ratios on SenseNova-U1-8B; Table~\ref{tab:signalfull}, Figures~\ref{fig:signalladder}--\ref{fig:signalladderapp}).
Gradient-based rows require ground-truth answer backpropagation and therefore serve strictly as oracle teacher candidates rather than deployable signals.

Three consistent patterns emerge across all twelve benchmark--ratio cells.
Across teacher candidates, 20-step integrated gradients strongly outperform single-step raw input gradients ($+18$ to $+27$ points at $90\%$ reduction), justifying integrated gradients as our continuous-backbone distillation teacher.
Causal gradient attribution also strongly outperforms early cross-modal attention: layer-3 attention trails integrated gradients by $49.5$ points on DocVQA and $36.3$ points on TextVQA at $90\%$ reduction.
Meanwhile, input-side query--visual cosine similarity performs near random selection on both OCR benchmarks, confirming full-scale input query blindness (\S\ref{subsec:queryblind}).
Moreover, the gap between integrated gradients and query-free token norm widens sharply as budgets tighten (from $2.6$ DocVQA points at $50\%$ reduction to $38.8$ points at $90\%$), and is largest on localized text-reading tasks ($71$-point spread across signals on DocVQA vs.\ $\le14$ points on diffuse natural-image benchmarks MMBench and POPE), explaining why NaCo's distilled scorer excels at $90\%$ reduction while NaCo-Free stays competitive elsewhere.

\begin{table}[!htb]
  \centering
  \small
  \setlength{\tabcolsep}{4pt}
  \begin{tabular}{@{}lrrrr@{}}
    \toprule
    Signal & DocVQA & TextVQA & MMBench & POPE \\
    \midrule
    \rowcolor{secrow} \multicolumn{5}{c}{\emph{Token reduction 90\% (retain 10\%)}} \\[1pt]
    integrated gradients & \textbf{81.08} & \textbf{56.21} & \textbf{71.45} & \textbf{79.92} \\
    raw gradient          & 57.19 & 29.63 & 53.50 & 59.54 \\
    token norm            & 42.30 & 35.85 & 68.54 & 70.63 \\
    attention (layer 3)   & 31.55 & 19.89 & 58.65 & 65.51 \\
    query--visual cosine  & 12.83 & 12.51 & 62.58 & 66.71 \\
    random                & 10.15 & 12.33 & 61.72 & 66.62 \\
    \cmidrule(lr){1-5}
    \rowcolor{secrow} \multicolumn{5}{c}{\emph{Token reduction 75\% (retain 25\%)}} \\[1pt]
    integrated gradients & \textbf{91.06} & \textbf{66.21} & \textbf{81.77} & \textbf{85.96} \\
    raw gradient          & 76.91 & 48.84 & 63.89 & 74.63 \\
    token norm            & 76.86 & 55.18 & 78.98 & 79.02 \\
    attention (layer 3)   & 61.08 & 39.66 & 69.97 & 77.14 \\
    query--visual cosine  & 19.56 & 16.74 & 72.58 & 75.29 \\
    random                & 17.24 & 18.70 & 73.16 & 76.01 \\
    \cmidrule(lr){1-5}
    \rowcolor{secrow} \multicolumn{5}{c}{\emph{Token reduction 50\% (retain 50\%)}} \\[1pt]
    integrated gradients & \textbf{93.96} & \textbf{70.56} & \textbf{86.16} & \textbf{87.13} \\
    raw gradient          & 88.88 & 63.00 & 78.40 & 85.83 \\
    token norm            & 91.39 & 66.70 & 84.98 & 85.26 \\
    attention (layer 3)   & 82.18 & 58.08 & 81.52 & 83.88 \\
    query--visual cosine  & 34.20 & 24.80 & 80.48 & 81.17 \\
    random                & 44.25 & 32.89 & 81.50 & 82.46 \\
    \bottomrule
  \end{tabular}
  \caption{
    \textbf{Per-token signals at full scale} under plain top-$K$ selection (SenseNova-U1-8B, full official sets).
    Gradient signals use ground-truth backpropagation (oracle candidates); all remaining rows correspond to deployable input-side or shallow-layer signals.
  }
  \label{tab:signalfull}
\end{table}
\subsection{The Selection-Rule Family}
\label{app:rules}

Because Eq.~\ref{eq:rule} relaxes budgeted importance maximization under a duplication cap, the penalty weight $\beta$ acts as insurance against imperfect importance estimates: under an exact oracle ranking, $\beta$ should approach zero, whereas under an estimated input-side score, $\beta>0$ prevents prediction noise from concentrating budget inside a single redundant cluster.
Table~\ref{tab:rulefamily} confirms both regimes across candidate selection rules.
Under oracle integrated gradients, unpenalized top-$K$ and facility-location coverage~\citep{krause2014submodular} lead, whereas hard unit constraints (per-unit hard quotas or single-medoid retention) drop sharply because they discard residual cluster attribution.
However, under the deployed Importance Scorer, the ranking reverses: NaCo's duplication-penalized rule outperforms plain top-$K$ by $+8.9$ points and facility location by $+10.8$ points on DocVQA.
(Note that a relevance-minus-redundancy form also appears in text prompt compression such as COMI~\citep{comi}, which reads query relevance directly from input-space embeddings; in native visual spaces, where input cross-modal similarity fails, unit smoothing and deep-to-input attribution distillation are essential.)

\paragraph{Comparison with sequential MMR.}
Maximal marginal relevance (MMR)~\citep{mmr} trades relevance against redundancy sequentially over $K$ greedy steps.
Across $400$ DocVQA samples at $90\%$ reduction under the deployed scorer, NaCo's single-pass rule ($\beta{=}1$) achieves $55.99$ ANLS, surpassing plain top-$K$ ($47.52$) and sequential MMR at $\lambda{=}0.5$ ($50.84$) and $\lambda{=}0.7$ ($53.75$) without $K$-step rescoring.

\begin{table}[!htb]
  \centering
  \small
  \setlength{\tabcolsep}{4pt}
  \begin{tabular}{lrrr}
    \toprule
    & \multicolumn{2}{c}{Oracle signal} & Deployed \\
    \cmidrule(lr){2-3}\cmidrule(lr){4-4}
    Rule & DocVQA & TextVQA & DocVQA \\
    \midrule
    \textbf{NaCo} rule ($\beta{=}1$)      & 64.90 & 48.75 & \textbf{56.32} \\
    top-$K$ ($\beta{=}0$)       & 78.90 & \textbf{57.75} & 47.39 \\
    facility location           & \textbf{83.11} & 55.35 & 45.56 \\
    DPP                         & 56.95 & 36.85 & -- \\
    per-unit hard quota         & 45.81 & 32.00 & -- \\
    unit medoid                 & 46.42 & 33.15 & -- \\
    $+$ star-merge              & 81.36 & 54.70 & -- \\
    $+$ spatial kernel (best $\sigma$) & -- & 50.75 & -- \\
    \bottomrule
  \end{tabular}
  \caption{
    \textbf{Comparison of selection rules under oracle and deployed signals} at $90\%$ reduction (oracle: 20-step IG on DocVQA $n{=}100$, TextVQA $n{=}500$; deployed: Importance Scorer on DocVQA $n{=}500$; ``--'' denotes rules omitted from deployment tests after proving substantially inferior under oracle evaluation).
  }
  \label{tab:rulefamily}
\end{table}
\subsection{\texorpdfstring{$\beta$}{Beta} Dose--Response}
\label{app:beta}

\begin{figure}[!htb]
  \centering
  \includegraphics[width=\columnwidth]{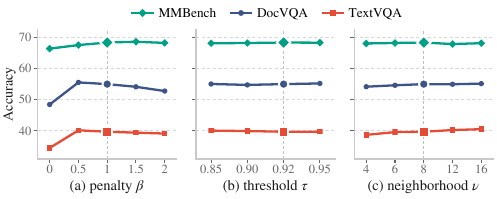}
  \caption{\textbf{Sensitivity to NaCo's three global hyperparameters}, (a)~$\beta$, (b)~$\tau$, and (c)~$\nu$, across three benchmarks at $90\%$ reduction (dashed lines mark the fixed global defaults $\beta{=}1$, $\tau{=}0.92$, $\nu{=}8$).}
  \label{fig:hparams}
\end{figure}

We sweep $\beta\in\{0,0.5,1,1.5,2\}$ under the deployed Importance Scorer and $\beta\in\{0,0.5,1,2\}$ under the oracle IG signal at $90\%$ reduction (Figure~\ref{fig:hparams}a; Table~\ref{tab:betadose}).
Consistent with Appendix~\ref{app:rules}, increasing $\beta$ lowers oracle accuracy monotonically, whereas under the deployed scorer performance rises sharply from $\beta{=}0$ onto a broad, flat plateau spanning $\beta\in[0.5,1.5]$.
A full-set DocVQA sweep ($n{=}5{,}349$) of the token-level penalty reproduces the exact same dose--response curve ($51.5$ at $\beta{=}0$, a $56.4$--$56.8$ plateau across $\beta\in[0.25,1]$, and $55.3$ ANLS at $\beta{=}2$).

\begin{table}[!htb]
  \centering
  \small
  \setlength{\tabcolsep}{4pt}
  \begin{tabular}{lrrrrr}
    \toprule
    & $\beta{=}0$ & $0.5$ & $1$ & $1.5$ & $2$ \\
    \midrule
    Oracle, DocVQA    & \textbf{78.85} & 70.81 & 67.76 & -- & 60.46 \\
    Oracle, TextVQA   & \textbf{57.95} & 52.10 & 48.05 & -- & 43.30 \\
    Deployed, DocVQA  & 48.46 & \textbf{55.54} & 54.99 & 54.13 & 52.77 \\
    Deployed, TextVQA & 34.52 & \textbf{40.18} & 39.72 & 39.42 & 39.14 \\
    Deployed, MMBench & 66.37 & 67.52 & 68.33 & \textbf{68.58} & 68.21 \\
    \bottomrule
  \end{tabular}
  \caption{Accuracy across penalty weights $\beta$ at $90\%$ reduction (oracle: IG on DocVQA $n{=}300$, TextVQA $n{=}200$; deployed: Importance Scorer on Stage-2 anchor). Nominal peaks on OCR ($\beta{=}0.5$) and MMBench ($\beta{=}1.5$) bracket the global default $\beta{=}1$, with all plateau differences within bootstrap tie margins.}
  \label{tab:betadose}
\end{table}

Full-set cross-ratio verification between $\beta{=}0.5$ and $\beta{=}1$ (Table~\ref{tab:b05audit}) confirms that every difference lies within the bootstrap tie intervals (largest deviations: $+0.52$ on DocVQA and $-0.81$ on MMBench at $90\%$ reduction), validating $\beta{=}1$ as a universal cross-benchmark default.

\begin{table}[!htb]
  \centering
  \footnotesize
  \setlength{\tabcolsep}{4.5pt}
  \begin{tabular}{@{}llrrr@{}}
    \toprule
    & & $\beta{=}0.5$ & $\beta{=}1$ (default) & $\Delta$ \\
    \midrule
    DocVQA  & $\downarrow$90 & 56.45 & 55.93 & $+0.52$ \\
            & $\downarrow$75 & 83.57 & 83.13 & $+0.44$ \\
            & $\downarrow$50 & 92.38 & 92.41 & $-0.03$ \\
    \addlinespace[1.5pt]
    TextVQA & $\downarrow$90 & 40.18 & 39.72 & $+0.46$ \\
            & $\downarrow$75 & 56.09 & 55.79 & $+0.30$ \\
            & $\downarrow$50 & 67.20 & 67.52 & $-0.32$ \\
    \addlinespace[1.5pt]
    GQA     & $\downarrow$90 & 45.20 & 45.57 & $-0.37$ \\
            & $\downarrow$75 & 52.85 & 52.64 & $+0.21$ \\
            & $\downarrow$50 & 57.52 & 57.68 & $-0.16$ \\
    \addlinespace[1.5pt]
    MMBench & $\downarrow$90 & 67.52 & 68.33 & $-0.81$ \\
    POPE    & $\downarrow$90 & 71.66 & 72.29 & $-0.63$ \\
            & $\downarrow$75 & 81.24 & 81.33 & $-0.09$ \\
            & $\downarrow$50 & 85.30 & 85.27 & $+0.03$ \\
    MME (\%) & $\downarrow$90 & 73.84 & 73.72 & $+0.12$ \\
    \bottomrule
  \end{tabular}
  \caption{Full-set check of $\beta{=}0.5$ vs.\ $\beta{=}1$ ($\Delta$: $\beta{=}0.5$ minus $\beta{=}1$; Stage-2 anchor; MME scaled by $2{,}800$).}
  \label{tab:b05audit}
\end{table}
\subsection{Threshold and Neighborhood Sweeps}
\label{app:tauk}

Sweeping the unit similarity threshold $\tau\in[0.85,0.95]$ and neighborhood size $\nu\in[4,16]$ (Figure~\ref{fig:hparams}b--c; Table~\ref{tab:tauk}) shows a similarly flat plateau across benchmarks.
Full-set verification at the boundary values confirms stability: $\tau{=}0.85$ yields $55.79$ on DocVQA ($-0.14$ vs.\ default), $\tau{=}0.95$ yields $39.77$ on TextVQA ($+0.05$), $\nu{=}16$ yields $56.34$ on DocVQA ($+0.41$), and $\nu{=}4$ yields $38.72$ on TextVQA ($-1.00$, favoring $\nu{=}8$ over tiny neighborhoods).

\begin{table}[!htb]
  \centering
  \small
  \setlength{\tabcolsep}{5pt}
  \begin{tabular}{lrrr}
    \toprule
    & DocVQA & TextVQA & MMBench \\
    \midrule
    $\tau=0.85$ & 55.04 & 40.09 & 68.10 \\
    $\tau=0.90$ & 54.74 & 39.94 & 68.17 \\
    $\tau=0.92$ (default) & 54.99 & 39.72 & 68.33 \\
    $\tau=0.95$ & 55.21 & 39.75 & 68.28 \\
    \midrule
    $\nu=4$  & 54.16 & 38.72 & 68.03 \\
    $\nu=6$  & 54.62 & 39.60 & 68.19 \\
    $\nu=8$ (default) & 54.99 & 39.72 & 68.33 \\
    $\nu=12$ & 54.95 & 40.26 & 67.84 \\
    $\nu=16$ & 55.15 & 40.54 & 68.12 \\
    \bottomrule
  \end{tabular}
  \caption{Sensitivity to clustering threshold $\tau$ and neighborhood size $\nu$ at $90\%$ reduction ($n{=}500$ subsets on DocVQA/TextVQA, full set on MMBench; evaluated on the Stage-2 anchor).}
  \label{tab:tauk}
\end{table}
\subsection{Qualitative Selection Maps}
\label{app:qualitative}

\begin{figure*}[!tb]
  \centering
  \includegraphics[width=\textwidth]{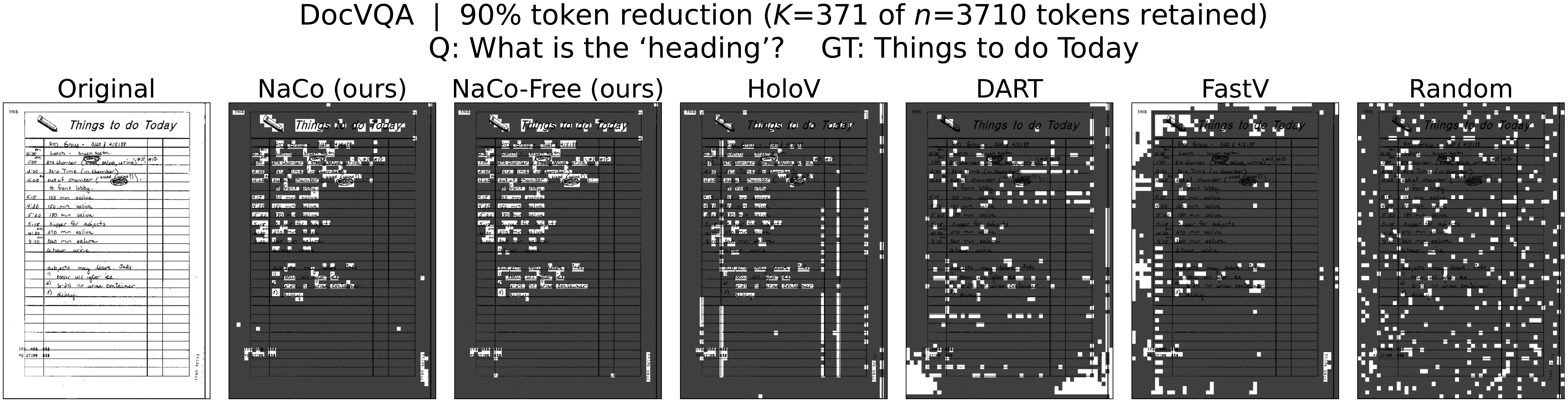}\\[2pt]
  \includegraphics[width=\textwidth]{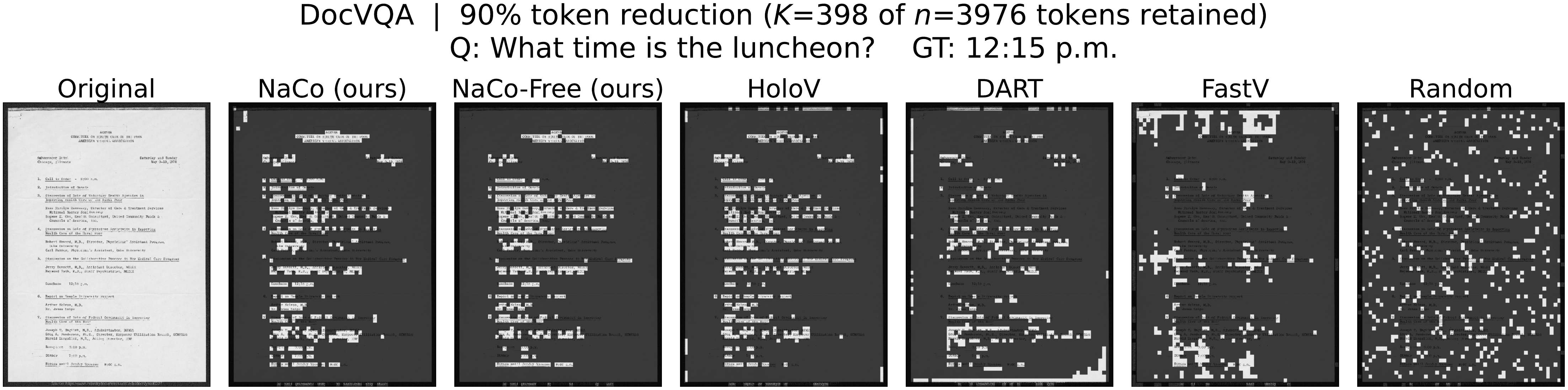}\\[2pt]
  \includegraphics[width=\textwidth]{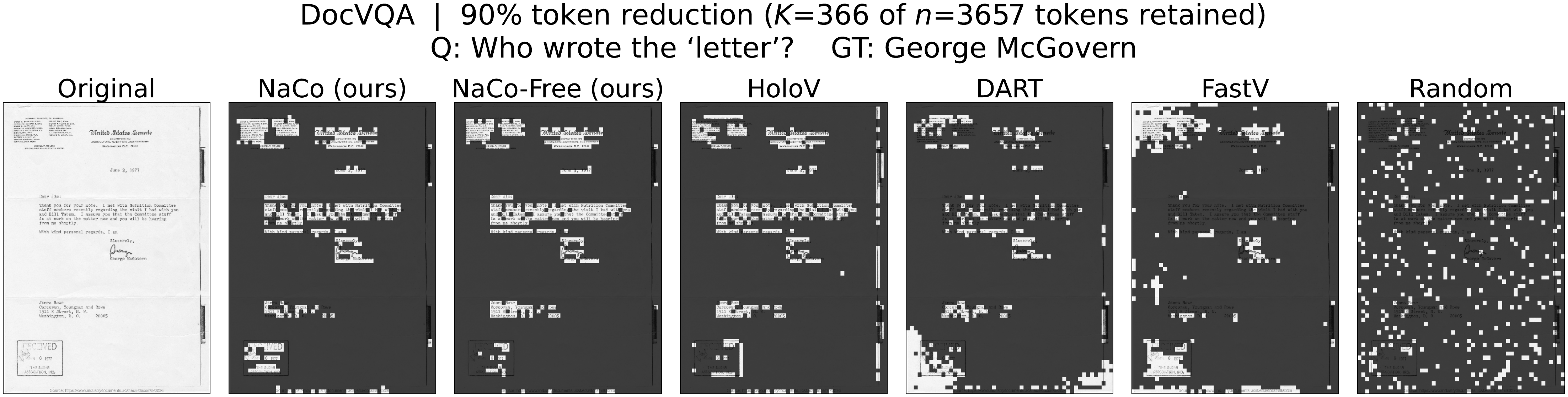}\\[2pt]
  \includegraphics[width=\textwidth]{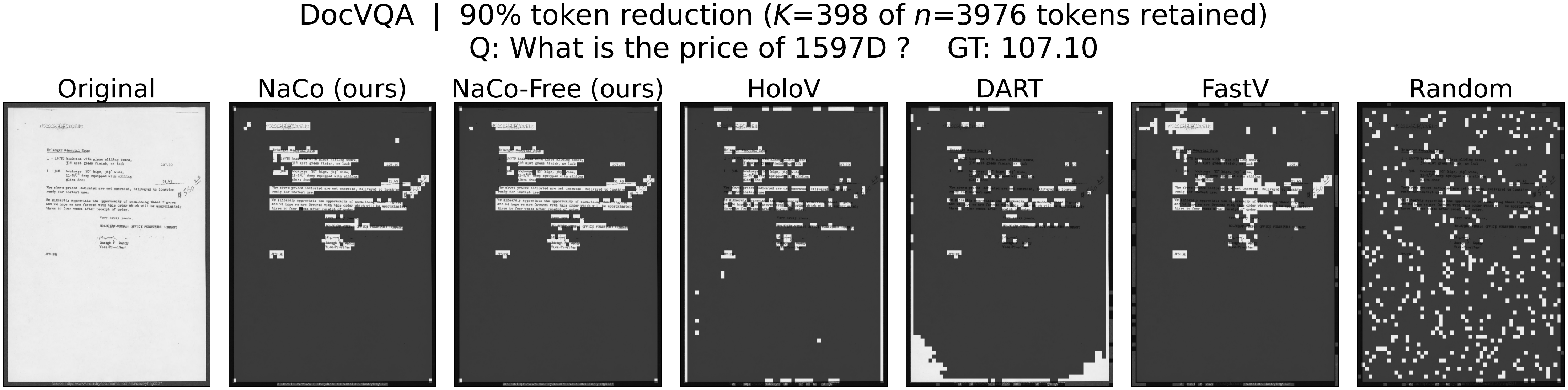}
  \caption{Qualitative token selection maps on \textbf{document images} (DocVQA,
  $90\%$ token reduction) under matched budgets $K$. NaCo preserves complete answer-bearing text lines (headers, agenda lines, signature blocks, and table entries), whereas DART allocates numerous budget slots to blank margins, HoloV spreads tokens evenly over empty whitespace, and FastV clusters along page borders.}
  \label{fig:qual-doc}
\end{figure*}

\begin{figure*}[!tb]
  \centering
  \includegraphics[width=\textwidth]{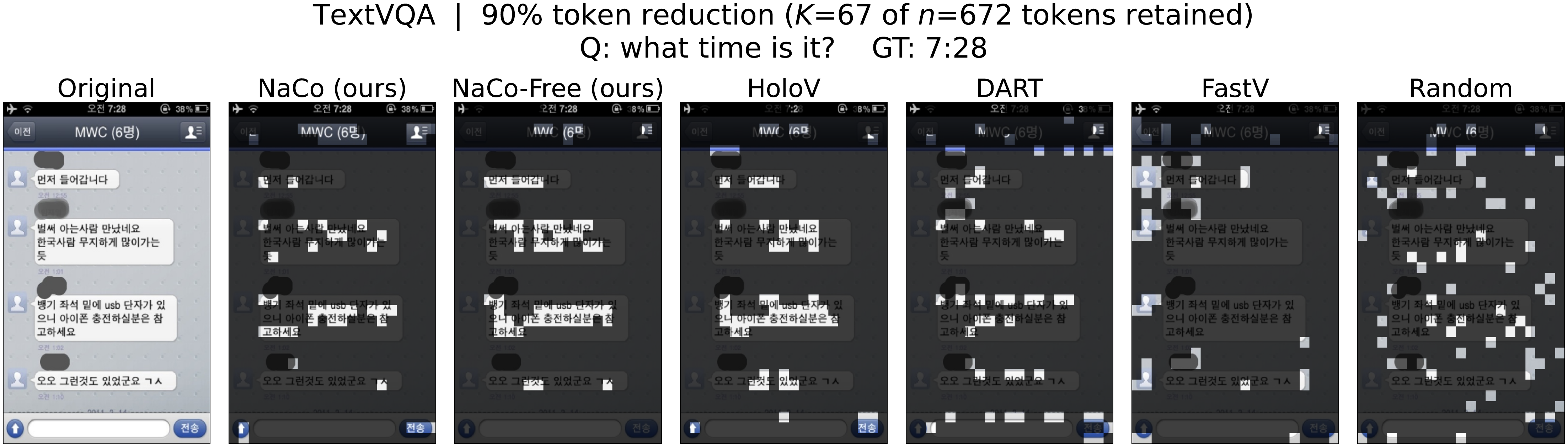}\\[2pt]
  \includegraphics[width=\textwidth]{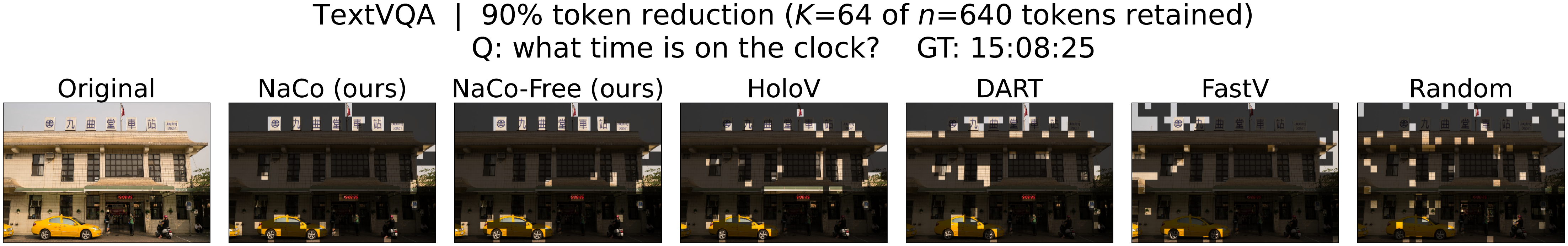}\\[2pt]
  \includegraphics[width=\textwidth]{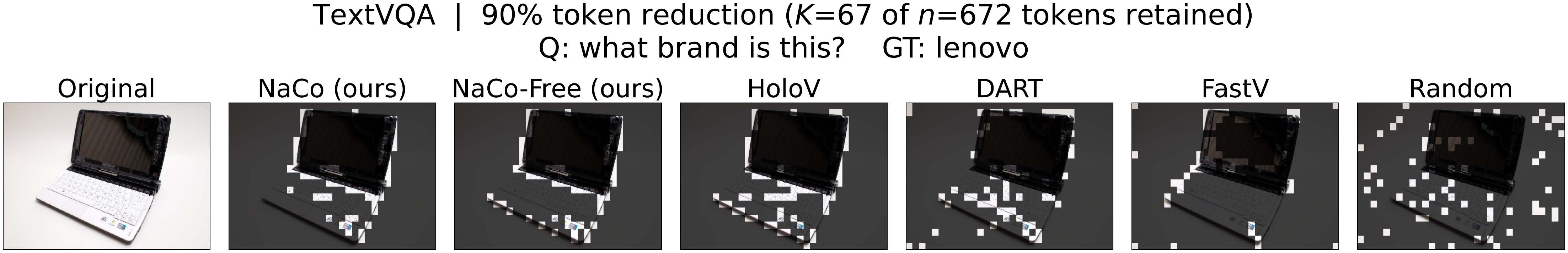}\\[2pt]
  \includegraphics[width=\textwidth]{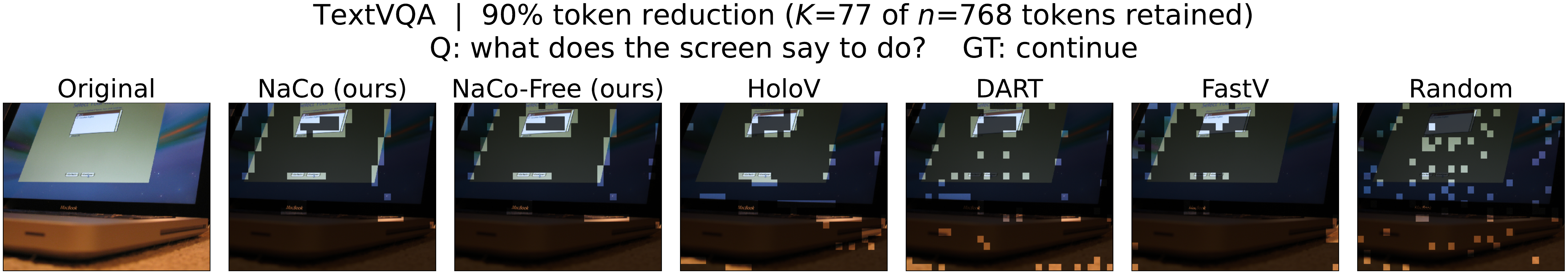}
  \caption{Qualitative token selection on \textbf{scene-text images} (TextVQA,
  $90\%$ token reduction). NaCo preserves complete queried text strings (status-bar clock, LED digits, logo, and dialog box), whereas baselines retain only partial fragments and output truncated text.}
  \label{fig:qual-text}
\end{figure*}

Complementing Figure~\ref{fig:qual-main}, Figures~\ref{fig:qual-doc} and~\ref{fig:qual-text} visualize retained tokens at $90\%$ reduction on document scans (DocVQA) and natural scene-text images (TextVQA) for SenseNova-U1-8B.
Each panel shows the same image at matched budget $K$: retained $32{\times}32$ patch tokens appear at full brightness while pruned tokens are darkened.
Examples are drawn from cases where NaCo answers correctly while HoloV, DART, and FastV fail, using the fixed global configuration of Section~\ref{sec:setup} without per-sample tuning.

The spatial patterns directly reflect each method's selection criterion.
NaCo and NaCo-Free preserve complete answer-bearing regions (document headers, signature blocks, agenda items, LED displays, and status-bar clocks) while sampling uniform backgrounds sparsely.
In contrast, DART expends budget on blank corners and margins, FastV clusters along image borders, and baselines that retain only partial text fragments produce predictable truncation errors (\eg, reading \texttt{15:08:25} as \texttt{5:00:25} or \texttt{0:02:25} in Figure~\ref{fig:qual-text} when leading digits are pruned).

\section{Limitations and Future Work}
\label{app:limitations}

Our empirical study evaluates one representative native MLLM of each type (continuous SenseNova-U1-8B and discrete LongCat-Next-74B); extending the analysis to additional native models as they become publicly available is an important next step.
Although NaCo and NaCo-Free lead on overall average across all reduction ratios, two boundary regimes remain: on discrete-backbone POPE, unit-level selection can leave spatial gaps on small objects (\S\ref{sec:main}), and on singleton-dominated GQA, pure diversity sampling (DivPrune) holds a slight $0.4$--$1.1$ point edge where multi-token clusters are scarce (Appendix~\ref{app:gqa}).
In addition, discrete NaCo-Free selects between its signal and quota branches by question category (Appendix~\ref{app:freedisc}), and our efficiency comparison reports theoretical MACs/FLOPs rather than hardware-specific wall-clock latency (Appendix~\ref{app:compute}).
Promising directions for future work include image-adaptive compression budgets guided directly by the unit ratio $u(I)$ (allocating fewer tokens to low-$u$ documents and more to high-$u$ natural scenes), density-based outlier detectors as alternatives to threshold clustering, and extending atomic coverage principles to text-only long-context compression~\citep{tang2025perceptioncompressortrainingfreeprompt,tang2026positionbiasshiftingcontext,tang2026readhumancompressingcontext,comi,tang2026gmsaenhancingcontextcompression}.

\end{document}